\documentclass[10pt,twocolumn,letterpaper]{article}

\newcommand{\adnibyline}{for the Alzheimer's Disease Neuroimaging Initiative\textsuperscript{*}}\newcommand{\adnistatement}{Data used in preparation of this article were obtained from the Alzheimer's Disease Neuroimaging Initiative (ADNI) database (adni.loni.usc.edu). As such, the investigators within the ADNI contributed to the design and implementation of ADNI and/or provided data but did not participate in analysis or writing of this report. A complete listing of ADNI investigators can be found at: \protect\url{http://adni.loni.usc.edu/wp-content/uploads/how_to_apply/ADNI_Acknowledgement_List.pdf}}%
\usepackage[pagenumbers]{cvpr}%

\usepackage{cuted} %
\usepackage{currfile} %
\usepackage{caption} %

\usepackage{amsmath}
\usepackage{amssymb}
\usepackage{booktabs}
\usepackage{subcaption}
\usepackage{graphicx}
\usepackage{multirow}
\usepackage{xspace}
\usepackage{algorithm}
\usepackage{algorithmic}
\usepackage{placeins} %
\usepackage{pgfplots} %
\pgfplotsset{compat=1.18}
\usepackage{colortbl} %
\definecolor{oursrow}{RGB}{217,255,179} %
\newcommand{\oursfill}{\makebox[0pt][l]{\color{oursrow}\rule[-\arraystretch\dp\strutbox]{1.678\linewidth}{\dimexpr\arraystretch\ht\strutbox+\arraystretch\dp\strutbox+\extrarowheight\relax}}}%

\newcommand{\augname}{SynTauGen\xspace}
\newcommand{\benchname}{TauStageCNN\xspace}
\definecolor{tbTau}{HTML}{D9480F}
\definecolor{tbTwo}{HTML}{C2255C}
\definecolor{tbBraak}{HTML}{7048E8}
\newcommand{\tbname}{\textcolor{tbTau}{Tau}\textcolor{tbTwo}{2}\textcolor{tbBraak}{Braak}}
\newcommand{\sysname}{\texorpdfstring{\tbname}{Tau2Braak}\xspace} %

\makeatletter
\def\cvprsection{\@startsection {section}{1}{\z@}
   {-6pt}{5pt} {\large\bf}}
\def\cvprsubsection{\@startsection {subsection}{2}{\z@}
   {-5pt}{3pt} {\elvbf}}
\def\cvprsubsubsection{\@startsection {subsubsection}{3}{\z@}
   {-4pt}{2pt} {\tenbf}}
\newlength{\cvprparaskip}
\renewcommand\paragraph{\@startsection{paragraph}{4}{\z@}
   {\cvprparaskip}{-1em}{\normalfont\normalsize\bfseries}}
\makeatother
\definecolor{tickgreen}{RGB}{0,150,60}
\definecolor{crossred}{RGB}{210,30,30}
\newcommand{\cmark}{\textcolor{tickgreen}{\checkmark}}
\newcommand{\xmark}{\textcolor{crossred}{$\times$}}

\newif\ifbaselinegrid
\baselinegridtrue%
\newcommand{\cvprparaskipdefault}{4pt}
\newcommand{\gridflat}{}\newcommand{\gridtall}{}\newcommand{\gridcoltop}{}\newcommand{\gridsmash}[1]{#1}
\makeatletter%
\newif\ifgrid@coltop%
\ifbaselinegrid
\def\grid@before#1#2{%
  \if@noskipsec\leavevmode\fi\par
  \if@nobreak \vskip#2\relax
  \else
    \addpenalty\@secpenalty
    \ifgrid@coltop \global\grid@coltopfalse
    \else \ifdim\prevdepth>-999pt \kern-\prevdepth\fi\nointerlineskip\hbox{}\nobreak\vskip#1\relax \fi
    \@nobreaktrue
  \fi}
\def\cvprsection{\grid@before{9.5pt}{0pt}\@startsection{section}{1}{\z@}{-1sp}{2.5pt}{\fontsize{12}{12}\selectfont\bfseries}}
\def\cvprsubsection{\grid@before{10.5pt}{-1.5pt}\@startsection{subsection}{2}{\z@}{-1sp}{1.5pt}{\fontsize{11}{12}\selectfont\bfseries}}
\def\cvprsubsubsection{\grid@before{10.5pt}{-1.5pt}\@startsection{subsubsection}{3}{\z@}{-1sp}{1.5pt}{\fontsize{10}{12}\selectfont\bfseries}}
\renewcommand{\gridcoltop}{\global\grid@coltoptrue}
\AtBeginDocument{\@ifundefined{bibsep}{}{\setlength{\bibsep}{0pt}}}
\renewcommand{\cvprparaskipdefault}{0pt}
\newcommand{\gridskips}[2]{\abovedisplayskip#1\relax\abovedisplayshortskip#1\relax\belowdisplayskip#2\relax\belowdisplayshortskip#2\relax}
\renewcommand{\gridtall}{\gridskips{12pt}{12pt}}%
\renewcommand{\gridflat}{\gridskips{6pt}{6pt}}%
\g@addto@macro\normalsize{\gridtall}
\renewcommand{\gridsmash}[1]{\smash{#1}\vrule height8pt depth3pt width0pt}
\newdimen\grid@flh
\def\grid@roundfloat{%
  \ifdim\wd\@currbox<\dimexpr\columnwidth+1pt\relax
    \grid@flh=\dimexpr\ht\@currbox+\dp\@currbox\relax
    \@tempcnta=\grid@flh \divide\@tempcnta 786432
    \@tempdima=12pt \multiply\@tempdima\@tempcnta
    \ifdim\@tempdima<\grid@flh \advance\@tempdima 12pt\fi
    \typeout{GRIDFLOAT \the\grid@flh\space -> \the\@tempdima}%
    \global\setbox\@currbox\vbox to\@tempdima{\unvbox\@currbox\vfil}%
  \fi}
\g@addto@macro\@endfloatbox{\grid@roundfloat}
\fi
\def\abstract{\iftoggle{cvprpagenumbers}{}{\thispagestyle{empty}}%
  \centerline{\fontsize{12}{12}\selectfont\bfseries Abstract}\vskip5pt\noindent\it\ignorespaces}%

\makeatother
\makeatletter
\def\grid@beforedyn#1#2{%
  \if@noskipsec\leavevmode\fi\par
  \if@nobreak \vskip#2\relax
  \else
    \ifdim\dimexpr\pagegoal-\pagetotal\relax<60pt \newpage\fi
    \addpenalty\@secpenalty
    \ifgrid@coltop \global\grid@coltopfalse
    \else \ifdim\prevdepth>-999pt \kern-\prevdepth\fi\nointerlineskip\hbox{}\nobreak
      \ifdim\pagetotal<\dimexpr\topskip+2pt\relax \vskip\dimexpr#1-22.5pt\relax \else \vskip#1\relax \fi
    \fi
    \@nobreaktrue
  \fi}
\makeatother
\colorlet{oursrowmid}{oursrow!60!white}\colorlet{oursrowlight}{oursrow!30!white}\newcommand{\oursfillmid}{{\colorlet{oursrow}{oursrowmid}\oursfill}}\newcommand{\oursfilllight}{{\colorlet{oursrow}{oursrowlight}\oursfill}}%

\definecolor{cvprblue}{rgb}{0.21,0.49,0.74}
\usepackage[pagebackref,breaklinks,colorlinks,allcolors=magenta]{hyperref}

\def\confName{CVPR}
\def\confYear{2027}

\title{\sysname: MRI-Free Tau-PET Braak Staging via\\
Discrete Flow Matching for Alzheimer's Disease}

\author{\raisebox{0pt}[\ht\strutbox][\dp\strutbox]{\raisebox{13.5pt}{\begin{tabular}[t]{@{}c@{}}\makebox[0pt][c]{Saurav Dosi$^{1,\text{\ding{41}}}$, Wanbin Tan$^{2}$, Hassan Rivaz$^{3}$, Gloria Chiang$^{1}$, Amir H. Goldan$^{1}$}\\[-1pt]\makebox[0pt][c]{\normalsize\adnibyline}\\[-1pt]\makebox[0pt][c]{\normalsize $^{1}$Weill Cornell Medicine \quad $^{2}$University of Florida \quad $^{3}$Mila -- Quebec AI Institute}\\[-3pt]\makebox[0pt][c]{\small Project page: \href{https://xeilwcm.github.io/Tau2Braak/}{\nolinkurl{xeilwcm.github.io/Tau2Braak}}}\end{tabular}}}%
}

\makeatletter\@namedef{ver@eso-pic.sty}{2001/07/20}\makeatother%
\usepackage{pdfpages}%
\usepackage{pifont}%
\usepackage{balance}%
\begin{document}
\renewcommand{\floatpagefraction}{0.95}
\maketitle
\setlength{\stripsep}{0pt}%
\begin{strip}
\centering
\includegraphics[width=\linewidth,trim=0 0 0 10bp,clip]{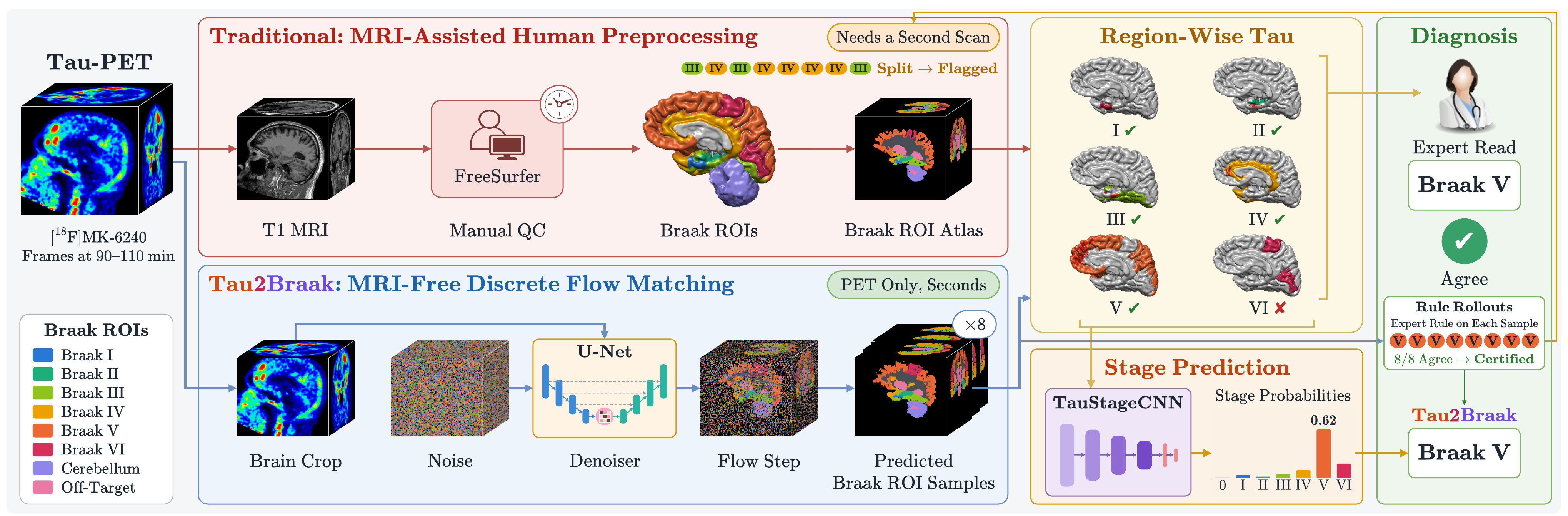}
\captionsetup{hypcap=false}
\captionof{figure}{\textbf{\sysname overview.} The standard route (top) needs a second scan (T1 MRI), segmentation atlas and quality control. \sysname (bottom) samples the Braak regions from the Tau-PET alone in seconds and averages one CNN over 8 samples. Rule rollouts (the expert rule per sample) certify the stage if all 8 agree (here Braak V, matching the expert) and flag the scan for MRI if they split (top middle).} %
\captionsetup{hypcap=true}
\label{fig:teaser}\vspace{15pt}%
\end{strip}
\begin{abstract}
Most positron emission tomography (PET) studies of Alzheimer's disease report amyloid positivity,
whereas Tau-PET Braak staging shows how far neurofibrillary tangles have spread.
Automated Braak staging needs a structural MRI, a second scan that adds cost and is often unavailable,
or replaces the subject's anatomy with a population template.
We hypothesize that Tau-PET alone suffices and present \textbf{\sysname}, which stages a single
[$^{\textit{18}}$F]MK-6240 Tau-PET scan from Braak 0 to VI, with three novel contributions:
(1) \textbf{MRI-Free Braak Staging}, (2) \textbf{Generative Anatomy with Rule Rollouts} and (3) \textbf{Labeled Synthetic Tau-PET Generation} (\augname).
Discrete flow matching samples plausible Braak anatomies from PET alone, and one ordinal network averages its prediction over them.
Reading the expert rule on every sample certifies the stage when these rule rollouts agree and flags the rest for MRI, and synthetic scans balance and expand the training set.
Against expert labels for 167 scans from two sites, in 5-fold cross-validation, \sysname reaches 84.9\% 7-stage and 89.6\% 4-class accuracy in seconds per scan, on par with the MRI approach.
Without retraining, it reaches 77.1\% and 80.5\% on ADNI4 and 69.8\% and 72.8\% on NACC.
    
\par\kern-\prevdepth%
\end{abstract}

\makeatletter\def\cvprsection{\grid@before{7pt}{0pt}\@startsection{section}{1}{\z@}{-1sp}{5pt}{\fontsize{12}{12}\selectfont\bfseries}}\makeatother%
\gridcoltop\section{Introduction}
\label{sec:intro}%
\makeatletter\def\cvprsection{\grid@before{9.5pt}{0pt}\@startsection{section}{1}{\z@}{-1sp}{2.5pt}{\fontsize{12}{12}\selectfont\bfseries}}\makeatother%

\leavevmode{\renewcommand{\thefootnote}{\protect\ding{41}}\footnotetext[2]{Corresponding author: Saurav Dosi (\href{mailto:sdo4011@med.cornell.edu}{sdo4011@med.cornell.edu}).}\renewcommand{\thefootnote}{\fnsymbol{footnote}}\footnotetext[1]{\adnistatement}}%
In Alzheimer's disease (AD), positron emission tomography (PET) is often read as amyloid positivity, per subject or brain region~\cite{fan2024amyloidpetnet,grothe2017amyloid}. %
Tau-PET tracks AD progression~\cite{maass2019,therriault2022biomarker}, as neurofibrillary tangles spread in the Braak sequence from the transentorhinal cortex (stages I--II) through limbic cortex (III--IV) to neocortex (V--VI)~\cite{braak1991}, and in vivo Braak stages predict cognitive decline~\cite{shcherbinin2021}.
Tau-PET therefore supports a finer readout than positivity, PET-based (in vivo) Braak staging~\cite{scholl2016pet}, which approximates the post-mortem stages on a 7-stage scale (0--VI)~\cite{pascoal2020mk6240,therriault2022biomarker}, grouped into 4 classes, namely healthy (0), mild (I--II), moderate (III--IV) and severe (V--VI).
We use [$^{18}$F]MK-6240, which binds selectively to tangles~\cite{hostetler2016mk6240} with no off-target binding in the basal ganglia or choroid plexus~\cite{betthauser2019mk6240} and detects them at early, moderate, and late Braak stages~\cite{pascoal2020mk6240}.

Automated Braak staging needs a structural magnetic resonance imaging (MRI) scan to place the Braak regions~\cite{scholl2016pet,therriault2022biomarker}.
This MRI is a second scan, which adds cost, scanner time and subject burden; clinical and retrospective Tau-PET scans may lack one or have one only from a different time~\cite{carlson2024mrifree,landau2023mrifree}.
Existing MRI-free pipelines map the scan to a population template~\cite{carlson2024mrifree,landau2023mrifree}, replacing the subject's anatomy with an average one. Reading the subject's own regions from the PET is difficult. Tau-PET images activity rather than anatomy, so one scan admits several plausible region maps. A hotspot near a region boundary can change the stage.
We hypothesize that Tau-PET alone suffices for Braak staging. We present \sysname, which treats the MRI as a missing modality. Instead of generating the whole MRI scan, it infers only what staging needs from Tau-PET: the subject's Braak regions and cerebellar reference, samples plausible anatomies with discrete flow matching (DFM), and averages one staging network's prediction over them (Fig.~\ref{fig:teaser}).
To handle the borderline cases, \sysname reads the expert rule on every sample. When these rule rollouts agree, the predicted stage is certified. Otherwise the scan is flagged, and only flagged cases need a second scan.

In medical imaging, training data are often scarce and imbalanced. All of our 167 scans are labeled with the experts' diagnosis. We propose an objective expert rule that applies their visual reading protocol to MRI-based Braak regions (Sec.~\ref{sec:data:splits}). %
Existing synthesis models need MRI or another modality~\cite{lee2024,chopra2026,hu2025plasma,karlsson2026synthetic} or reconstruct healthy scans~\cite{zhong2024tauad}. We generate synthetic scans, keep each only if the expert rule assigns it the intended stage, and fill every stage to 200 scans per fold (Sec.~\ref{sec:data:synth}).
Table~\ref{tab:capabilities} compares \sysname with prior work. Our three novel contributions are as follows:
\begin{enumerate}
  \item \textbf{MRI-free Tau-PET Braak staging.} To our knowledge, \sysname is the first deep network to stage Tau-PET into 7 Braak stages and 4 classes from subject-specific regions predicted without MRI. We outperform PET-only and MRI-based baselines (Table~\ref{tab:main}).
  \item \textbf{Generative, interpretable anatomy with rule rollouts.} Our DFM model enables novel 3D multi-class Tau-PET anatomy generation by sampling the regions staging needs. Rule rollouts, the expert rule read on every sample, explain the stage, certify stages that do not rely on uncertain anatomy, and flag the rest for MRI.
  \item \textbf{Labeled synthetic Tau-PET generation.} \augname expands scarce, imbalanced Tau-PET data with stage-balanced synthetic scans with expert rule-based labels. It allows extension to other rule-based staging tasks.
\end{enumerate}
Code and a demo video are available on the project page.

\begin{figure*}[t]
  \centering
  \includegraphics[width=\textwidth]{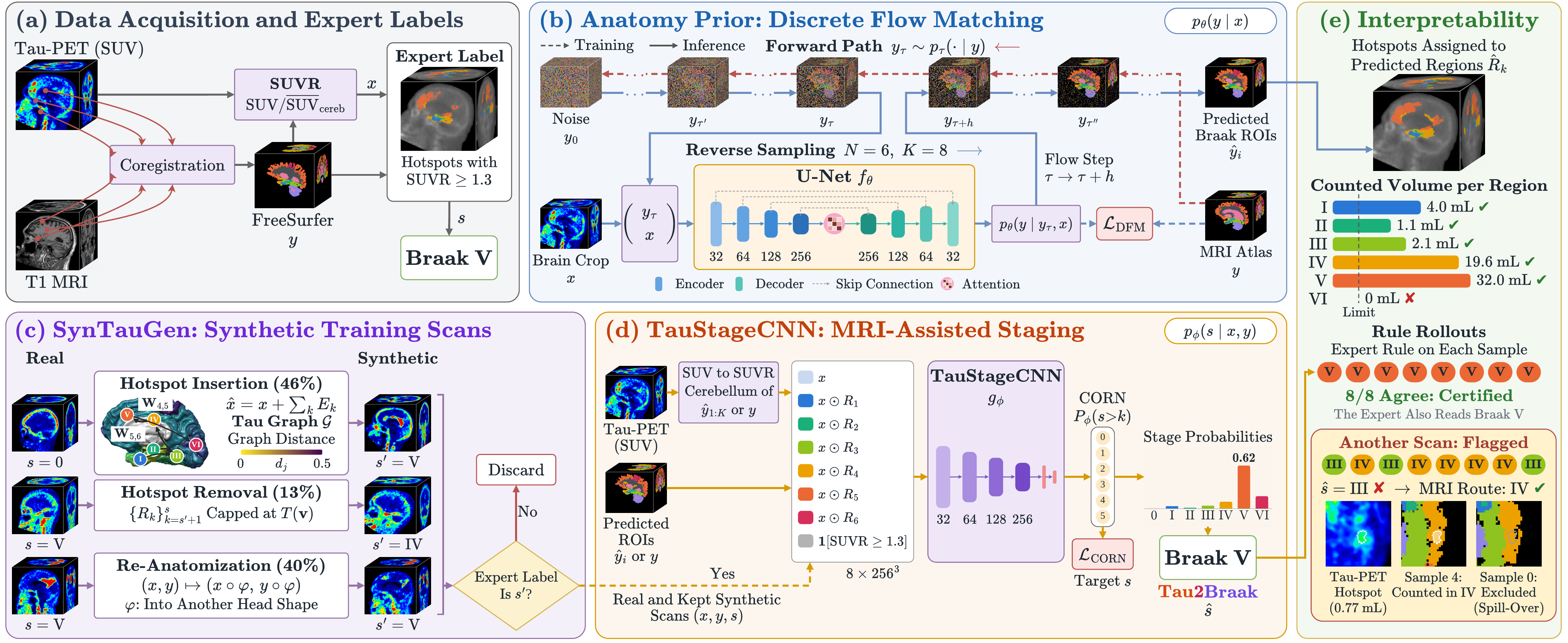}%
  \caption{\textbf{\sysname architecture.} (a) Manual data acquisition and expert labeling. (b) Discrete flow matching samples Braak anatomies from the Tau-PET alone. (c) \augname generates and labels the synthetic scans with the expert rule. (d) TauStageCNN averages its stage prediction over the sampled anatomies. (e) Rule rollouts explain the stage and certify it or flag a split scan.} %
  \label{fig:method}\vspace{-1.5pt}
\end{figure*}
\section{Related work}
\label{sec:related}

\setlength{\cvprparaskip}{0pt}
\paragraph{Tau-PET and deep learning for AD diagnosis.}
Tau-PET diagnosis usually thresholds standardized uptake value ratios (SUVRs) in meta-regions or Braak composites~\cite{maass2019}, and THETA~\cite{gebre2024} learns a continuous Tau summary from binary
visual reads with an MRI-based parcellation.
Convolutional neural networks (CNNs) separate AD, mild cognitive impairment (MCI) and unimpaired groups after MRI-based normalization~\cite{jo2020,provenzano2021,park2023flortaucipir}.
These models output a diagnosis rather than a Braak stage. We compare with 3D
DenseNet~\cite{huang2017densenet} and ResNet~\cite{he2016resnet,chen2019med3d} classifiers on PET alone
(Table~\ref{tab:main}).
\begin{table}[t] \vspace*{2.3pt}%
\centering 
\caption{\textbf{Prior work comparison.}}  %
\label{tab:capabilities} 
\setlength{\tabcolsep}{2.5pt} 
\vspace{-8pt}%
\renewcommand{\oursfill}{\makebox[0pt][l]{\color{oursrow}\rule[-\arraystretch\dp\strutbox]{1.5625\linewidth}{\dimexpr\arraystretch\ht\strutbox+\arraystretch\dp\strutbox+\extrarowheight\relax}}}%
\scalebox{0.64}{\begin{tabular*}{1.5625\linewidth}{@{\extracolsep{\fill}}lcccc}  %
\toprule 
\textbf{Method} & \textbf{No MRI} & \textbf{Subject ROIs} & \textbf{Multi-stage} & \textbf{Synthetic} \\ 
\midrule 
Sch\"oll et al.~\cite{scholl2016pet} & \xmark & \cmark & \cmark & \xmark \\ 
{}[$^{18}$F]MK-6240 SUVR cut-offs~\cite{pascoal2020mk6240,therriault2022biomarker} & \xmark & \xmark & \cmark & \xmark \\ 
THETA~\cite{gebre2024} & \xmark & \cmark & \xmark & \xmark \\ 
CNN classifiers~\cite{jo2020,provenzano2021,park2023flortaucipir} & \xmark & -- & \xmark & \xmark \\ 
Tracer-specific templates~\cite{carlson2024mrifree,landau2023mrifree} & \cmark & \xmark & \xmark & \xmark \\ 
Rullmann et al.~\cite{rullmann2022pi2620} & \cmark & \xmark & \cmark & \xmark \\ 
Learned warp, pseudo-MRI~\cite{alven2019mrless,yoo2025flortaucipir,choi2018pseudomri} & \cmark & \xmark & \xmark & \xmark \\ 
TauGenNet~\cite{hu2025plasma} & \xmark & \cmark & \xmark & \cmark \\ 
Lee et al.~\cite{lee2024} & \xmark & \xmark & \xmark & \cmark \\ 
SFL-Net~\cite{chopra2026} & \xmark & \cmark & \cmark & \cmark \\ 
TauAD~\cite{zhong2024tauad} & \cmark & \xmark & \xmark & \cmark \\ 
\midrule 
\rowcolor{oursrow} 
\oursfill\textbf{\sysname} & \cmark & \cmark & \cmark & \cmark \\ 
\bottomrule 
\end{tabular*}}
\par\vspace{-2.3pt}\end{table}

\paragraph{Tau-PET Braak staging.}
Braak and Braak defined the stages post mortem~\cite{braak1991}. Sch\"oll et al.~\cite{scholl2016pet} transferred them to flortaucipir PET.
For [$^{18}$F]MK-6240, published SUVR cutoffs assign PET-based Braak
stages~\cite{pascoal2020mk6240,therriault2022biomarker}. Visual and quantitative staging are
complementary~\cite{mak2024vbqbraak}, which motivates learning from an expert's visual reading protocol.

\paragraph{MRI-free frameworks.}
MRI-free pipelines normalize Tau-PET to tracer-specific templates and read regional SUVRs from an
atlas~\cite{carlson2024mrifree,landau2023mrifree}, and Rullmann et al.~\cite{rullmann2022pi2620} normalize PI-2620 scans that lack an MRI by their summed first 15\,min, which needs a dynamic scan. Templates that span disease stages bring these values near MRI-based ones~\cite{carlson2024mrifree}.
Deep networks learn this normalization~\cite{alven2019mrless,yoo2025flortaucipir}. SynthSeg~\cite{billot2023synthseg,billot2023robust} can parcellate a pseudo-MRI made from amyloid PET~\cite{choi2018pseudomri}.
All use population or synthetic anatomy, and none infers subject-specific Braak regions from Tau-PET.

\paragraph{Generative models for segmentation.}
\looseness=1 %
Diff-UNet~\cite{xing2023diffunet} denoises continuous label maps, the probabilistic U-Net~\cite{kohl2018probabilistic} and stochastic segmentation networks~\cite{monteiro2020stochastic} sample plausible segmentations, CCDM~\cite{zbinden2023ccdm} samples them in 2D with categorical diffusion, and continuous flows segment through signed distances, stochastic networks or latent volumes~\cite{bogensperger2025flowsdf,ribeiro2025flowssn,todd2026latent}.
D3PM~\cite{austin2021d3pm} and discrete flow matching~\cite{gat2024dfm} define generative processes on categorical states, and rectified flow~\cite{liu2023rectified} learns straight paths for few-step sampling.
We apply discrete flow matching to 3D multi-class Braak anatomy (Table~\ref{tab:anatomy}) and propagate its samples through a clinical staging protocol, as propagating segmentation uncertainty improves later tasks~\cite{mehta2022propagating} and temporal inconsistency between sampled action sequences flags failures of generative robot policies~\cite{agia2024sentinel}.

\paragraph{Tau-PET synthesis models.}
\looseness=1 %
TauGenNet\vadjust{\kern.6pt}~\cite{hu2025plasma}, SFL-Net~\cite{chopra2026}, Lee\vadjust{\kern.45pt} et al.~\cite{lee2024} and Karlsson et al.~\cite{karlsson2026synthetic} need MRI, other\vadjust{\kern.3pt} PET or blood biomarkers to synthesize Tau-PET. TauAD\vadjust{\kern.15pt}~\cite{zhong2024tauad} reconstructs healthy Tau-PET without MRI to map anomalies, not stages. None trains a 7-stage model on synthetic scans. Transformations learned from unlabeled scans turn one labeled scan into many~\cite{zhao2019augmentation}.
\setlength{\cvprparaskip}{\cvprparaskipdefault} %

\section{Method}
\label{sec:method}%

\subsection{Problem formulation}
\label{sec:method:problem}
\looseness=2 %
Let $x \in \mathbb{R}^{V}$ be a Tau-PET volume with $V$ voxels and $s \in \{0, \ldots, 6\}$ its Braak
stage, written 0 and I--VI, as read by experts. The 4-class label groups the stages into 0, I--II, III--IV and V--VI.
We describe the subject's anatomy by a label map $y \in \{1, \ldots, C\}^{V}$ with $C = 10$ classes, namely
outside the brain, other brain tissue, the six Braak regions $R_1, \ldots, R_6$ (with the amygdala in
Braak III; the supplement lists their parcels), the cerebellar gray matter (the SUVR reference) and off-target tissue (deep gray nuclei, ventricles, choroid plexus, brainstem and cerebellar white matter), %
where tracer binding does not reflect tangles.
For training scans, we take $y$ from the FreeSurfer segmentation of the coregistered MRI (Sec.~\ref{sec:data:preprocessing}), while at test time we only have $x$.
\sysname factorizes the task into anatomy inference, $p_\theta(y \mid x)$
(Sec.~\ref{sec:method:dfm}), and staging from the PET and an anatomy, $p_\phi(s \mid x, y)$
(Sec.~\ref{sec:method:staging}), and marginalizes over sampled anatomies at test time
(Sec.~\ref{sec:method:inference} and Fig.~\ref{fig:method}) as\gridflat%
\begin{equation}\gridsmash{%
  p(s \mid x) = \mathbb{E}_{y \sim p_\theta(y \mid x)}\big[\, p_\phi(s \mid x, y) \,\big].
  }%
  \label{eq:factorisation}
\end{equation}\gridtall

\makeatletter\def\cvprsubsection{\grid@beforedyn{10.5pt}{-1.5pt}\@startsection{subsection}{2}{\z@}{-1sp}{1.5pt}{\fontsize{11}{12}\selectfont\bfseries}}\makeatother%
\subsection{Discrete flow matching for anatomy priors}
\label{sec:method:dfm}
\makeatletter\def\cvprsubsection{\grid@before{10.5pt}{-1.5pt}\@startsection{subsection}{2}{\z@}{-1sp}{1.5pt}{\fontsize{11}{12}\selectfont\bfseries}}\makeatother%
\looseness=1 %
We model $p_\theta(y \mid x)$ with conditional discrete flow matching~\cite{campbell2024dfm,gat2024dfm},
which learns a continuous-time Markov chain that turns uniform noise into the anatomy one voxel jump at a time, conditioned on Tau-PET.
Unlike Gaussian diffusion or flow matching on relaxed labels~\cite{ho2020ddpm,lipman2022flow,liu2023rectified},
which end in continuous maps that must be rounded, the state is a valid label map at every time. Thus every sample can be staged without post-processing.

\paragraph{Probability path.}
\looseness=1 %
We use the mixture path with a uniform source, independently at every voxel $v$, with Kronecker $\delta$,\gridflat%
\begin{equation}\gridsmash{%
  p_\tau\big(y_\tau^{v} \mid y^{v}\big) = \kappa(\tau)\,\delta\big(y_\tau^{v}, y^{v}\big) + \big(1 - \kappa(\tau)\big)\,\tfrac{1}{C},
  }%
  \label{eq:dfm_path}
\end{equation}\gridtall%
so $\tau = 0$ is uniform noise and $\tau = 1$ is the anatomy, with a linear scheduler $\kappa(\tau) = \tau$ as in rectified flow~\cite{liu2023rectified}.

\paragraph{Denoiser and loss.}
\looseness=2 %
A network $f_\theta$ receives the one-hot noisy map $y_\tau$, the time $\tau$, the PET and three
coordinate channels, and predicts the clean label of every voxel, $p_\theta(y^{v} \mid y_\tau, x)$.
It is a 3D U-Net~\cite{ronneberger2015unet,cicek2016unet3d} with four levels (32 to 256 channels, two residual blocks per level, 30M parameters)
and self-conditioning~\cite{chen2023analogbits}, where, for a random half of each training batch,
its own earlier prediction enters as $C$ extra input channels.
We crop the PET to $96 \times 112 \times 96$ voxels at 2\,mm around its head center of mass and divide it by its median head intensity, so the input does not depend on the PET's units.
As the network predicts clean labels, we train it with a segmentation loss, cross-entropy plus a soft Dice loss $\mathcal{L}_{\mathrm{Dice}}$, rather than a %
regression loss,
\gridflat%
{\setlength{\jot}{0pt}%
\begin{multline}
  \gridsmash{\mathcal{L}_{\mathrm{DFM}} = \mathbb{E}\Big[-\frac{1}{V}\sum_{v} w_v \log p_\theta\big(y^{v} \mid y_\tau, x\big)}\\
  \gridsmash{{}+ \lambda\,\mathcal{L}_{\mathrm{Dice}}\Big],}%
  \label{eq:dfm_loss}
\end{multline}}\gridtall
with $\tau \sim \mathcal{U}[0, 1)$, $y_\tau$ drawn from Eq.~\ref{eq:dfm_path}, $w_v = 3$ within 4\,mm of
the brain edge and 1 elsewhere, which discourages labels in the hot skull rim, and $\lambda = 0.5$.

\paragraph{Sampling.}
\looseness=1 %
We integrate the chain with $N$ Euler steps from uniform noise.
Between $\tau_i$ and $\tau_{i+1}$, each voxel jumps with probability
$\big(\kappa(\tau_{i+1}) - \kappa(\tau_i)\big) / \big(1 - \kappa(\tau_i)\big)$ to a label drawn from
$p_\theta(\cdot \mid y_{\tau_i}, x)$ and otherwise stays. The last step takes the most
probable label.
Different noise draws give different plausible anatomies.
We draw $K = 8$ samples with $N = 6$ steps in 1.3\,s per scan on the GPU.

\subsection{MRI-assisted Tau-PET ordinal staging}
\label{sec:method:staging}%
\looseness=1 %
The staging network \benchname, $g_\phi$, maps a Tau-PET and a Braak map to the stage.
Its input has eight channels at 1\,mm: Tau-PET standardized to zero mean and unit variance, the
standardized PET inside each Braak region, $x \odot R_k$ for $k = 1,\ldots,6$, and the map of elevated
uptake, $\mathbf{1}[\mathrm{SUVR} \geq 1.3]$, at the experts' hotspot threshold (Sec.~\ref{sec:data:splits}).
The region channels tell the network where each stage's territory lies, hence it can relate focal uptake
to the Braak hierarchy as the experts do.
The backbone is a residual 3D CNN, a convolutional stem followed by three residual stages with
stochastic depth, with Squeeze-and-Excitation channel attention~\cite{hu2018se} after the stem
(details in the supplement).

\begin{figure}[t]
  \centering
  \includegraphics[width=0.97\linewidth]{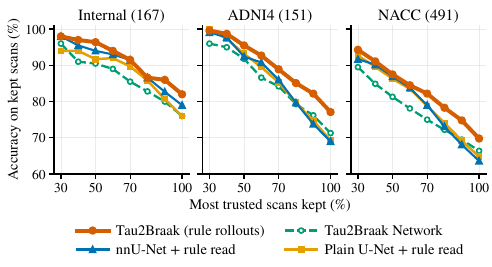}%
  \caption{\textbf{Rule rollouts flag errors.} 7-stage accuracy on the scans each method trusts most. \sysname ranks them by rollout agreement. Internal: 167 test scans pooled over the folds; ADNI4, NACC: mean of the five fold models.}
  \label{fig:rollouts}
\end{figure}

\paragraph{Ordinal head.}
\looseness=0 %
Since Braak stages are ordered, the head uses conditional ordinal regression for neural networks (CORN)~\cite{shi2023corn}, which keeps the stage probabilities rank-consistent.
\begin{figure}[t]
  \centering
  \includegraphics[width=0.995\linewidth]{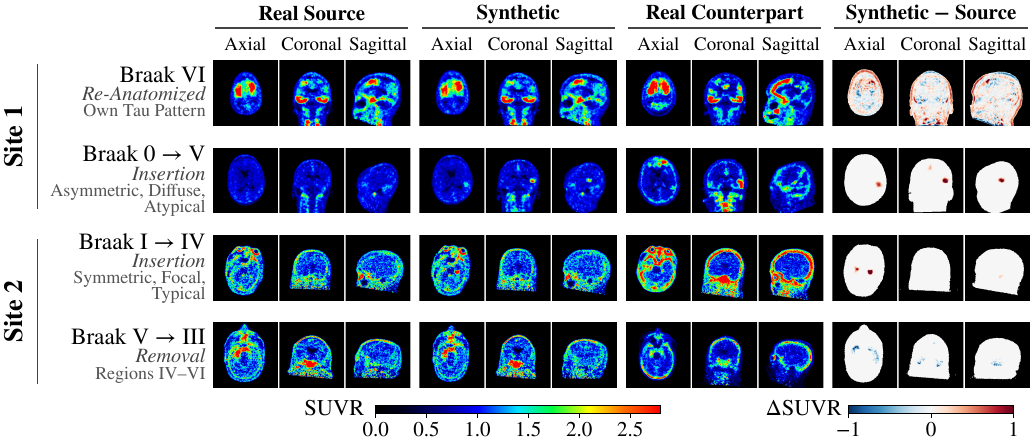}%
  \caption{\textbf{Synthetic vs.\ real scans.} Each row shows a real source scan used by \augname, the generated synthetic scan, the closest real scan of the same stage and site, and the synthetic minus the source.} %
  \label{fig:synth_examples}
\end{figure}%
Six logits $z_k$ model the conditional probabilities $\sigma(z_k) = P(s > k \mid s > k-1)$, with sigmoid $\sigma$, which give %
\begin{equation}\gridsmash{%
  P_\phi(s > k \mid x, y) = \prod_{j=0}^{k} \sigma(z_j), \qquad k = 0,\ldots,5,
  }%
  \label{eq:corn}
\end{equation}
and we train logit $k$ of scan $i$, $z_{i,k}$, only on the scans past the previous
threshold, $\mathcal{S}_k = \{i : s_i > k-1\}$, with binary cross-entropy (BCE) over the $M = \sum_k |\mathcal{S}_k|$ pairs,
\begin{equation}\gridsmash{%
  \mathcal{L}_{\mathrm{CORN}} = \frac{1}{M} \sum_{k=0}^{5} \sum_{i \in \mathcal{S}_k}
    \mathrm{BCE}\big(\sigma(z_{i,k}),\, \mathbf{1}[s_i > k]\big).
  }%
  \label{eq:corn_loss}
\end{equation}
Sec.~\ref{sec:exp:ablation} compares this head with mean squared error (MSE) regression on the stage and with 7-class
cross-entropy, which treat the stage as a cardinal quantity.
With MRI regions, $g_\phi$ is our MRI-based reader, MRI + CNN in Table~\ref{tab:main}.%

\begin{figure*}[t]
  \centering
  \includegraphics[width=\textwidth]{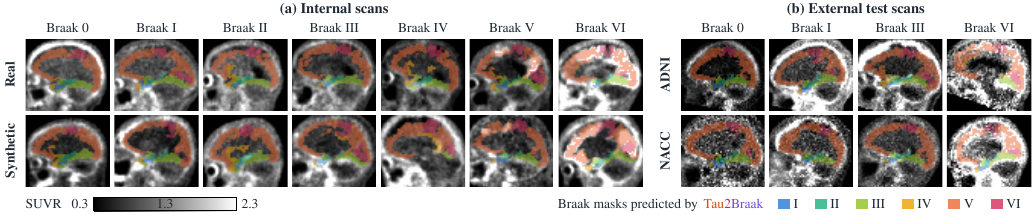}
  \caption{\textbf{Anatomy and staging overview.} (a) Held-out real scans and synthetic scans at every Braak stage. (b) External test scans from the Alzheimer's Disease Neuroimaging Initiative (ADNI4) and the National Alzheimer's Coordinating Center (NACC).}
  \label{fig:data_pipeline}
\end{figure*}

\subsection{MRI-free anatomy-guided ordinal staging}
\label{sec:method:inference}
At test time, \sysname replaces the MRI regions with anatomies sampled from Tau-PET
(Sec.~\ref{sec:method:dfm}) and approximates Eq.~\ref{eq:factorisation} by averaging the cumulative
probabilities of Eq.~\ref{eq:corn} over the $K$ samples $\hat{y}_i \sim p_\theta(y \mid x)$ and over the identity and the left--right flip,
$t \in \{\mathrm{id}, \mathrm{flip}\}$,
\begin{equation}\gridsmash{%
  \bar P(s > k \mid x) = \frac{1}{2K} \sum_{i=1}^{K} \sum_{t} P_\phi\big(s > k \mid t(x), t(\hat{y}_i)\big).
  }%
  \label{eq:aggregate}
\end{equation}

Stage probabilities follow as $P(s = k \mid x) = \bar P(s > k-1 \mid x) - \bar P(s > k \mid x)$, with $\bar P(s > -1 \mid x) = 1$ and $\bar P(s > 6 \mid x) = 0$.
The training set combines real and synthetic scans with different stage frequencies, so we re-weight these
probabilities by the ratio of the real to the training-mix stage frequencies and renormalize them, a prior-shift
correction~\cite{saerens2002adjusting}, and predict the most probable stage, $\hat{s} = \arg\max_k P(s = k \mid x)$.
The voxel-wise mode of the samples gives predicted Braak regions $\hat{R}_1, \ldots, \hat{R}_6$, and the expert rule (Sec.~\ref{sec:data:splits}) on them shows which hotspots set the stage (Fig.~\ref{fig:method}e).
We take the SUVR reference from the PET. The anatomy model predicts the cerebellar gray matter, and we use its mean uptake after a 3\,mm erosion, which is the median over the $K$ samples, as $\overline{\mathrm{SUV}}_{\text{cereb}}$ (Sec.~\ref{sec:data:preprocessing}).

\paragraph{Rule rollouts.}
One region map can miss a hotspot near a region boundary that decides the stage.
\sysname therefore draws $K=8$ samples, with jump labels taken from $\smash{p_\theta^{1/\gamma}}$, renormalized, at a temperature $\gamma = 1.5$ chosen on the validation scans, which spreads the samples where the model is unsure, and reads the expert rule (Sec.~\ref{sec:data:splits}) on each, $r_i = \max(\{0\} \cup \{k : V_k(x, \hat{y}_i) \geq m_k\})$.
Each sample with its rule read is one rollout, a complete sampling run scored by a fixed evaluator, as in Monte Carlo tree search.
When all $K$ rollouts agree, the stage does not hinge on the uncertain anatomy, and \sysname outputs it even where the network disagrees. Otherwise it keeps the network's stage, so $s^\star = r_1$ if $r_1 = \cdots = r_K$ and $s^\star = \hat{s}$ otherwise. %
\sysname trusts $s^\star$ by the share of rollouts that give it plus the network's probability for it, certifies it when all rollouts agree, and refers the least trusted scans for MRI (Fig.~\ref{fig:rollouts}).
The majority $\tilde{s} = \operatorname{mode}_i r_i$ is our interpretable stage.

\paragraph{Training on sampled anatomies.}
As Eq.~\ref{eq:aggregate} feeds $g_\phi$ sampled anatomies, \sysname trains its $g_\phi$ on them.
Each synthetic scan $(\hat{x}, s') \in \smash{\hat{\mathcal{D}}}$ (Sec.~\ref{sec:data:synth}) gets $K$ samples $\hat{y}_i \sim p_\theta(y \mid \hat{x})$, one per epoch, while real scans $(x, y, s) \in \mathcal{D}$, on which $p_\theta$ was trained, keep their FreeSurfer anatomy. With $\ell_\phi$ the CORN loss of one scan,
\begin{equation}\gridsmash{%
  \mathcal{L}(\phi) = \sum_{\mathcal{D}} \ell_\phi(x, y, s) + \sum_{\hat{\mathcal{D}}} \mathbb{E}_{\hat{y} \sim p_\theta(y \mid \hat{x})}\, \ell_\phi(\hat{x}, \hat{y}, s').
  }%
  \label{eq:sampled_training}
\end{equation}

\section{Dataset}
\label{sec:dataset}

\subsection{Data acquisition and preprocessing}
\label{sec:data:preprocessing}
\paragraph{Acquisition.}
We use 167 [$^{18}$F]MK-6240 Tau-PET scans of 152 subjects from two scanner sites that differ in hardware and reconstruction, with 136 scans of 123 subjects and 31 scans of 29 subjects.
Each scan averages four 5-min frames from 90 to 110 min after injection. Each site's IRB approved or oversaw their research use, and all participants or their representatives gave written informed consent.%
\paragraph{Preprocessing.}
\looseness=1 %
We process both sites with the same pipeline. We segment each subject's T1-weighted MRI with FreeSurfer~\cite{fischl2012freesurfer}, register the PET to it, and convert it to SUVR, $\mathrm{SUVR}(v) = \mathrm{SUV}(v) / \overline{\mathrm{SUV}}_{\text{cereb}}$, with the eroded cerebellar gray matter as reference.
From the segmentation we build the six Braak ROIs $\{R_k\}_{k=1}^{6}$ from Desikan--Killiany parcels as in PET Braak staging~\cite{scholl2016pet}.
We also extract the cerebellar gray matter and off-target tissue. \sysname uses these FreeSurfer labels only in training; at test time it sees only the PET (Sec.~\ref{sec:exp:setup}).

\subsection{Synthetic data generation}
\label{sec:data:synth}
Real labeled scans are few and skewed across stages (66, 31, 1, 11, 8, 22 and 28 scans at Braak 0 to VI, plotted in the supplement), so in every cross-validation fold our generator, \augname, adds synthetic scans made from that fold's training scans only, until real + synthetic training scans reach 200 per stage (Figs.~\ref{fig:synth_examples} and~\ref{fig:data_pipeline}). We keep a synthetic scan only if the expert rule (Sec.~\ref{sec:data:splits}) assigns it exactly its intended stage. Every stage keeps the fold's mix of the two sites to avoid site-related bias in staging.

\begin{figure*}[t]
  \centering
  \includegraphics[width=\textwidth]{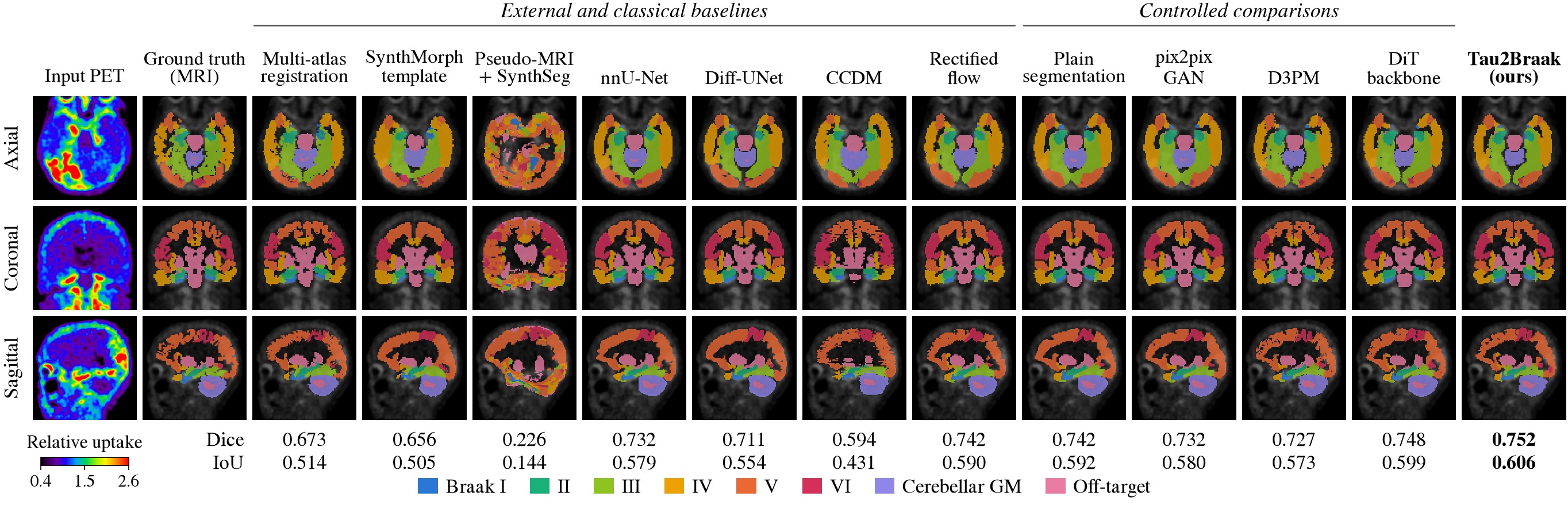}
  \caption{\textbf{Anatomy predicted from Tau-PET} for a held-out Braak VI scan, overlaid on the PET scan. The input is the PET divided by its median head uptake, as the model sees it. Mean Braak I--VI Dice and intersection over union (IoU) over the whole volume are shown.}
  \label{fig:anatomy}
\end{figure*}
\paragraph{Re-anatomization.}
Every synthetic scan starts from a real training scan $(x, y)$ re-anatomized into another training subject's head shape by a deformation $\varphi$, $(x, y) \mapsto (x \circ \varphi,\, y \circ \varphi)$, so the PET and its anatomy stay consistent. We take $\varphi = A + \alpha(\varphi_0 - A)$, with $\varphi_0$ the label-driven registration through a reference anatomy of the fold, rescaled to keep the scan's brain volume, $A$ its affine part and $\alpha \sim \mathcal{U}(0, 0.4)$, and restore the PET's noise texture after resampling.{} A re-anatomized scan keeps its stage and serves as a synthetic scan or as a canvas for insertion or removal. 

\paragraph{Hotspot insertion.}
To synthesize a scan at stage $s'$, we insert Tau hotspots $E_k$ into a re-anatomized training scan $x$ whose stage is at most $s'$.
For typical scans (90\%), the hotspots follow the Braak sequence, filling regions~I to $s'$. Atypical scans (10\%) receive Tau only in the target region $R_{s'}$.
Hotspot volumes, peak SUVRs and their focal or diffuse spread follow the hotspots the expert rule counts in the fold's real training scans.
A region's hotspots are mirrored into the other hemisphere with the left--right volume ratio of real scans of that stage.
The generated volume is $\hat{x} = x + \sum_k E_k$, with its noise scaled like count noise.%

\paragraph{Hotspot removal.}
\looseness=1 %
To lower a scan from stage $s$ to $s' < s$, we clip the smoothed uptake of regions $\{R_k\}_{k=s'+1}^{s}$ within 6\,mm of every voxel the rule counts there to a ceiling just above the structure's level in the fold's healthy training scans, until the rule gives at most $s'$, so the scan keeps its off-target binding and natural variation (the supplement gives the formulas).
We then rescale the noise like Poisson noise, and the result can receive new hotspots.%

\paragraph{Topology-guided Tau propagation graph.}
\label{sec:method:graph}
A weighted undirected graph $\mathcal{G} = (\mathcal{V}, \mathcal{E}, \mathbf{W})$ encodes the spatial
hierarchy of Braak progression over the Braak parcels. The weight $\mathbf{W}_{ij}$ is the Pearson correlation of mean SUVRs of parcels $i$ and $j$ across the fold's training scans.
Within each Braak region, a parcel's weight is how often real scans of that stage carry a counted hotspot there, damped with its shortest-path distance from the entorhinal cortex (edge length $1 - \mathbf{W}_{ij}$). Thus, hotspots follow the Braak cascade.

\subsection{Labels and splits}
\label{sec:data:splits}
\looseness=1 %
Our experts read the Braak stage from focal hotspots with $\mathrm{SUVR} \geq 1.3$. With $V_k$ the hotspot volume in Braak region $R_k$ (Sec.~\ref{sec:data:preprocessing}), $s = \max(\{0\} \cup \{k : V_k \geq m_k\})$, and the 4-class labels{} group 0, I--II, III--IV and V--VI. We propose an objective expert rule that applies this protocol to the SUVR image and the FreeSurfer Braak map, with minimum sizes $m_k$ and a test{} against spill-in from the skull (the supplement gives each step). It agrees with the two experts' individual visual reads on 71\% of the internal scans. We use subject-level 5-fold cross-validation over all scans stratified by stage and site, and keep each subject's scans in one fold. Each fold has a 67/13/20\% train/validation/test split.

\begin{table}[t]\vspace*{2.3pt}%
\centering
\caption{\textbf{Anatomy prediction} from Tau-PET over Braak I--VI on all five folds (167 test scans).}
\label{tab:anatomy}\providecommand{\pmsd}[1]{{\scriptsize$\pm$#1}}%
\vspace{-2.8pt}%
\setlength{\tabcolsep}{2.5pt}
\scalebox{0.596}{%
\begin{tabular*}{1.678\linewidth}{@{\extracolsep{\fill}}lccccc}
\toprule 
\textbf{Method} & \textbf{Dice}\,$\uparrow$ & \textbf{IoU}\,$\uparrow$ & \textbf{HD95}\,$\downarrow$ & \textbf{ICC}\,$\uparrow$ & \textbf{Err.}\,$\downarrow$ \\ 
\midrule 
Multi-atlas~\cite{heckemann2006multiatlas} & 0.671\pmsd{0.005} & 0.510\pmsd{0.005} & 4.30\pmsd{0.11} & 0.985\pmsd{0.005} & 3.5\pmsd{0.3} \\ 
SynthMorph~\cite{hoffmann2022synthmorph} & 0.637\pmsd{0.017} & 0.478\pmsd{0.015} & 5.25\pmsd{0.19} & 0.984\pmsd{0.006} & 4.0\pmsd{0.4} \\ 
Pseudo-MRI~\cite{choi2018pseudomri,billot2023synthseg} & 0.459\pmsd{0.023} & 0.310\pmsd{0.018} & 12.69\pmsd{1.93} & 0.876\pmsd{0.011} & 13.3\pmsd{1.2} \\ 
nnU-Net~\cite{isensee2021nnunet} & 0.744\pmsd{0.005} & 0.597\pmsd{0.006} & 4.00\pmsd{0.09} & 0.989\pmsd{0.004} & 2.8\pmsd{0.4} \\ 
Diff-UNet~\cite{xing2023diffunet} & 0.721\pmsd{0.004} & 0.568\pmsd{0.004} & 4.55\pmsd{0.10} & 0.988\pmsd{0.005} & 3.1\pmsd{0.3} \\ 
CCDM~\cite{zbinden2023ccdm} & 0.586\pmsd{0.021} & 0.424\pmsd{0.020} & 6.09\pmsd{0.77} & 0.963\pmsd{0.022} & 5.4\pmsd{1.0} \\ 
Plain segmentation~\cite{cicek2016unet3d} & 0.743\pmsd{0.004} & 0.597\pmsd{0.006} & 4.04\pmsd{0.08} & 0.990\pmsd{0.004} & 2.8\pmsd{0.3} \\ 
pix2pix GAN~\cite{isola2017pix2pix} & 0.741\pmsd{0.004} & 0.592\pmsd{0.006} & 3.99\pmsd{0.08} & 0.990\pmsd{0.004} & 2.8\pmsd{0.3} \\ 
D3PM~\cite{austin2021d3pm} & 0.724\pmsd{0.005} & 0.572\pmsd{0.006} & 3.90\pmsd{0.10} & 0.990\pmsd{0.003} & 2.8\pmsd{0.2} \\ 
Rectified flow~\cite{liu2023rectified} & \textbf{0.745}\pmsd{0.003} & \textbf{0.598}\pmsd{0.003} & 3.81\pmsd{0.05} & 0.990\pmsd{0.004} & 2.8\pmsd{0.3} \\ 
DiT backbone~\cite{peebles2023dit} & 0.741\pmsd{0.003} & 0.593\pmsd{0.004} & 3.86\pmsd{0.09} & \textbf{0.991}\pmsd{0.002} & 2.8\pmsd{0.3} \\ 
\midrule 
\rowcolor{oursrow}
\oursfill\textbf{DFM (\sysname)}~\cite{gat2024dfm} & \textbf{0.745}\pmsd{0.003} & \textbf{0.598}\pmsd{0.004} & \textbf{3.79}\pmsd{0.06} & \textbf{0.991}\pmsd{0.003} & \textbf{2.6}\pmsd{0.2} \\ 
\bottomrule 
\end{tabular*}}
\par\vspace{-2.3pt}\end{table}
\begin{table*}[t]
\centering
\caption{\textbf{\sysname staging} against the expert labels, in subject-level 5-fold cross-validation on the internal dataset and with the five fold models on ADNI4 and NACC. Here, CNN means \benchname. All staging networks train on real and synthetic internal scans.}
\label{tab:main}\providecommand{\pmsd}[1]{{\scriptsize$\pm$#1}}%
\setlength{\tabcolsep}{3pt}
\vspace{-8pt}%
\scalebox{0.596}{%
\setlength{\tabcolsep}{2pt}\begin{tabular*}{1.678\textwidth}{@{\extracolsep{\fill}}lccccccccccccccccc}
\toprule 
 & & \multicolumn{8}{c}{\textbf{Internal dataset} (167 scans)} & \multicolumn{4}{c}{\textbf{ADNI4} (151 scans)} & \multicolumn{4}{c}{\textbf{NACC} (491 scans)} \\ 
\cmidrule(lr){3-10} \cmidrule(lr){11-14} \cmidrule(lr){15-18}
\textbf{Method} & \textbf{MRI-free} & \textbf{Acc$_7$}\,\%\,$\uparrow$ & \textbf{Acc$_4$}\,\%\,$\uparrow$ & \textbf{Bal.}\,\%\,$\uparrow$
  & \textbf{F1}\,$\uparrow$ & \textbf{QWK}\,$\uparrow$ & \textbf{MAE}\,$\downarrow$
  & \textbf{AUC}\,$\uparrow$ & \textbf{Brier}\,$\downarrow$ & \textbf{Acc$_7$}\,\%\,$\uparrow$ & \textbf{Acc$_4$}\,\%\,$\uparrow$ & \textbf{QWK}\,$\uparrow$ & \textbf{AUC}\,$\uparrow$ & \textbf{Acc$_7$}\,\%\,$\uparrow$ & \textbf{Acc$_4$}\,\%\,$\uparrow$ & \textbf{QWK}\,$\uparrow$ & \textbf{AUC}\,$\uparrow$ \\
\midrule
\multicolumn{18}{l}{\textit{(a) MRI-based readers (FreeSurfer regions at test time)}} \\%
MRI + CNN                                                           &  \xmark  & 77.8\pmsd{2.1} & 83.9\pmsd{3.9} & 58.0\pmsd{6.7} & 0.57\pmsd{0.07} & 0.91\pmsd{0.05} & 0.37\pmsd{0.09} & 0.95\pmsd{0.02} & 0.35\pmsd{0.03} & 70.2\pmsd{2.8} & 75.4\pmsd{2.5} & 0.88\pmsd{0.02} & 0.91\pmsd{0.02} & 57.1\pmsd{4.4} & 60.9\pmsd{4.3} & 0.69\pmsd{0.11} & 0.86\pmsd{0.03} \\ 
MRI + random forest                                                 &  \xmark  & 76.3\pmsd{4.3} & 83.1\pmsd{3.8} & 60.0\pmsd{4.2} & 0.57\pmsd{0.05} & 0.88\pmsd{0.05} & 0.46\pmsd{0.10} & 0.90\pmsd{0.05} & 0.34\pmsd{0.04} & 46.9\pmsd{4.2} & 54.0\pmsd{3.2} & 0.78\pmsd{0.11} & 0.83\pmsd{0.02} & 45.5\pmsd{3.9} & 50.2\pmsd{4.6} & 0.67\pmsd{0.08} & 0.79\pmsd{0.02} \\ 
MRI + cutoffs~\cite{pascoal2020mk6240,therriault2022biomarker}      &  \xmark  & 55.9\pmsd{3.9} & 62.3\pmsd{4.3} & 29.5\pmsd{2.7} & 0.29\pmsd{0.03} & 0.65\pmsd{0.09} & 1.03\pmsd{0.13} & -- & -- & 68.2\pmsd{0.0} & 74.8\pmsd{0.0} & 0.79\pmsd{0.00} & -- & 65.4\pmsd{0.0} & 68.0\pmsd{0.0} & 0.60\pmsd{0.00} & -- \\ 
\midrule
\multicolumn{18}{l}{\textit{(b) PET only}} \\
DenseNet121~\cite{huang2017densenet}                                &  \cmark  & 68.4\pmsd{5.8} & 76.0\pmsd{5.3} & 54.6\pmsd{4.8} & 0.52\pmsd{0.06} & 0.85\pmsd{0.08} & 0.60\pmsd{0.17} & 0.85\pmsd{0.04} & 0.53\pmsd{0.09} & 56.8\pmsd{4.6} & 63.7\pmsd{3.1} & 0.72\pmsd{0.07} & 0.84\pmsd{0.03} & 53.9\pmsd{2.6} & 58.2\pmsd{2.0} & 0.62\pmsd{0.04} & 0.80\pmsd{0.01} \\ 
ResNet-18~\cite{he2016resnet}                                       &  \cmark  & 66.3\pmsd{4.1} & 76.3\pmsd{4.2} & 49.6\pmsd{10.0} & 0.48\pmsd{0.07} & 0.87\pmsd{0.03} & 0.57\pmsd{0.08} & 0.83\pmsd{0.07} & 0.56\pmsd{0.07} & 55.2\pmsd{6.0} & 61.7\pmsd{6.9} & 0.75\pmsd{0.11} & 0.85\pmsd{0.02} & 56.7\pmsd{7.0} & 61.2\pmsd{6.3} & 0.65\pmsd{0.07} & 0.81\pmsd{0.03} \\ 
ResNet-50~\cite{he2016resnet}                                       &  \cmark  & 65.9\pmsd{2.0} & 73.1\pmsd{5.8} & 52.3\pmsd{8.8} & 0.50\pmsd{0.05} & 0.86\pmsd{0.08} & 0.60\pmsd{0.16} & 0.84\pmsd{0.06} & 0.58\pmsd{0.06} & 50.7\pmsd{10.2} & 56.0\pmsd{10.5} & 0.70\pmsd{0.07} & 0.84\pmsd{0.03} & 53.8\pmsd{4.7} & 58.4\pmsd{4.5} & 0.64\pmsd{0.03} & 0.80\pmsd{0.02} \\ 
CNN, no anatomy                                                     &  \cmark  & 50.5\pmsd{5.9} & 54.5\pmsd{7.3} & 28.5\pmsd{5.6} & 0.21\pmsd{0.04} & 0.57\pmsd{0.17} & 1.35\pmsd{0.37} & 0.64\pmsd{0.09} & 0.65\pmsd{0.06} & 52.3\pmsd{8.8} & 56.4\pmsd{7.4} & 0.44\pmsd{0.15} & 0.64\pmsd{0.04} & 49.8\pmsd{4.8} & 52.5\pmsd{3.9} & 0.28\pmsd{0.08} & 0.61\pmsd{0.03} \\ 
\midrule
\multicolumn{18}{l}{\textit{(c) MRI-free anatomy (CNN trained on each method's own predicted anatomy, as in Eq.~\ref{eq:sampled_training})}} \\
Template + cutoffs~\cite{pascoal2020mk6240,carlson2024mrifree}      &  \cmark  & 46.9\pmsd{3.8} & 53.7\pmsd{7.6} & 23.2\pmsd{2.3} & 0.22\pmsd{0.02} & 0.64\pmsd{0.12} & 1.14\pmsd{0.20} & -- & -- & 58.0\pmsd{2.0} & 64.5\pmsd{2.2} & 0.74\pmsd{0.01} & -- & 57.6\pmsd{1.1} & 60.7\pmsd{1.2} & 0.57\pmsd{0.01} & -- \\ 
Multi-atlas~\cite{heckemann2006multiatlas} + CNN &  \cmark  & 71.3\pmsd{5.4} & 76.3\pmsd{4.3} & 49.0\pmsd{8.8} & 0.49\pmsd{0.08} & 0.89\pmsd{0.04} & 0.50\pmsd{0.11} & 0.91\pmsd{0.01} & 0.44\pmsd{0.05} & 63.5\pmsd{1.8} & 68.6\pmsd{1.5} & 0.85\pmsd{0.02} & 0.88\pmsd{0.01} & 58.6\pmsd{5.5} & 61.2\pmsd{3.2} & 0.74\pmsd{0.03} & 0.84\pmsd{0.01} \\ 
SynthMorph~\cite{hoffmann2022synthmorph} + CNN                      &  \cmark  & 67.0\pmsd{7.7} & 72.4\pmsd{6.9} & 47.8\pmsd{8.5} & 0.48\pmsd{0.09} & 0.88\pmsd{0.02} & 0.54\pmsd{0.09} & 0.88\pmsd{0.04} & 0.52\pmsd{0.11} & 69.0\pmsd{1.7} & 72.5\pmsd{1.6} & 0.87\pmsd{0.02} & 0.86\pmsd{0.03} & 59.3\pmsd{3.8} & 63.4\pmsd{3.5} & 0.73\pmsd{0.02} & 0.84\pmsd{0.02} \\ 
Pseudo-MRI~\cite{choi2018pseudomri,billot2023synthseg} + CNN        &  \cmark  & 45.1\pmsd{7.2} & 50.6\pmsd{11.0} & 25.5\pmsd{9.9} & 0.19\pmsd{0.11} & 0.37\pmsd{0.34} & 1.66\pmsd{0.51} & 0.69\pmsd{0.06} & 0.71\pmsd{0.08} & 51.5\pmsd{9.7} & 54.7\pmsd{8.9} & 0.29\pmsd{0.32} & 0.60\pmsd{0.16} & 48.6\pmsd{9.3} & 51.6\pmsd{7.4} & 0.24\pmsd{0.25} & 0.61\pmsd{0.11} \\ 
nnU-Net~\cite{isensee2021nnunet} + CNN                              &  \cmark  & 77.0\pmsd{4.6} & 83.5\pmsd{6.5} & 59.6\pmsd{5.5} & 0.56\pmsd{0.08} & 0.91\pmsd{0.04} & 0.39\pmsd{0.12} & 0.93\pmsd{0.02} & 0.35\pmsd{0.08} & 71.1\pmsd{1.6} & 75.8\pmsd{0.8} & 0.89\pmsd{0.01} & \textbf{0.91}\pmsd{0.02} & 62.9\pmsd{7.4} & 67.4\pmsd{7.3} & 0.76\pmsd{0.02} & 0.86\pmsd{0.03} \\ 
Diff-UNet~\cite{xing2023diffunet} + CNN                             &  \cmark  & 76.0\pmsd{2.8} & 82.4\pmsd{4.2} & 58.8\pmsd{7.4} & 0.56\pmsd{0.06} & 0.90\pmsd{0.04} & 0.41\pmsd{0.10} & 0.92\pmsd{0.03} & 0.40\pmsd{0.06} & 67.4\pmsd{3.8} & 72.6\pmsd{3.2} & 0.86\pmsd{0.02} & 0.89\pmsd{0.02} & 56.3\pmsd{9.7} & 60.8\pmsd{9.9} & 0.70\pmsd{0.02} & 0.83\pmsd{0.04} \\ 
CCDM~\cite{zbinden2023ccdm} + CNN                                   &  \cmark  & 72.7\pmsd{7.2} & 78.8\pmsd{7.9} & 55.8\pmsd{16.6} & 0.55\pmsd{0.15} & 0.86\pmsd{0.11} & 0.54\pmsd{0.28} & 0.90\pmsd{0.05} & 0.41\pmsd{0.09} & 62.5\pmsd{2.0} & 66.4\pmsd{2.4} & 0.71\pmsd{0.10} & 0.84\pmsd{0.04} & 59.3\pmsd{1.5} & 63.4\pmsd{2.1} & 0.65\pmsd{0.08} & 0.81\pmsd{0.04} \\ 
\midrule
\multicolumn{18}{l}{\textit{(d) Controlled comparisons (same U-Net or same objective; CNN trained on each method's own predicted anatomy, as in Eq.~\ref{eq:sampled_training})}} \\
Plain segmentation~\cite{cicek2016unet3d} + CNN  &  \cmark  & 76.7\pmsd{5.3} & 82.8\pmsd{5.0} & 58.3\pmsd{10.6} & 0.57\pmsd{0.09} & 0.91\pmsd{0.04} & 0.40\pmsd{0.10} & \textbf{0.94}\pmsd{0.01} & 0.36\pmsd{0.06} & 69.3\pmsd{3.3} & 75.1\pmsd{4.4} & 0.87\pmsd{0.03} & 0.90\pmsd{0.02} & 64.8\pmsd{5.6} & 69.0\pmsd{5.0} & 0.75\pmsd{0.04} & 0.87\pmsd{0.02} \\ 
pix2pix GAN~\cite{isola2017pix2pix} + CNN  &  \cmark  & 78.1\pmsd{3.2} & 85.3\pmsd{4.4} & 57.0\pmsd{4.6} & 0.54\pmsd{0.05} & 0.89\pmsd{0.05} & 0.40\pmsd{0.11} & 0.93\pmsd{0.02} & 0.36\pmsd{0.06} & 70.3\pmsd{0.9} & 75.2\pmsd{1.7} & 0.87\pmsd{0.03} & 0.90\pmsd{0.02} & 66.2\pmsd{3.2} & 70.1\pmsd{3.2} & 0.76\pmsd{0.01} & 0.87\pmsd{0.01} \\ 
D3PM~\cite{austin2021d3pm} + CNN  &  \cmark  & 76.0\pmsd{6.2} & 81.0\pmsd{6.5} & 60.3\pmsd{14.2} & 0.59\pmsd{0.14} & 0.88\pmsd{0.04} & 0.46\pmsd{0.13} & 0.93\pmsd{0.03} & 0.38\pmsd{0.07} & 68.2\pmsd{1.6} & 73.2\pmsd{1.1} & 0.87\pmsd{0.02} & \textbf{0.91}\pmsd{0.01} & 66.2\pmsd{3.3} & 70.2\pmsd{3.3} & 0.75\pmsd{0.03} & 0.87\pmsd{0.01} \\ 
Rectified flow~\cite{liu2023rectified} + CNN  &  \cmark  & 77.8\pmsd{4.6} & 83.1\pmsd{4.6} & 61.1\pmsd{6.0} & 0.59\pmsd{0.08} & 0.91\pmsd{0.02} & 0.38\pmsd{0.07} & \textbf{0.94}\pmsd{0.02} & 0.36\pmsd{0.05} & 68.2\pmsd{1.6} & 73.2\pmsd{1.6} & 0.86\pmsd{0.04} & 0.90\pmsd{0.02} & 62.6\pmsd{6.2} & 66.6\pmsd{6.2} & 0.75\pmsd{0.03} & 0.86\pmsd{0.03} \\ 
DiT backbone~\cite{peebles2023dit} + CNN  &  \cmark  & 78.8\pmsd{4.8} & 84.6\pmsd{4.8} & 61.8\pmsd{8.0} & 0.60\pmsd{0.07} & 0.91\pmsd{0.05} & 0.38\pmsd{0.11} & 0.93\pmsd{0.02} & 0.37\pmsd{0.07} & 69.3\pmsd{1.9} & 74.7\pmsd{2.1} & 0.87\pmsd{0.02} & 0.90\pmsd{0.01} & 65.0\pmsd{4.7} & 69.0\pmsd{5.2} & 0.76\pmsd{0.03} & \textbf{0.88}\pmsd{0.01} \\ 
\midrule
\multicolumn{18}{l}{\textit{(e) Ours (CNN trained on the method's own predicted anatomy, as in Eq.~\ref{eq:sampled_training})}} \\
\rowcolor{oursrowlight}
\oursfilllight\textbf{DFM + expert rule}                                                   &  \cmark  & 76.0\pmsd{3.7} & 82.1\pmsd{5.4} & 65.7\pmsd{9.0} & 0.62\pmsd{0.10} & 0.85\pmsd{0.08} & 0.54\pmsd{0.18} & -- & -- & 61.1\pmsd{2.2} & 66.8\pmsd{2.5} & 0.66\pmsd{0.06} & -- & 61.1\pmsd{1.0} & 64.7\pmsd{1.1} & 0.61\pmsd{0.03} & -- \\ 
\rowcolor{oursrowmid}
\oursfillmid\textbf{DFM + CNN}                                                &  \cmark  & 79.2\pmsd{5.9} & 83.5\pmsd{5.5} & 65.1\pmsd{12.2} & 0.63\pmsd{0.14} & 0.90\pmsd{0.04} & 0.40\pmsd{0.13} & 0.93\pmsd{0.03} & 0.37\pmsd{0.07} & 71.3\pmsd{1.3} & 76.6\pmsd{1.6} & 0.89\pmsd{0.01} & \textbf{0.91}\pmsd{0.02} & 66.4\pmsd{2.7} & 70.3\pmsd{3.1} & 0.76\pmsd{0.02} & 0.87\pmsd{0.02} \\ 
\rowcolor{oursrow}
\oursfill\textbf{\quad + rule rollouts (\sysname)} &  \cmark  & \textbf{84.9}\pmsd{4.9} & \textbf{89.6}\pmsd{3.5} & \textbf{72.3}\pmsd{14.1} & \textbf{0.71}\pmsd{0.15} & \textbf{0.97}\pmsd{0.02} & \textbf{0.21}\pmsd{0.09} & 0.92\pmsd{0.04} & \textbf{0.28}\pmsd{0.09} & \textbf{77.1}\pmsd{2.3} & \textbf{80.5}\pmsd{2.2} & \textbf{0.94}\pmsd{0.01} & 0.90\pmsd{0.03} & \textbf{69.8}\pmsd{1.6} & \textbf{72.8}\pmsd{1.4} & \textbf{0.77}\pmsd{0.01} & 0.81\pmsd{0.02} \\
\bottomrule
\end{tabular*}}
\end{table*}
\begin{table}[t] 
\centering 
\caption{\textbf{Cost and synthetic data.} Parameters, NFE (network evaluations), time in seconds ($^\dagger$on CPU) and internal Acc$_7$ (\%) without (Real) and with (+Syn) synthetic scans.} 
\label{tab:efficiency}\label{tab:synth_all}\providecommand{\pmsd}[1]{{\scriptsize$\pm$#1}}\providecommand{\rsmid}[1]{\raisebox{.5\normalbaselineskip}[0pt][0pt]{#1}}%
\vspace{-9pt}%
\setlength{\tabcolsep}{2.5pt} 
\scalebox{0.596}{\begin{tabular*}{1.678\linewidth}{@{\extracolsep{\fill}}lccccc} 
\toprule 
\textbf{Method} & \textbf{Parameters} & \textbf{NFE}\,$\downarrow$ & \textbf{Time (s)}\,$\downarrow$ & \textbf{Real} & \textbf{+Syn} \\ 
\midrule 
FreeSurfer on MRI~\cite{fischl2012freesurfer} & -- & -- & 4--7\,h$^\dagger$~\cite{henschel2020fastsurfer} & 77.8\pmsd{3.8} & 77.8\pmsd{2.1} \\ 
DenseNet121~\cite{huang2017densenet} & 11.2M & \textbf{1} & 0.02 & 57.3\pmsd{5.7} & 68.4\pmsd{5.8} \\ 
ResNet-18~\cite{he2016resnet} & 33.2M & \textbf{1} & \textbf{0.003} & 58.4\pmsd{4.1} & 66.3\pmsd{4.1} \\ 
ResNet-50~\cite{he2016resnet} & 46.2M & \textbf{1} & 0.007 & 54.8\pmsd{3.8} & 65.9\pmsd{2.0} \\ 
Multi-atlas~\cite{heckemann2006multiatlas} & 39.4M & 5 & 746$^\dagger$ & 72.0\pmsd{4.8} & 71.3\pmsd{5.4} \\ 
SynthMorph~\cite{hoffmann2022synthmorph} & 39.4M & \textbf{1} & 131$^\dagger$ & 67.0\pmsd{8.8} & 67.0\pmsd{7.7} \\ 
Pseudo-MRI~\cite{choi2018pseudomri,billot2023synthseg} & 234M & 2 & 86$^\dagger$ & 45.9\pmsd{4.5} & 45.1\pmsd{7.2} \\ 
nnU-Net~\cite{isensee2021nnunet} & 62.8M & 8 & 0.31 & 75.2\pmsd{5.7} & 77.0\pmsd{4.6} \\ 
Diff-UNet~\cite{xing2023diffunet} & 38.4M & 80 & 7.1 & 74.9\pmsd{5.0} & 76.0\pmsd{2.8} \\ 
CCDM~\cite{zbinden2023ccdm} & 5.7M & 2000 & 100 & 69.9\pmsd{8.5} & 72.7\pmsd{7.2} \\ 
Plain segmentation~\cite{cicek2016unet3d} & 30M & \textbf{1} & 0.05 & 75.6\pmsd{4.1} & 76.7\pmsd{5.3} \\ 
pix2pix GAN~\cite{isola2017pix2pix} & 30M & 8 & 0.22 & 76.7\pmsd{4.7} & 78.1\pmsd{3.2} \\ 
D3PM~\cite{austin2021d3pm} & 30M & 200 & 5.5 & 74.5\pmsd{4.4} & 76.0\pmsd{6.2} \\ 
Rectified flow~\cite{liu2023rectified} & 30M & 48 & 1.3 & 74.9\pmsd{4.8} & 77.8\pmsd{4.6} \\ 
DiT backbone~\cite{peebles2023dit} & 23.9M & 48 & 1.8 & 74.5\pmsd{4.9} & 78.8\pmsd{4.8} \\ 
\midrule 
\rowcolor{oursrow} 
\oursfill\textbf{DFM (\sysname)}~\cite{gat2024dfm} & 30M & 48 & 1.3 & & \\ 
\rowcolor{oursrow}
\oursfill\quad + \benchname & 3.6M & 16 & 2.8 & \rsmid{75.6\pmsd{6.6}} & \rsmid{79.2\pmsd{5.9}} \\ %
\rowcolor{oursrow}
\oursfill\quad + rule rollouts & -- & 48 & 1.3\,+\,9.0$^\dagger$ & \textbf{81.4}\pmsd{6.8} & \textbf{84.9}\pmsd{4.9} \\ %
\bottomrule 
\end{tabular*}}
\end{table} 
\begin{table}[t]%
  \centering
  \includegraphics[width=0.93\linewidth]{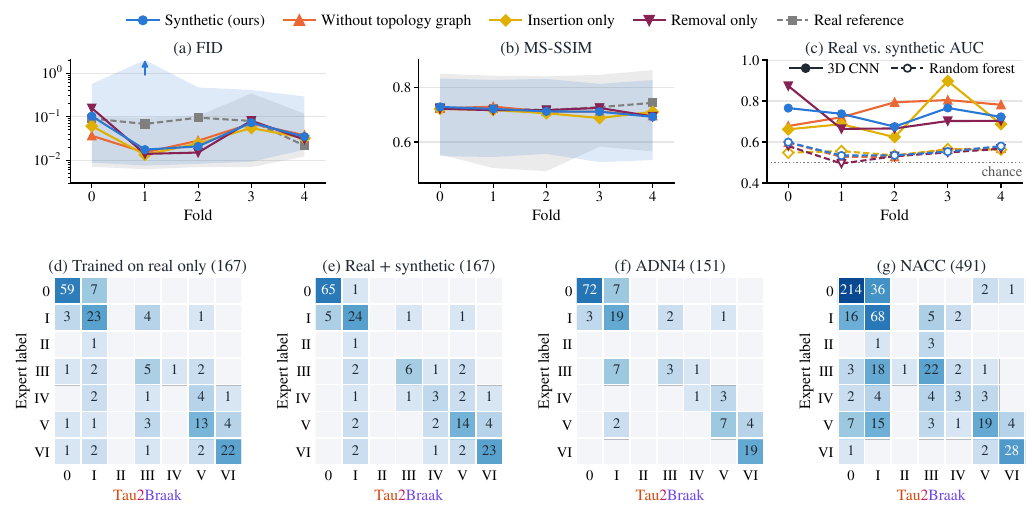}%
  \captionof{figure}{\textbf{Synthetic data and staging errors.} (a)--(c) FID, MS-SSIM and real-vs-synthetic AUC per fold for our synthetic set, three ablations and real scans. (d)--(g) Stages from \sysname's network for pooled real scans, trained without (d) or with (e) synthetic scans, and from \sysname with rule rollouts for ADNI4 (f) and NACC (g), averaging the five fold models.}
  \label{fig:synth}
\captionsetup{singlelinecheck=false}%
\captionof{table}{\textbf{External anatomy} against FreeSurfer on the MRI.}
\label{tab:external}\providecommand{\pmsd}[1]{{\scriptsize$\pm$#1}}%
\setlength{\tabcolsep}{3pt}
\scalebox{0.596}{%
\begin{tabular*}{1.678\linewidth}{@{\extracolsep{\fill}}lcccccc}
\toprule 
 & \multicolumn{3}{c}{\textbf{ADNI4}} & \multicolumn{3}{c}{\textbf{NACC}} \\ 
\cmidrule(lr){2-4} \cmidrule(lr){5-7} 
\textbf{Method} & \textbf{Dice}\,$\uparrow$ & \textbf{HD95}\,$\downarrow$ & \textbf{ICC}\,$\uparrow$ & \textbf{Dice}\,$\uparrow$ & \textbf{HD95}\,$\downarrow$ & \textbf{ICC}\,$\uparrow$ \\ 
\midrule 
Multi-atlas~\cite{heckemann2006multiatlas} & 0.634\pmsd{0.003} & 5.04\pmsd{0.06} & 0.971\pmsd{0.005} & 0.625\pmsd{0.003} & 5.07\pmsd{0.06} & 0.961\pmsd{0.002} \\ 
SynthMorph~\cite{hoffmann2022synthmorph} & 0.572\pmsd{0.013} & 6.65\pmsd{0.10} & 0.964\pmsd{0.004} & 0.577\pmsd{0.012} & 6.47\pmsd{0.09} & 0.950\pmsd{0.003} \\ 
Pseudo-MRI~\cite{choi2018pseudomri,billot2023synthseg} & 0.406\pmsd{0.016} & 19.76\pmsd{1.66} & 0.705\pmsd{0.082} & 0.434\pmsd{0.017} & 17.39\pmsd{1.47} & 0.623\pmsd{0.040} \\ 
nnU-Net~\cite{isensee2021nnunet} & 0.724\pmsd{0.002} & \textbf{4.43}\pmsd{0.03} & \textbf{0.979}\pmsd{0.001} & 0.707\pmsd{0.002} & 4.57\pmsd{0.02} & \textbf{0.968}\pmsd{0.001} \\ 
Diff-UNet~\cite{xing2023diffunet} & 0.679\pmsd{0.005} & 5.46\pmsd{0.17} & 0.971\pmsd{0.005} & 0.674\pmsd{0.004} & 5.56\pmsd{0.17} & 0.959\pmsd{0.004} \\ 
CCDM~\cite{zbinden2023ccdm} & 0.506\pmsd{0.038} & 9.00\pmsd{1.50} & 0.898\pmsd{0.030} & 0.518\pmsd{0.025} & 7.96\pmsd{0.83} & 0.917\pmsd{0.014} \\ 
Plain segmentation~\cite{cicek2016unet3d} & 0.714\pmsd{0.002} & 4.50\pmsd{0.01} & \textbf{0.979}\pmsd{0.002} & 0.702\pmsd{0.002} & 4.61\pmsd{0.02} & \textbf{0.968}\pmsd{0.001} \\ 
pix2pix GAN~\cite{isola2017pix2pix} & 0.711\pmsd{0.002} & 4.50\pmsd{0.02} & \textbf{0.979}\pmsd{0.002} & 0.697\pmsd{0.002} & 4.62\pmsd{0.02} & \textbf{0.968}\pmsd{0.001} \\ 
D3PM~\cite{austin2021d3pm} & 0.686\pmsd{0.002} & \textbf{4.43}\pmsd{0.02} & 0.978\pmsd{0.002} & 0.675\pmsd{0.001} & \textbf{4.52}\pmsd{0.02} & 0.967\pmsd{0.001} \\ 
Rectified flow~\cite{liu2023rectified} & 0.708\pmsd{0.003} & 4.55\pmsd{0.06} & 0.977\pmsd{0.003} & 0.699\pmsd{0.003} & 4.57\pmsd{0.04} & \textbf{0.968}\pmsd{0.001} \\ 
DiT backbone~\cite{peebles2023dit} & 0.703\pmsd{0.002} & 4.59\pmsd{0.03} & 0.977\pmsd{0.002} & 0.695\pmsd{0.002} & 4.63\pmsd{0.02} & 0.965\pmsd{0.002} \\ 
\midrule 
\rowcolor{oursrow} 
\oursfill\textbf{DFM (\sysname)} & \textbf{0.726}\pmsd{0.003} & 4.55\pmsd{0.07} & \textbf{0.979}\pmsd{0.002} & \textbf{0.710}\pmsd{0.003} & 4.57\pmsd{0.05} & \textbf{0.968}\pmsd{0.001} \\%
\bottomrule 
\end{tabular*}}
\end{table}
\section{Experiments and analysis}
\label{sec:experiments}%

\subsection{Setup and metrics}
\label{sec:exp:setup}

\looseness=2 %
We use the subject-level 5-fold cross-validation of Sec.~\ref{sec:data:splits}, configure on training data only, and report each staging model at its best epoch on the fold's validation set scans. Test PETs, internal and external, stay on their MRI grid for voxel-wise comparison with FreeSurfer. \sysname uses no MRI intensities or labels at test time.
We score staging against the expert labels with the metrics of Table~\ref{tab:main}, including 7-stage and 4-class accuracy (Acc$_7$, Acc$_4$), balanced accuracy (Bal.), macro-F1, quadratic weighted kappa (QWK)~\cite{cohen1968weighted}, mean absolute error (MAE) and the area under the receiver operating characteristic curve (AUC), and anatomy over the six Braak regions by Dice, IoU and 95th-percentile Hausdorff distance (HD95) against FreeSurfer and by the intraclass correlation (ICC)~\cite{shrout1979intraclass} and percentage error (Err.) of regional SUVRs with the MRI route, the standard check of MRI-free PET~\cite{carlson2024mrifree}.
The Brier score~\cite{brier1950verification} reflects both accuracy and calibration. We report the mean $\pm$ standard deviation (SD) over the five folds, with paired McNemar tests~\cite{mcnemar1947note} against \sysname, and the supplement adds subject-level bootstrap~\cite{efron1979bootstrap} 95\% intervals and defines all metrics. 

\paragraph{Baselines.}
\looseness=1 %
In Table~\ref{tab:main}, the MRI-based readers are our staging network, a random forest~\cite{breiman2001random} on regional SUVR features and the published [$^{18}$F]MK-6240 cut-off rule~\cite{pascoal2020mk6240,therriault2022biomarker}. The PET-only classifiers are DenseNet121~\cite{huang2017densenet}, ResNet-18 and ResNet-50~\cite{he2016resnet}, and our staging network without anatomy. Six MRI-free anatomy methods feed our staging network: multi-atlas registration~\cite{heckemann2006multiatlas}, a SynthMorph-registered PET template and atlas~\cite{hoffmann2022synthmorph,landau2023mrifree,carlson2024mrifree}, whose template also drives the cut-off rule, SynthSeg~\cite{billot2023synthseg,billot2023robust} on a pseudo-MRI~\cite{choi2018pseudomri}, nnU-Net~\cite{isensee2021nnunet}, Diff-UNet~\cite{xing2023diffunet} and CCDM~\cite{zbinden2023ccdm}. In (d), our U-Net is trained for plain segmentation~\cite{cicek2016unet3d} or as a pix2pix GAN~\cite{isola2017pix2pix}, D3PM~\cite{austin2021d3pm} or rectified flow~\cite{liu2023rectified}, and a DiT~\cite{peebles2023dit} replaces it under our objective. \sysname and all learned baselines in (c) and (d) are trained on PET-predicted regions and on the same folds.%

\begin{table*}[t] 
\centering 
\begin{minipage}[t]{0.34\textwidth}%
\centering 
\caption{\textbf{Anatomy model ablation.}} 
\label{tab:abl_anatomy}\providecommand{\pmsd}[1]{{\scriptsize$\pm$#1}}\providecommand{\rsmid}[1]{\raisebox{.5\normalbaselineskip}[0pt][0pt]{#1}} %
\setlength{\tabcolsep}{2.5pt} 
\vspace{-8pt}%
\scalebox{0.596}{\setlength{\tabcolsep}{0.4pt}\begin{tabular*}{1.678\linewidth}{@{\extracolsep{\fill}}lcccc} 
\toprule 
\textbf{Variant} & \textbf{Dice}\,$\uparrow$ & \textbf{Acc$_7$}\,$\uparrow$ & \textbf{F1}\,$\uparrow$ & \textbf{Time (s)}\,$\downarrow$ \\ 
\midrule 
One sample, no averaging & 0.724 & 78.8\pmsd{4.4} & \textbf{0.63}\pmsd{0.12} & \textbf{0.31} \\ 
Two sampling steps & 0.731 & 78.8\pmsd{5.2} & 0.59\pmsd{0.05} & 0.44 \\%
\midrule 
\rowcolor{oursrow} 
\oursfill\textbf{\sysname, true anatomy} & \textbf{0.745} & 77.7\pmsd{5.4} & 0.56\pmsd{0.07} & 1.3 \\ 
\rowcolor{oursrow} 
\oursfill\textbf{\sysname, sampled anatomy} & \textbf{0.745} & \textbf{79.2}\pmsd{5.9} & \textbf{0.63}\pmsd{0.14} & 1.3 \\ 
\bottomrule 
\end{tabular*}}
\end{minipage}\hfill 
\begin{minipage}[t]{0.31\textwidth}%
\centering 
\caption{\textbf{Reader and loss ablation.}} 
\label{tab:abl_staging}\providecommand{\pmsd}[1]{{\scriptsize$\pm$#1}} 
\setlength{\tabcolsep}{2.5pt} 
\vspace{-8pt}%
\scalebox{0.596}{\setlength{\tabcolsep}{1pt}\begin{tabular*}{1.678\linewidth}{@{\extracolsep{\fill}}lcccc} 
\toprule 
\textbf{Variant} & \textbf{Acc$_7$}\,$\uparrow$ & \textbf{Acc$_4$}\,$\uparrow$ & \textbf{F1}\,$\uparrow$ & \textbf{MAE}\,$\downarrow$ \\ 
\midrule 
Expert rule, no CNN & 76.0\pmsd{3.7} & 82.1\pmsd{5.4} & 0.62\pmsd{0.10} & 0.54\pmsd{0.18} \\ 
Rule rollouts, no CNN & 83.5\pmsd{6.5} & 87.8\pmsd{5.6} & \textbf{0.77}\pmsd{0.12} & 0.25\pmsd{0.12} \\
Tree on regional SUVRs & 73.8\pmsd{4.8} & 79.9\pmsd{2.7} & 0.59\pmsd{0.08} & 0.49\pmsd{0.10} \\ 
MSE regression & 73.8\pmsd{8.5} & 81.7\pmsd{7.6} & 0.60\pmsd{0.11} & 0.42\pmsd{0.12} \\ 
7-class cross-entropy & 72.0\pmsd{6.2} & 78.1\pmsd{5.9} & 0.56\pmsd{0.08} & 0.41\pmsd{0.08} \\ 
\midrule 
\rowcolor{oursrowmid}
\oursfillmid\textbf{\sysname{} (CORN)} & 79.2\pmsd{5.9} & 83.5\pmsd{5.5} & 0.63\pmsd{0.14} & 0.40\pmsd{0.13} \\ 
\rowcolor{oursrow}
\oursfill\textbf{\quad + rule rollouts} & \textbf{84.9}\pmsd{4.9} & \textbf{89.6}\pmsd{3.5} & 0.71\pmsd{0.15} & \textbf{0.21}\pmsd{0.09} \\
\bottomrule 
\end{tabular*}}
\end{minipage}\hfill 
\begin{minipage}[t]{0.325\textwidth} 
\centering 
\caption{\textbf{Synthetic data ablation.}} 
\label{tab:abl_synth}\providecommand{\pmsd}[1]{{\scriptsize$\pm$#1}} 
\setlength{\tabcolsep}{2.5pt} 
\vspace{-8pt}%
\scalebox{0.596}{\begin{tabular*}{1.678\linewidth}{@{\extracolsep{\fill}}lcccc} 
\toprule 
\textbf{Variant} & \textbf{Acc$_7$}\,$\uparrow$ & \textbf{Acc$_4$}\,$\uparrow$ & \textbf{F1}\,$\uparrow$ & \textbf{MAE}\,$\downarrow$ \\ 
\midrule 
Without synthetic data & 75.6\pmsd{6.6} & 80.3\pmsd{5.9} & 0.53\pmsd{0.06} & 0.50\pmsd{0.17} \\ %
Insertion only & 77.4\pmsd{5.5} & 82.4\pmsd{4.6} & 0.59\pmsd{0.14} & 0.39\pmsd{0.11} \\ 
Removal only & 76.0\pmsd{3.5} & 81.7\pmsd{3.5} & 0.55\pmsd{0.05} & 0.48\pmsd{0.15} \\ 
Without topology graph & 76.7\pmsd{6.9} & 83.1\pmsd{6.5} & 0.57\pmsd{0.09} & 0.38\pmsd{0.18} \\ 
Without re-anatomization & 76.2\pmsd{6.2} & 82.9\pmsd{6.8} & 0.52\pmsd{0.11} & 0.39\pmsd{0.14} \\%
100 per stage & 73.8\pmsd{7.0} & 78.1\pmsd{7.5} & 0.53\pmsd{0.09} & 0.51\pmsd{0.14} \\ 
400 per stage & \textbf{79.5}\pmsd{6.0} & \textbf{86.0}\pmsd{5.4} & \textbf{0.64}\pmsd{0.11} & \textbf{0.36}\pmsd{0.15} \\ 
\midrule 
\rowcolor{oursrow} 
\oursfill\textbf{\sysname, 200 per stage} & 79.2\pmsd{5.9} & 83.5\pmsd{5.5} & 0.63\pmsd{0.14} & 0.40\pmsd{0.13} \\ 
\bottomrule 
\end{tabular*}}
\end{minipage}\par\vspace{-1.5pt} 
\end{table*}%
\paragraph{Implementation details.}
\looseness=2 %
We train DFM and the anatomy baselines on each fold's real training scans for 50k iterations and keep the checkpoint with the best validation Dice. We train \benchname for 20 epochs on the fold's real\vadjust{\kern.6pt} + synthetic training scans. Both use AdamW,\vadjust{\kern.45pt} and train in 10\,h (DFM) and 5.5\,h (\benchname) on one\vadjust{\kern.3pt} 96\,GB NVIDIA RTX PRO 6000 GPU.\vadjust{\kern.15pt} The supplement lists all settings.
\subsection{Main staging results}
\label{sec:exp:main}
Given FreeSurfer regions, our staging network reproduces the expert labels for 77.8\% of scans at 7 stages and 83.9\% at 4 classes (Table~\ref{tab:main}).
With discrete flow matching anatomy and no MRI, \sysname's network does so for 79.2\% and 83.5\%. With rule rollouts, \sysname reaches 84.9\% and 89.6\%.
nnU-Net and Diff-UNet reach 77.0\% and 76.0\% with the staging network trained on predicted anatomy.
The MRI route or the strongest baselines differ modestly from \sysname's network internally (pooled $p \geq 0.13$).
The expert rule on the DFM regions alone reaches 76.0\% with second highest balanced accuracy. \sysname combines DFM, \benchname, and rule rollouts; rows (e) in Table~\ref{tab:main} separate their contributions.

\subsection{Anatomy prediction}
\label{sec:exp:anatomy}%
\looseness=2 %
Table~\ref{tab:anatomy} compares the predicted anatomy with the FreeSurfer-derived
regions, and Fig.~\ref{fig:anatomy} shows examples.
DFM ties the best segmenters, with a mean Braak Dice of 0.745 against 0.744 for nnU-Net and 0.671 for the best registration baseline. Its eight samples differ mostly at region boundaries, their disagreement flags anatomy errors (voxel AUROC 0.70 in the Braak regions), and their mode beats a single sample on every scan. TauStageCNN's stage varies by a median of 0.015 stages across samples, so only the rule rollouts (Sec.~\ref{sec:method:inference}) turn anatomical uncertainty into a usable signal. Ranked by rollout agreement, \sysname is right on 96.4\%, 95.5\% and 87.5\% of the half of internal, ADNI4 and NACC scans it trusts most, against 90.5\%, 91.8\% and 81.3\% for its network ranked by its own confidence (Fig.~\ref{fig:rollouts}).
Plain segmentation with the same U-Net reaches a similar Dice (0.743) and a 7-stage accuracy of 76.7\% against 79.2\%, while \sysname's network achieves better accuracies on ADNI4 and NACC (71.3\% and 66.4\% against 69.3\% and 64.8\%). Our sampling takes 1.3\,s per scan (Table~\ref{tab:efficiency}), 4.2 times faster than D3PM with the same network.

\makeatletter\def\cvprsubsection{\grid@beforedyn{10.5pt}{-1.5pt}\@startsection{subsection}{2}{\z@}{-1sp}{1.5pt}{\fontsize{11}{12}\selectfont\bfseries}}\makeatother%
\subsection{Synthetic data}
\label{sec:exp:synth}%
\makeatletter\def\cvprsubsection{\grid@before{10.5pt}{-1.5pt}\@startsection{subsection}{2}{\z@}{-1sp}{1.5pt}{\fontsize{11}{12}\selectfont\bfseries}}\makeatother%

\looseness=3 %
We assess the synthetic scans for realism and usefulness (Figs.~\ref{fig:synth}a--c and~\ref{fig:synth_examples}).
For realism, the Fr\'echet inception distance (FID)~\cite{heusel2017fid} on Med3D features~\cite{chen2019med3d} compares synthetic with real scans, and multi-scale structural similarity (MS-SSIM)~\cite{wang2003msssim} measures their diversity.
A random forest on 24 regional features tells synthetic from real scans of the same stage with an AUC of 0.56 (0.5 is chance), and a 3D CNN with an AUC of 0.73 (mean over folds).
For usefulness, we train the staging network on synthetic scans only and test it on real scans. On fold 0 it reaches 76.8\% 7-stage accuracy with our anatomy. We also
compare training with and without them (Table~\ref{tab:abl_synth}).

\subsection{External datasets}
\label{sec:exp:external}
\looseness=3 %
We test on two public [$^{18}$F]MK-6240 cohorts, ADNI4~\cite{adni_pet_core} with 151 scans and the Stan\-dard\-ized Cen\-tral\-ized Alz\-hei\-mer's and Related De\-men\-tias Neuro\-imag\-ing (SCAN) initiative of NACC~\cite{beekly2007nacc} with 491 scans. Both include PET scanners from three vendors. Data used in the preparation of this article were obtained from the Alzheimer's Disease Neuroimaging Initiative (ADNI) database (adni.loni.usc.edu). The ADNI was launched in 2003 as a public-private partnership, led by Principal Investigator Michael W. Weiner, MD\@. The primary goal of ADNI has been to test whether serial magnetic resonance imaging (MRI), positron emission tomography (PET), other biological markers, and clinical and neuropsychological assessment can be combined to measure the progression of mild cognitive impairment (MCI) and early Alzheimer's disease (AD)\@.{}
We preprocess them like internal scans (Sec.~\ref{sec:data:preprocessing}).
Our experts label these scans. We report the anatomy metrics against FreeSurfer (Table~\ref{tab:external}).
Every model runs unchanged with its fold's weights and settings.
Rule rollouts raise the 7-stage accuracy from 71.3\% for \sysname's network to 77.1\% on ADNI4 and from 66.4\% to 69.8\% on NACC (Table~\ref{tab:main}). Most disagreements are one stage apart (60\% on ADNI4, 53\% on NACC), primarily Braak 0 read as I. Larger ones mostly read Braak III as I or Braak V as 0 or I (Fig.~\ref{fig:synth}f,~g). %

\iftrue\makeatletter\def\cvprsubsection{\grid@beforedyn{10.5pt}{-1.5pt}\@startsection{subsection}{2}{\z@}{-1sp}{1.5pt}{\fontsize{11}{12}\selectfont\bfseries}}\makeatother\fi%
\subsection{Ablation study}
\label{sec:exp:ablation}\iftrue\makeatletter\def\cvprsubsection{\grid@before{10.5pt}{-1.5pt}\@startsection{subsection}{2}{\z@}{-1sp}{1.5pt}{\fontsize{11}{12}\selectfont\bfseries}}\makeatother\fi%

Tables~\ref{tab:abl_anatomy}--\ref{tab:abl_synth} change one component of \sysname at a time, using its network's stage unless a row adds rule rollouts. Training on DFM samples instead of their own anatomy (Table~\ref{tab:abl_anatomy}, sampled anatomy) improves the internal 7-stage accuracy from 77.7\% to 79.2\% and raises agreement on ADNI4 from 68.9\% to 71.3\% and on NACC from 64.4\% to 66.4\%. Training on sampled anatomies also makes the network robust to the anatomy errors of new cohorts, as designed in  Sec.~\ref{sec:method:inference}.
One anatomy sample instead of eight, or two sampling steps instead of six, lowers the five-fold 7-stage accuracy only slightly but both lose on Dice.
Replacing the staging network or its components lowers the 7-stage accuracy by 3.2 to 7.2 points (Table~\ref{tab:abl_staging}).
Without synthetic scans, the five-fold 7-stage accuracy drops by 3.6 points (Table~\ref{tab:abl_synth}). Pooled over the folds (Fig.~\ref{fig:synth}d, e), they also raise balanced accuracy from 49.5\% to 59.1\% and cut errors of two or more stages from 22 to 13 ($p = 0.011$ for accuracy). Synthetic scans also raise 12 of the 16 trained methods in Table~\ref{tab:synth_all}. Beyond 200 per stage the gain levels off as 400 scans per stage add only 0.3 points (79.5\% against 79.2\%, paired McNemar $p = 0.68$) at twice the training time, so we use 200 per stage (Table~\ref{tab:abl_synth}).

\subsection{Limitations and future work}
\label{sec:limitations}

Our labels are PET stages that only approximate post-mortem ones ~\cite{braak1991,scholl2016pet}. The 167 scans come from one tracer and two sites, so stages II to IV are rare, and \sysname never predicts Braak~II, which has one real scan. Most remaining errors fall between neighboring stages, where [$^{18}$F]MK-6240 readers also disagree ($\kappa$ of 0.65 to 0.93~\cite{mak2024vbqbraak}). We assume that head motion is negligible in Tau-PET, and have not yet tested native-space PETs. In future, we will add readers, cohorts and tracers, and extend the recipe to amyloid and FDG PET, which also rely on MRI.

\section{Conclusion}
\label{sec:conclusion}
\sysname stages [$^{18}$F]MK-6240 Tau-PET from Braak 0 to VI without MRI.
Discrete flow matching samples the Braak regions, one ordinal network trained with rule-labeled synthetic scans averages over the samples, and rule rollouts certify the stage when all agree and flag the rest for MRI.
\sysname thus brings Braak staging to subjects and cohorts with Tau-PET alone.

\vspace{5.5pt}%
\section*{Acknowledgements}
{\small
\vspace{3pt}%

Research reported in this publication was supported by the National Institute on Aging of the National Institutes of Health under Award Number U01AG082845. The content is solely the responsibility of the authors and does not necessarily represent the official views of the National Institutes of Health.

The ADNI data used here were downloaded from the LONI Image and Data Archive on 11 October 2026.

Data collection and sharing for the Alzheimer's Disease Neuroimaging Initiative (ADNI) is funded by the National Institute on Aging (National Institutes of Health Grant U19 AG024904). The grantee organization is the Northern California Institute for Research and Education. In the past, ADNI has also received funding from the National Institute of Biomedical Imaging and Bioengineering, the Canadian Institutes of Health Research, and private sector contributions through the Foundation for the National Institutes of Health (FNIH) including generous contributions from the following: AbbVie, Alzheimer's Association; Alzheimer's Drug Discovery Foundation; Araclon Biotech; BioClinica, Inc.; Biogen; Bristol-Myers Squibb Company; CereSpir, Inc.; Cogstate; Eisai Inc.; Elan Pharmaceuticals, Inc.; Eli Lilly and Company; EuroImmun; F. Hoffmann-La Roche Ltd and its affiliated company Genentech, Inc.; Fujirebio; GE Healthcare; IXICO Ltd.; Janssen Alzheimer Immunotherapy Research \& Development, LLC.; Johnson \& Johnson Pharmaceutical Research \& Development LLC.; Lumosity; Lundbeck; Merck \& Co., Inc.; Meso Scale Diagnostics, LLC.; NeuroRx Research; Neurotrack Technologies; Novartis Pharmaceuticals Corporation; Pfizer Inc.; Piramal Imaging; Servier; Takeda Pharmaceutical Company; and Transition Therapeutics.

The NACC database is funded by NIA/NIH Grant U24 AG072122. NACC data are contributed by the NIA-funded ADRCs: P30 AG062429 (PI James Brewer, MD, PhD), P30 AG066468 (PI Oscar Lopez, MD), P30 AG062421 (PI Teresa Gomez-Isla, MD), P30 AG066509 (PI Thomas Grabowski, MD), P30 AG066514 (PI Mary Sano, PhD), P30 AG066530 (PI Helena Chui, MD, Arthur Toga, PhD), P30 AG066507 (PI Marilyn Albert, PhD), P30 AG066444 (PI David Holtzman, MD), P30 AG066518 (PIs Lisa Silbert, MD, Kevin Duff, PhD), P30 AG066512 (PI Thomas Wisniewski, MD), P30 AG066462 (PI Scott Small, MD), P30 AG072979 (PI David Wolk, MD), P30 AG072972 (PIs Charles DeCarli, MD, Rachel Whitmer, PhD), P30 AG072976 (PI Andrew Saykin, PsyD), P30 AG072975 (PI Julie Schneider, MD, MS), P30 AG072978 (PI Ann McKee, MD), P30 AG072977 (PI Robert Vassar, PhD), P30 AG066519 (PI Joshua Grill, PhD), P30 AG062677 (PIs Brad Boeve, MD, Ronald Petersen, MD, PhD), P30 AG079280 (PI Jessica Langbaum, PhD), P30 AG062422 (PI Gil Rabinovici, MD), P30 AG066511 (PI Allan Levey, MD, PhD), P30 AG072946 (PI Linda Van Eldik, PhD), P30 AG062715 (PI Sanjay Asthana, MD, FRCP), P30 AG072973 (PI Russell Swerdlow, MD), P30 AG066506 (PIs Glenn Smith, PhD, ABPP, David Lowenstein, PhD, Ranjan Duara, MD), P30 AG066508 (PIs Stephen Strittmatter, MD, PhD, Christopher Van Dyck, MD), P30 AG066515 (PI Victor Henderson, MD, MS), P30 AG072947 (PI Suzanne Craft, PhD), P30 AG072931 (PI Henry Paulson, MD, PhD), P30 AG066546 (PIs Sudha Seshadri, MD, Gladys Maestre, MD, PhD), P30 AG086401 (PI Erik Roberson, MD, PhD), P30 AG086404 (PI Gary Rosenberg, MD), P30 AG086403 (PI Angela Jefferson, PhD), P30 AG072958 (PIs Heather Whitson, MD, Gwenn Garden, MD, PhD), P30 AG072959 (PI Jagan Pillai, MD, PhD), P30 AG092752 (Ihab Hajjar, MD, MS). SCAN is a multi-institutional project that was funded as a U24 grant (AG067418) by the National Institute on Aging in May 2020. Data collected by SCAN and shared by NACC are contributed by the NIA-funded ADRCs as follows: Arizona Alzheimer's Center - P30 AG072980 (PI: Eric Reiman, MD); R01 AG069453 (PI: Eric Reiman (contact), MD); P30 AG019610 (PI: Eric Reiman, MD); and the State of Arizona which provided additional funding supporting our center; Boston University - P30 AG013846 (PI Neil Kowall MD); Cleveland ADRC - P30 AG062428 (James Leverenz, MD); Cleveland Clinic, Las Vegas -- P20AG068053; Columbia - P50 AG008702 (PI Scott Small MD); Duke/UNC ADRC -- P30 AG072958; Emory University - P30AG066511 (PI Levey Allan, MD, PhD); Indiana University - R01 AG19771 (PI Andrew Saykin, PsyD); P30 AG10133 (PI Andrew Saykin, PsyD); P30 AG072976 (PI Andrew Saykin, PsyD); R01 AG061788 (PI Shannon Risacher, PhD); R01 AG053993 (PI Yu-Chien Wu, MD, PhD); U01 AG057195 (PI Liana Apostolova, MD); U19 AG063911 (PI Bradley Boeve, MD); and the Indiana University Department of Radiology and Imaging Sciences; Johns Hopkins - P30 AG066507 (PI Marilyn Albert, Phd.); Mayo Clinic - P50 AG016574 (PI Ronald Petersen MD PhD); Mount Sinai - P30 AG066514 (PI Mary Sano, PhD); R01 AG054110 (PI Trey Hedden, PhD); R01 AG053509 (PI Trey Hedden, PhD); New York University - P30AG066512-01S2 (PI Thomas Wisniewski, MD); R01AG056031 (PI Ricardo Osorio, MD); R01AG056531 (PIs Ricardo Osorio, MD; Girardin Jean-Louis, PhD); Northwestern University - P30 AG013854 (PI Robert Vassar PhD); R01 AG045571 (PI Emily Rogalski, PhD); R56 AG045571, (PI Emily Rogalski, PhD); R01 AG067781, (PI Emily Rogalski, PhD); U19 AG073153, (PI Emily Rogalski, PhD); R01 DC008552, (M.-Marsel Mesulam, MD); R01 AG077444, (PIs M.-Marsel Mesulam, MD, Emily Rogalski, PhD); R01 NS075075 (PI Emily Rogalski, PhD); R01 AG056258 (PI Emily Rogalski, PhD); Oregon Health and Science University - P30 AG066518 (PIs Lisa Silbert, MD, Kevin Duff, PhD); R56 AG074321 (PI Jeffrey Kaye, MD); Rush University - P30 AG010161 (PI David Bennett MD); Stanford -- P30AG066515; P50 AG047366 (PI Victor Henderson MD MS); University of Alabama, Birmingham -- P20; University of California, Davis - P30 AG10129 (PI Charles DeCarli, MD); P30 AG072972 (PI Charles DeCarli, MD); University of California, Irvine - P50 AG016573 (PI Frank LaFerla PhD); University of California, San Diego - P30AG062429 (PI James Brewer, MD, PhD); University of California, San Francisco - P30 AG062422 (Rabinovici, Gil D., MD); University of Kansas - P30 AG035982 (Russell Swerdlow, MD); University of Kentucky - P30 AG028283-15S1 (PIs Linda Van Eldik, PhD and Brian Gold, PhD); University of Michigan ADRC - P30AG053760 (PI Henry Paulson, MD, PhD) P30AG072931 (PI Henry Paulson, MD, PhD) Cure Alzheimer's Fund 200775 - (PI Henry Paulson, MD, PhD) U19 NS120384 (PI Charles DeCarli, MD, University of Michigan Site PI Henry Paulson, MD, PhD) R01 AG068338 (MPI Bruno Giordani, PhD, Carol Persad, PhD, Yi Murphey, PhD) S10OD026738-01 (PI Douglas Noll, PhD) R01 AG058724 (PI Benjamin Hampstead, PhD) R35 AG072262 (PI Benjamin Hampstead, PhD) W81XWH2110743 (PI Benjamin Hampstead, PhD) R01 AG073235 (PI Nancy Chiaravalloti, University of Michigan Site PI Benjamin Hampstead, PhD) 1I01RX001534 (PI Benjamin Hampstead, PhD) IRX001381 (PI Benjamin Hampstead, PhD); University of New Mexico - P20 AG068077 (Gary Rosenberg, MD); University of Pennsylvania - State of PA project 2019NF4100087335 (PI David Wolk, MD); Rooney Family Research Fund (PI David Wolk, MD); R01 AG055005 (PI David Wolk, MD); University of Pittsburgh - P50 AG005133 (PI Oscar Lopez MD); University of Southern California - P50 AG005142 (PI Helena Chui MD); University of Washington - P50 AG005136 (PI Thomas Grabowski MD); University of Wisconsin - P50 AG033514 (PI Sanjay Asthana MD FRCP); Vanderbilt University -- P20 AG068082; Wake Forest - P30AG072947 (PI Suzanne Craft, PhD); Washington University, St. Louis - P01 AG03991 (PI John Morris MD); P01 AG026276 (PI John Morris MD); P20 MH071616 (PI Dan Marcus); P30 AG066444 (PI John Morris MD); P30 NS098577 (PI Dan Marcus); R01 AG021910 (PI Randy Buckner); R01 AG043434 (PI Catherine Roe); R01 EB009352 (PI Dan Marcus); UL1 TR000448 (PI Brad Evanoff); U24 RR021382 (PI Bruce Rosen); Avid Radiopharmaceuticals / Eli Lilly; Yale - P50 AG047270 (PI Stephen Strittmatter MD PhD); R01AG052560 (MPI: Christopher van Dyck, MD; Richard Carson, PhD); R01AG062276 (PI: Christopher van Dyck, MD); 1Florida - P30AG066506-03 (PI Glenn Smith, PhD); P50 AG047266 (PI Todd Golde MD PhD)
\par}

\FloatBarrier
\raggedbottom%
\section*{LLM Usage Statement}
We used Anthropic Claude as an editing assistant; all content was first produced by the authors. Writing: rephrasing and tightening author-written text. Related work and citations: refining author-written summaries and formatting reference entries; the authors verified every reference against its original source. Code and experiments: reviewing, debugging and refactoring author-written code and scripts. Figures: editing and refining the code to plot figures. Data: refining author-written processing scripts; no scans, images or PHI were shared with the tool. Research ideas: discussing and refining original ideas of the authors. The authors reviewed every suggestion and take full responsibility for all submitted content.

\vspace{5pt}%
{
    \small
    \addtolength{\bibsep}{0pt plus 1pt}%
    \bibliographystyle{ieeenat_fullname}%
    \makeatletter\let\grid@thebib\thebibliography\def\thebibliography#1{\grid@thebib{#1}\clubpenalty\z@\@clubpenalty\z@\widowpenalty\z@\@itempenalty\z@\@beginparpenalty\z@\@endparpenalty\z@}\makeatother%
    \makeatletter\let\grid@lbibitem\@lbibitem\def\@lbibitem[#1]#2{\ifx\grid@lastrefpage\@undefined\else\ifnum\c@page=\grid@lastrefpage\relax\if@firstcolumn\balance\fi\fi\fi\grid@lbibitem[#1]{#2}}\let\grid@endthebib\endthebibliography\def\endthebibliography{\grid@endthebib\protected@write\@auxout{}{\gdef\string\grid@lastrefpage{\thepage}}\AddToHookNext{shipout/after}{\nobalance}}\makeatother%
    \bibliography{references}
}



\section*{Supplementary material}

# Tau2Braak: MRI-Free Tau-PET Braak Staging via Discrete Flow Matching for Alzheimer's Disease

Supplementary Material

In this supplementary material for Tau2Braak, Sections A–E extend the main paper's experiments. We do not retrain or re-tune any model. Section A applies the rule rollouts to every anatomy model of Table 3(d). Section B stages Tau-PET in its scanner space, with no MRI at any step. Section C splits Tau2Braak's output into certified and flagged scans. Section D checks Tau2Braak against clinical status. Section E describes the cohorts and further method details. The other sections cover the objective expert rule and the labeling by experts (Sec. F), the data (Sec. G), the models (Sec. H), training and baselines (Sec. I), the evaluation protocol (Sec. J), more quantitative and qualitative results (Secs. K and L), and limitations, ethics and reproducibility (Sec. M).

## A. Rule rollouts with other anatomy models

We apply the rule rollouts of Sec. 3.4 unchanged to every anatomy model of Table 3(d). Each model keeps its own Table 3 network. The expert rule reads 8 of the model's samples per scan, at temperature $\gamma=1$ and $\gamma=1.5$. Rectified flow and pix2pix scale their input noise instead. A scan is certified when all 8 reads agree. Table S1 shows that at $\gamma=1.5$ the rollouts help every model that samples varied anatomies. They add 1.0 to 5.7 points of $\text{Acc}_7$ internally, 0.2 to 5.8 on ADNI4 and 0.7 to 3.4 on NACC. At $\gamma=1$ they still help internally (0.3 to 4.3 points), but externally only D3PM and DFM gain clearly ($-2.5$ to $+6.2$ points on ADNI4, $-0.4$ to $+2.2$ on NACC). Near-deterministic models (pix2pix, plain segmentation) certify almost every scan and lose accuracy. DFM at $\gamma=1.5$ leads on all three cohorts (84.9%, 77.1% and 69.8%), ahead of rectified flow internally (82.0%) and D3PM externally (74.4% and 67.4%). So certification comes from sampling anatomy, and DFM is the best sampler. Fig. S1 shows the samples behind these reads for two scans.

## B. Tau-PET in scanner space, without MRI

In the paper, every test PET is resampled to its subject's T1 grid. Tau2Braak never reads the MRI's intensities, but this alignment still uses the MRI. Here we remove the MRI from every step. This tests the native-space PETs that Sec. 5.7 leaves for future work. For the external cohorts, we take each PET before that step: ADNI4's co-registered, averaged image and NACC's averaged frames. We resample it to a 1 mm grid in the scanner's orientation, centered on the head. We then stage it as is, or after a PET-only rigid realignment to a PET template built from internal training PETs only (6 degrees of freedom, mutual information, 7 starts). We did not store the internal native PETs. However, 134 site-1 scans keep their PET-to-T1 transform, and its inverse restores each PET's true scanner pose. The five fold models then run unchanged. On the paper's MRI-space inputs, the same code reproduces the stored predictions exactly.

Scanner poses differ from the MRI pose by a median of $18.1^\circ$ internally (90th percentile $22.8^\circ$). The realignment rotates the external PETs by medians of $15.2^\circ$ (ADNI4) and $11.5^\circ$ (NACC). Tau2Braak stages the scanner-pose PETs as well as the paper's inputs, even without the realignment (Table S2). It scores 89.5% internally in both. On ADNI4 it scores 75.5% against 77.1%, and on NACC 70.8% against 69.8%. The realignment adds nothing (87.7, 74.8 and 69.7%). Between 87 and 99% of scans keep their MRI-space stage. No paired difference is significant (McNemar; external: the five fold models averaged; $p \geq 0.27$). The one exception is NACC's network after realignment, which improves (66.4 to 69.2%, $p = 0.007$). A controlled rotation test gives the same picture (Table S18 in Sec. M). Rotating every fold's validation and test PETs by scanner-like angles (1 to $35^\circ$, median $18^\circ$) costs 2.9 points of 7-stage accuracy ($p = 0.11$). A PET-only rigid realignment cuts the loss to 1.8 points ($p = 0.22$). Two NACC scans whose MRI-free reference fails in the scanner pose get no rule read and keep the network's stage. So Tau2Braak needs no MRI at any step, alignment included (Fig. S2).

**Baselines.** Three representative baselines of Table 3 behave alike (Table S3). nnU-Net + CNN and plain segmentation + CNN change by less than 1 point on ADNI4. On NACC, every network scores 0 to 5 points higher in scanner space than in MRI space. DenseNet121, which has no anatomy model, is the most pose-sensitive. In the scanner pose, it loses 4.7 points on ADNI4, and it recovers after the realignment. Tau2Braak stays ahead of every baseline with every input.

## C. Rollouts: certification and flagging

Table S4 splits Tau2Braak's output into certified and flagged scans. Certified scans take the rule's stage. Flagged scans keep the network's stage and are candidates for an MRI. Internally, the rollouts certify 77.0% of scans at 90.0% $\text{Acc}_7$. On the same scans, the network scores 80.8%. On its own most confident 77% of scans, it scores 84.2%. So agreement among sampled anatomies selects reliable scans better than the network's confidence does. Externally, certification matches the network's confidence on ADNI4 (85.9%

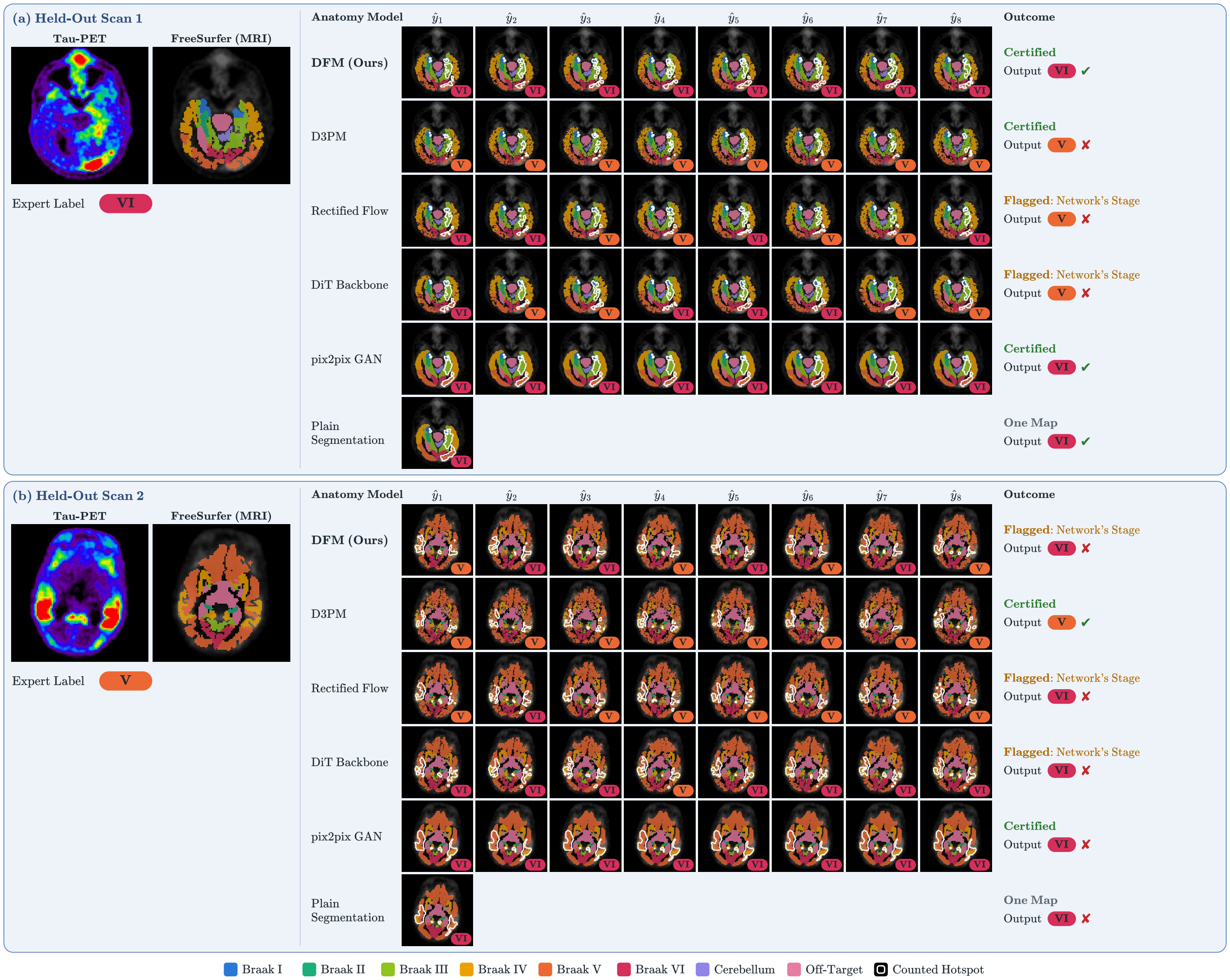


Figure S1. **Rule rollouts by anatomy model** on two held-out scans. Each row shows the model's 8 samples (plain segmentation: its one map), with the hotspots the rule counts and each sample's rule read, and the outcome. pix2pix's samples barely differ, so its reads always agree.

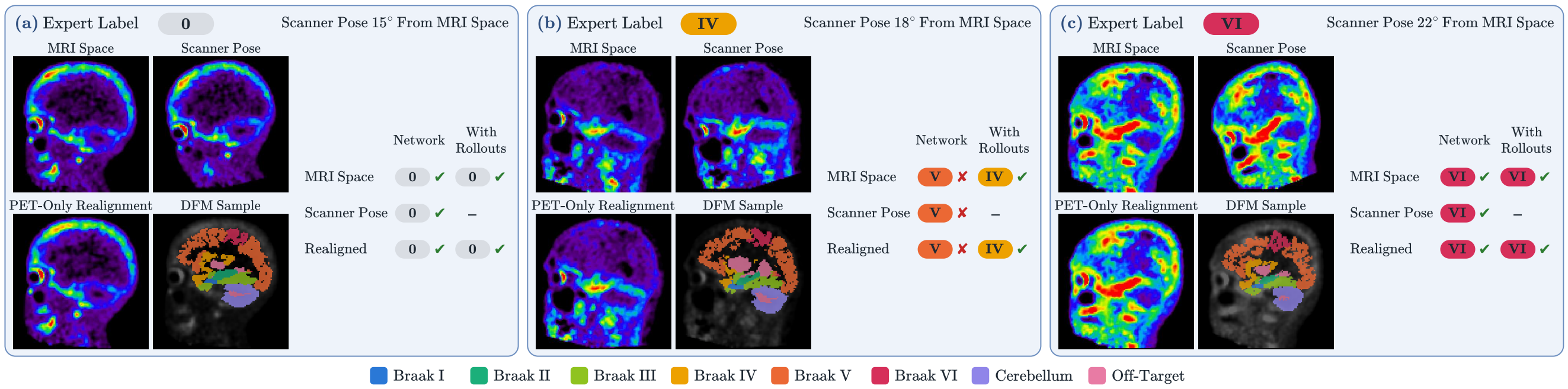


Figure S2. **Scanner pose without MRI** for three held-out scans, on sagittal slices: the MRI-space input, the true scanner pose, the PET-only realignment and a DFM sample on it. For each input, the network's stage and Tau2Braak's output.

Table S1. **Rule rollouts with Table 3(d)'s anatomy models.** Each model uses its own Table 3 network. Five-fold mean ± SD, as in Table 3. Cert.: certified share (%). $\gamma$: temperature (noise scale for rectified flow and pix2pix). [‡]One map, so its one read always certifies.

| | **Internal** (167 scans) | | | | | | **ADNI4** (151 scans) | | | **NACC** (491 scans) | | |
|---|---|---|---|---|---|---|---|---|---|---|---|---|
| Anatomy model | $Acc_7$ % | $Acc_4$ % | Bal. % | QWK | MAE | Cert. % | $Acc_7$ % | $Acc_4$ % | Cert. % | $Acc_7$ % | $Acc_4$ % | Cert. % |
| Plain segmentation + CNN | 76.7±5.3 | 82.8±5.0 | 58.3±10.6 | 0.91±0.04 | 0.40±0.10 | – | 69.3±3.3 | 75.1±4.4 | – | 64.8±5.6 | 69.0±5.0 | – |
| + expert rule (one map)[‡] | 68.7±4.4 | 75.4±3.5 | 57.1±13.9 | 0.80±0.06 | 0.66±0.13 | 100.0±0.0 | 50.9±4.1 | 58.6±4.6 | 100.0±0.0 | 54.8±1.7 | 58.1±2.0 | 100.0±0.0 |
| pix2pix GAN + CNN | 78.1±3.2 | 85.3±4.4 | 57.0±4.6 | 0.89±0.05 | 0.40±0.11 | – | 70.3±0.9 | 75.2±1.7 | – | 66.2±3.2 | 70.1±3.2 | – |
| + rule rollouts, $\gamma=1$ | 73.4±3.6 | 78.9±4.0 | 63.3±10.7 | 0.83±0.05 | 0.53±0.10 | 94.3±2.3 | 55.1±2.0 | 63.3±1.7 | 94.8±1.1 | 57.8±1.9 | 61.2±1.8 | 93.6±1.1 |
| + rule rollouts, $\gamma=1.5$ | 73.7±3.3 | 79.6±4.4 | 60.6±8.0 | 0.83±0.05 | 0.53±0.11 | 93.2±1.5 | 57.4±3.3 | 65.4±2.3 | 92.6±1.5 | 58.1±2.5 | 61.6±2.8 | 91.9±1.5 |
| D3PM + CNN | 76.0±6.2 | 81.0±6.5 | 60.3±14.2 | 0.88±0.04 | 0.46±0.13 | – | 68.2±1.6 | 73.2±1.1 | – | 66.2±3.3 | 70.2±3.3 | – |
| + rule rollouts, $\gamma=1$ | 78.4±7.3 | 81.8±5.7 | 65.3±17.2 | 0.88±0.02 | 0.36±0.10 | 76.7±2.4 | 74.4±1.6 | 77.7±1.6 | 83.3±2.4 | 67.4±2.1 | 70.2±2.0 | 76.8±1.7 |
| + rule rollouts, $\gamma=1.5$ | 78.7±7.3 | 82.9±6.7 | 65.6±16.6 | 0.88±0.03 | 0.36±0.13 | 77.0±4.7 | 72.7±1.8 | 76.4±1.7 | 81.5±2.3 | 66.9±2.0 | 70.1±1.9 | 78.5±1.3 |
| Rectified flow + CNN | 77.8±4.6 | 83.1±4.6 | 61.1±6.0 | 0.91±0.02 | 0.38±0.07 | – | 68.2±1.6 | 73.2±1.6 | – | 62.6±6.2 | 66.6±6.2 | – |
| + rule rollouts, $\gamma=1$ | 79.8±4.2 | 85.0±3.7 | 65.6±10.7 | 0.92±0.03 | 0.27±0.10 | 78.5±4.8 | 65.9±2.4 | 70.4±1.7 | 69.0±2.0 | 63.1±1.5 | 66.0±1.9 | 68.8±3.8 |
| + rule rollouts, $\gamma=1.5$ | 82.0±3.8 | 86.5±4.6 | 69.8±11.8 | 0.92±0.01 | 0.23±0.07 | 72.4±5.8 | 68.4±1.4 | 72.5±1.5 | 69.0±2.6 | 64.5±2.5 | 67.6±2.5 | 66.9±3.0 |
| DiT backbone + CNN | 78.8±4.8 | 84.6±4.8 | 61.8±8.0 | 0.91±0.05 | 0.38±0.11 | – | 69.3±1.9 | 74.7±2.1 | – | 65.0±4.7 | 69.0±5.2 | – |
| + rule rollouts, $\gamma=1$ | 79.1±4.0 | 83.6±5.3 | 67.1±9.5 | 0.93±0.02 | 0.26±0.07 | 79.2±3.7 | 66.8±1.8 | 71.1±1.6 | 71.8±2.7 | 64.6±1.1 | 67.0±1.1 | 69.6±2.3 |
| + rule rollouts, $\gamma=1.5$ | 79.8±4.0 | 83.9±5.3 | 69.8±12.2 | 0.91±0.04 | 0.28±0.11 | 80.3±2.8 | 69.5±2.6 | 73.9±2.2 | 71.5±4.3 | 65.9±2.0 | 68.5±1.8 | 70.1±2.2 |
| DFM + CNN | 79.2±5.9 | 83.5±5.5 | 65.1±12.2 | 0.90±0.04 | 0.40±0.13 | – | 71.3±1.3 | 76.6±1.6 | – | 66.4±2.7 | 70.3±3.1 | – |
| + rule rollouts, $\gamma=1$ | 83.5±3.9 | 88.2±3.5 | 68.3±10.5 | **0.97**±0.02 | 0.23±0.08 | 79.2±4.6 | 75.8±2.5 | 79.5±2.0 | 66.8±2.5 | 68.6±1.7 | 71.6±1.7 | 66.8±2.0 |
| **+ rule rollouts,** $\gamma=1.5$ **(ours)** | **84.9**±4.9 | **89.6**±3.5 | **72.3**±14.1 | **0.97**±0.02 | **0.21**±0.09 | 77.0±5.2 | **77.1**±2.3 | **80.5**±2.2 | 66.2±3.4 | **69.8**±1.6 | **72.8**±1.4 | 68.1±1.4 |

Table S2. **Tau2Braak on PETs in their scanner pose**, with no MRI at any step. Five-fold mean ± SD. Internal: the 134 site-1 scans with a stored PET-to-T1 transform. Same: share of scans (%) that keep the stage of the MRI-space input.

| | **Internal** (134 scans) | | | **ADNI4** (151 scans) | | | **NACC** (491 scans) | | |
|---|---|---|---|---|---|---|---|---|---|
| Test-time input | $Acc_7$ % | $Acc_4$ % | Same % | $Acc_7$ % | $Acc_4$ % | Same % | $Acc_7$ % | $Acc_4$ % | Same % |
| MRI space (paper's input), network | 85.5±2.4 | 89.6±3.9 | 100.0 | 71.3±1.3 | 76.6±1.6 | 100.0 | 66.4±2.7 | 70.3±3.1 | 100.0 |
| + rule rollouts (Tau2Braak) | **89.5**±3.9 | **92.3**±3.1 | 100.0 | **77.1**±2.3 | **80.5**±2.2 | 100.0 | **69.8**±1.6 | **72.8**±1.4 | 100.0 |
| Scanner pose, network | 85.5±1.9 | 89.6±2.9 | 99.1 | 69.8±1.5 | 75.8±1.5 | 94.4 | 68.2±1.8 | 72.3±2.2 | 92.5 |
| + rule rollouts (Tau2Braak) | **89.5**±2.2 | **92.7**±1.0 | 96.4 | **75.5**±1.8 | **78.8**±2.6 | 87.8 | **70.8**±1.4 | **74.2**±1.2 | 89.4 |
| Scanner pose + PET-only realignment, network | 85.9±2.3 | 90.0±3.6 | 98.6 | 70.9±3.2 | 76.0±3.3 | 90.7 | 69.2±2.3 | **73.2**±2.6 | 91.3 |
| + rule rollouts (Tau2Braak) | **87.7**±3.5 | **90.9**±3.5 | 96.4 | **74.8**±2.6 | **78.3**±2.2 | 87.2 | **69.7**±1.4 | 73.1±1.7 | 88.7 |

Table S3. **Baselines without the MRI alignment**: $Acc_7$ (%, five-fold mean ± SD) on the MRI-space input (MRI), the scanner pose (Scan.) and the PET-only realignment (Real.).

| | **ADNI4** | | | **NACC** | | |
|---|---|---|---|---|---|---|
| Method | MRI | Scan. | Real. | MRI | Scan. | Real. |
| Tau2Braak | **77.1**±2.3 | **75.5**±1.8 | **74.8**±2.6 | **69.8**±1.6 | **70.8**±1.4 | **69.7**±1.4 |
| Tau2Braak's network | 71.3±1.3 | 69.8±1.5 | 70.9±3.2 | 66.4±2.7 | 68.2±1.8 | 69.2±2.3 |
| nnU-Net + CNN | 71.1±1.6 | 70.6±1.7 | 70.5±3.5 | 62.9±7.4 | 67.1±3.4 | 68.0±5.2 |
| Plain segmentation + CNN | 69.3±3.3 | 69.0±2.6 | 69.8±2.9 | 64.8±5.6 | 66.0±2.6 | 67.0±2.2 |
| DenseNet121 | 56.8±4.6 | 52.1±7.5 | 58.3±3.4 | 53.9±2.6 | 53.9±2.7 | 56.2±3.8 |

against 85.6%) and beats it on NACC (78.2% against 75.5%). Flagged scans are the hard ones: the network stages 52 to 67% of them correctly. Figs. S3–S5 show examples, Fig. S4 on external scans.

## D. Beyond the expert labels

All scans are labeled by the experts with the help of the MRI regions. The check below does not use these labels.

**Clinical status.** On the external cohorts, a useful stage should rise with clinical impairment. Table S5 measures this without any stage label. Tau2Braak separates cognitively normal from impaired participants as well as the expert labels on ADNI4 (AUC 0.74 against 0.75) and higher on NACC (0.71 against 0.67). It is also above MRI + CNN on both (0.71 and 0.68). On ADNI4, its stage averages 0.6 for normal cognition, 2.3 for MCI and 3.4 for Alzheimer's dementia.

## E. Cohorts and further method details

**Cohorts.** Table S6 describes the evaluated scans. The internal cohort has 167 scans of 152 participants from two sites. Every cross-validation fold keeps a participant's scans

Table S4. **Certification by the rule rollouts.** Five-fold mean ± SD. Certified scans take the rule's stage, and flagged scans the network's. Network: the staging network of Table 3's rollouts row. Top-confidence: the network's most confident scans at the same coverage.

| | | Certified scans, $Acc_7$ (%) | | | Flagged scans | All scans, $Acc_7$ (%) | |
|---|---|---|---|---|---|---|---|
| Cohort | Certified (%) | Rule | Network | Network, top-confidence | Network $Acc_7$ (%) | Network | Tau2Braak |
| Internal (167 scans) | 77.0±5.2 | **90.0**±4.7 | 80.8±6.3 | 84.2±2.4 | 67.1±6.6 | 77.7±5.4 | **84.9**±4.9 |
| ADNI4 (151 scans) | 66.2±3.4 | **85.9**±4.6 | 77.1±2.9 | 85.6±3.4 | 60.1±2.7 | 71.3±1.3 | **77.1**±2.3 |
| NACC (491 scans) | 68.1±1.4 | **78.2**±1.5 | 73.3±3.1 | 75.5±4.2 | 52.0±4.5 | 66.4±2.7 | **69.8**±1.6 |

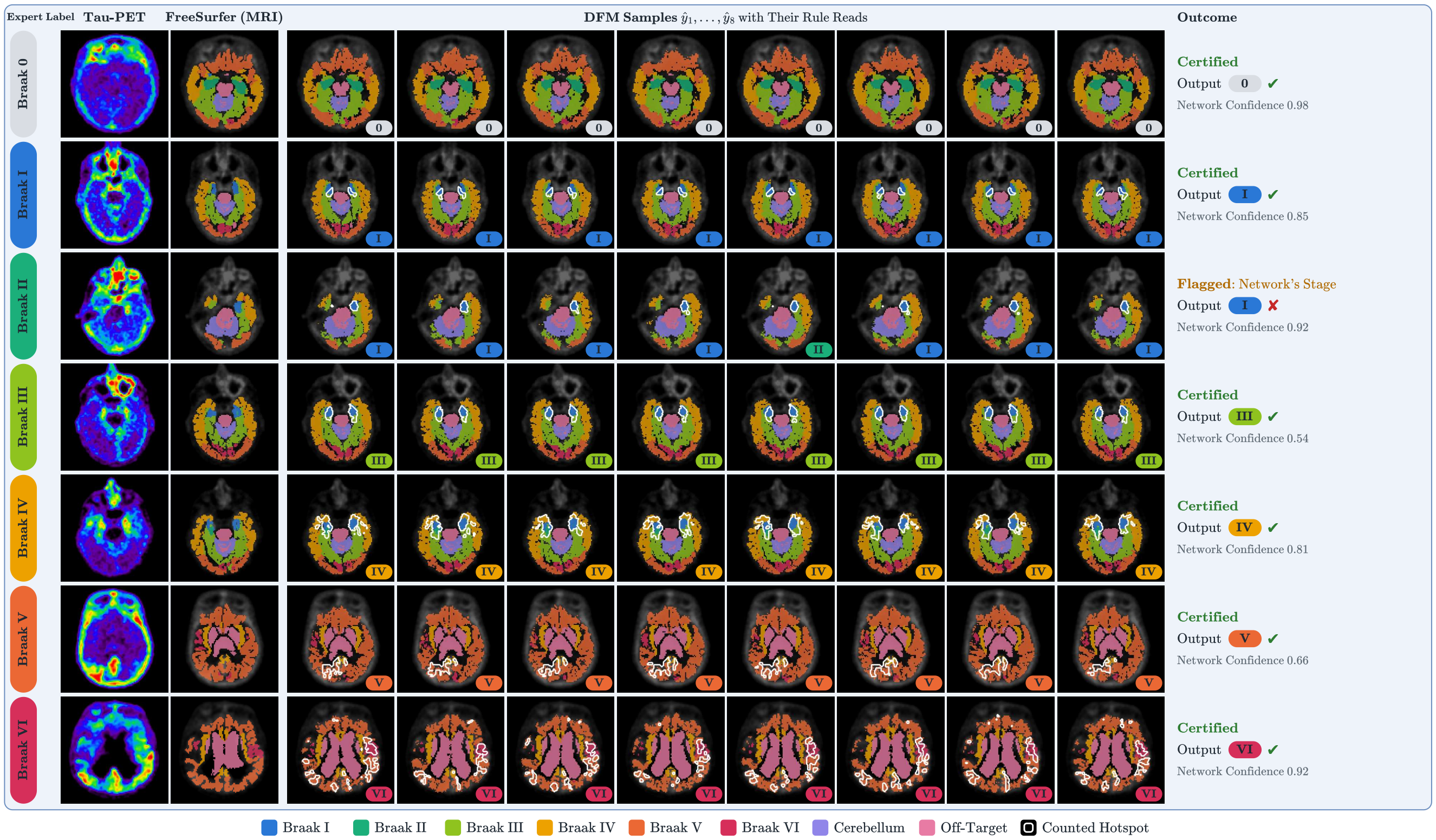


Figure S3. **One held-out scan per expert label**, on an axial slice through the hotspot that decides the reads: the 8 DFM samples, with the hotspots the rule counts and each sample's rule read, and Tau2Braak's output. The only Braak II scan is flagged and staged I.

Table S5. **Predicted stage against clinical status**, with no stage labels involved: the AUC of the stage for cognitively normal vs impaired (MCI or dementia) and Spearman's $\rho$ with the clinical group (normal < MCI < dementia) and NACC's CDR; five fold models averaged, participant-bootstrap 95% CIs.

| | **ADNI4** (151 scans) | | **NACC** (483 scans with a visit) | | |
|---|---|---|---|---|---|
| Stage from | AUC | $\rho$, group | AUC | $\rho$, group | $\rho$, CDR |
| Expert labels | 0.75 [0.67, 0.82] | 0.50 [0.35, 0.63] | 0.67 [0.60, 0.73] | 0.26 [0.16, 0.35] | 0.22 [0.12, 0.32] |
| Tau2Braak | **0.74** [0.66, 0.81] | **0.46** [0.31, 0.60] | 0.71 [0.65, 0.77] | 0.33 [0.23, 0.41] | 0.25 [0.15, 0.34] |
| Tau2Braak's network | 0.72 [0.65, 0.79] | 0.44 [0.28, 0.58] | **0.72** [0.66, 0.78] | **0.37** [0.27, 0.46] | **0.31** [0.21, 0.40] |
| MRI + CNN | 0.71 [0.64, 0.79] | 0.42 [0.26, 0.56] | 0.68 [0.62, 0.75] | 0.28 [0.18, 0.37] | 0.27 [0.17, 0.36] |
| nnU-Net + CNN | 0.71 [0.64, 0.78] | 0.42 [0.26, 0.56] | 0.70 [0.64, 0.76] | 0.32 [0.23, 0.42] | 0.27 [0.17, 0.37] |
| DenseNet121 | 0.68 [0.60, 0.76] | 0.36 [0.20, 0.51] | 0.70 [0.64, 0.76] | 0.30 [0.20, 0.39] | 0.24 [0.14, 0.33] |

together. ADNI4 has 151 scans from 139 participants (46% cognitively normal, 40% MCI, 13% Alzheimer's dementia). NACC SCAN has 491 scans from 443 participants, mostly cognitively normal (78%). Both external cohorts mix three PET vendors.

**How the expert rule's constants were set.** The rule (Sec. 4.3) applies our experts' general reading protocol. It looks for focal hotspots of SUVR $\geq 1.3$ in a Braak region,

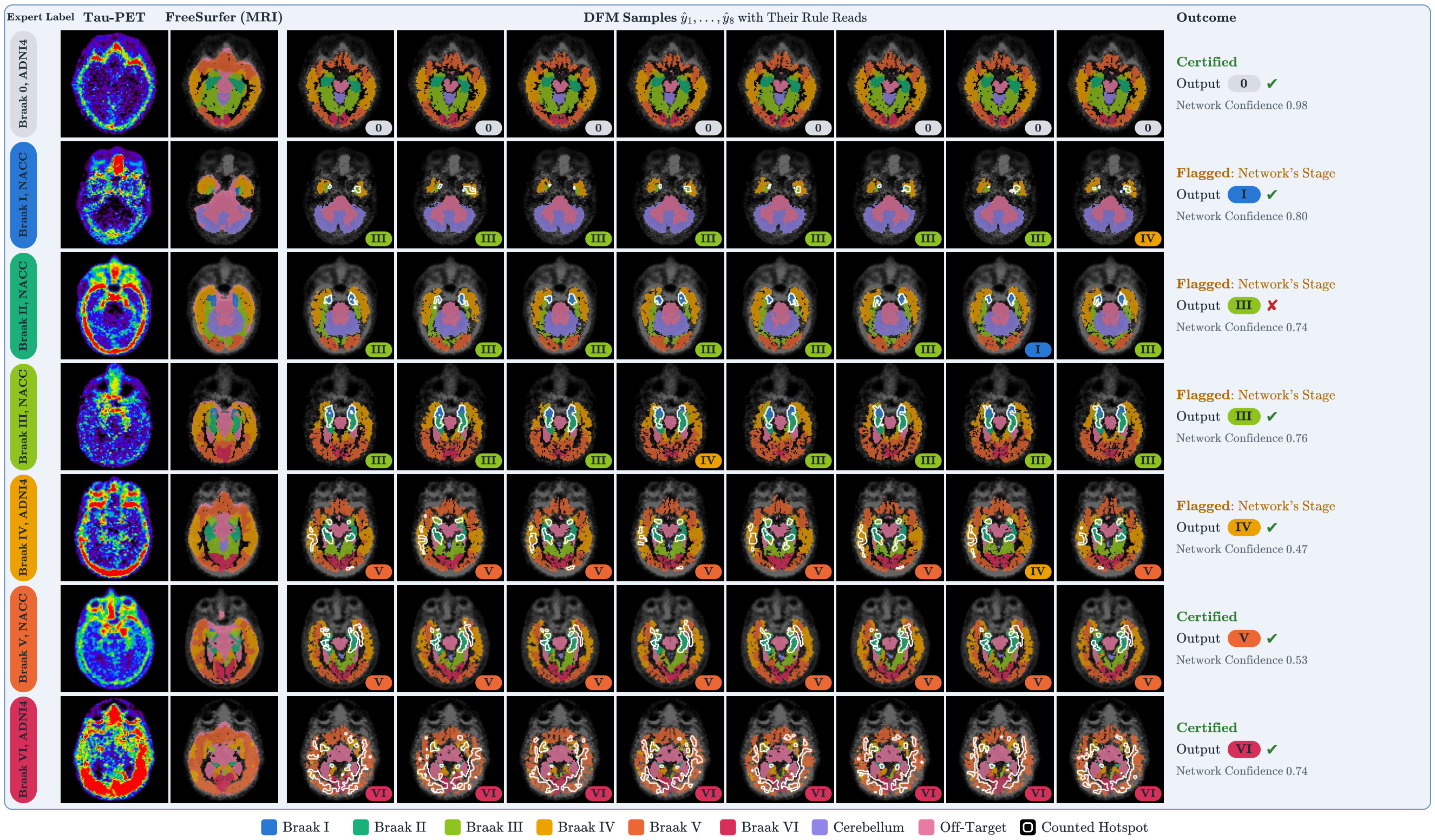


Figure S4. **One external scan per expert label**, ADNI4 and NACC, as in Fig. S3, with the fold-0 model. The Braak II scan is flagged and staged III.

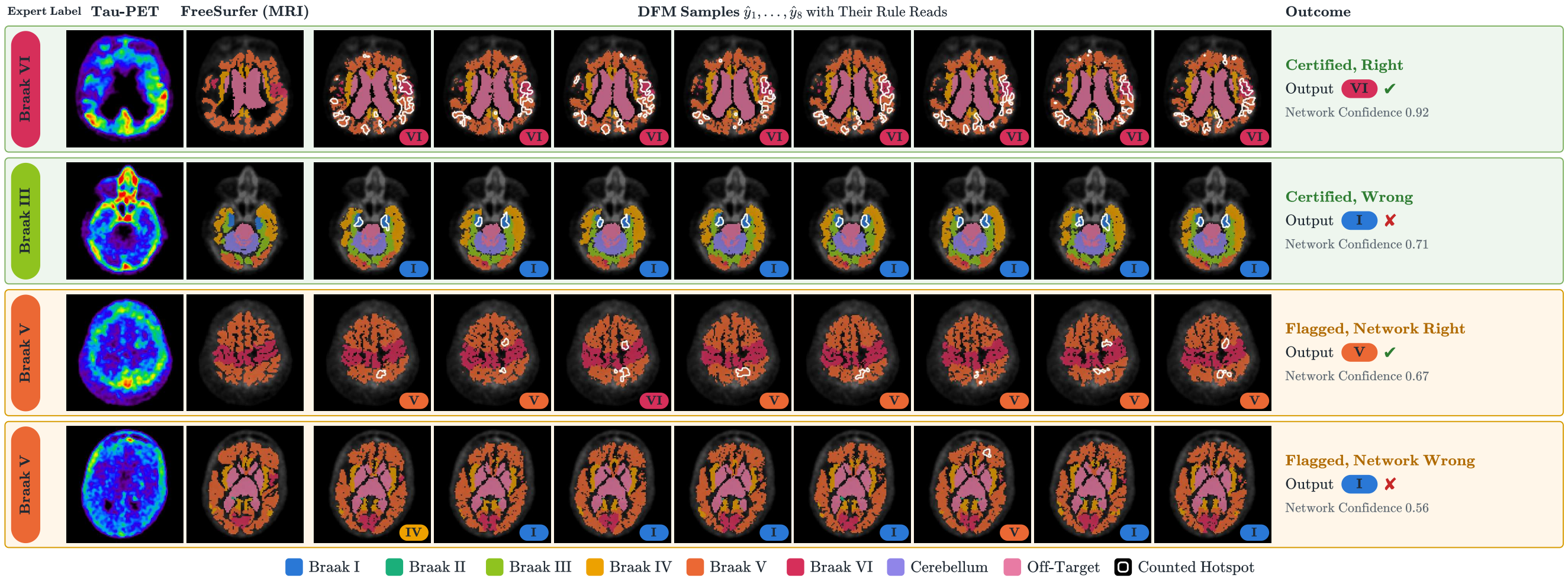


Figure S5. **Certified and flagged scans**, as in Fig. S3: certified and right, certified and wrong (Braak III read as I), and flagged with the network right and wrong.

and the stage is the highest region they reach. Its constants are the focal-core threshold ($\max(1.5,\, 1.625\times$ the coolest-cortex background$)$), the minimum sizes $m_k$ (0.2 mL per cluster, 0.3 mL per Braak region and 0.35 mL for the entorhinal region), and the skull and off-target spill-in tests. We took the threshold from that protocol. We took the core contrast from our experts' images: 1.3 is 1.625 times the median coolest-cortex background of that expert's stage 0 and I scans. We set the minimum sizes by comparing the rule with visual reads of the internal scans. For example, 0.35 mL separates the entorhinal hotspot volumes of that expert's stage 0 and stage I scans. These choices used visual reads across all folds. The rule agrees with that expert's reads on 71.3% of the 136 scans. We never fitted the con-

Table S6. **Cohorts as evaluated.** Age in years (mean ± SD, range), female share, clinical group (CN: cognitively normal; AD: Alzheimer's dementia) and PET vendor per scan, and the expert labels.

| | | | | | | | Expert label (scans) | | | | | | |
|---|---|---|---|---|---|---|---|---|---|---|---|---|---|
| Cohort | Scans | Participants | Age | Female | Clinical group | PET vendor | 0 | I | II | III | IV | V | VI |
| Internal, site 1 | 136 | 123 | – | – | – | – | 65 | 25 | 1 | 7 | 4 | 10 | 24 |
| Internal, site 2 | 31 | 29 | – | – | – | – | 1 | 6 | 0 | 4 | 4 | 12 | 4 |
| ADNI4 | 151 | 139 | 70.5±7.8 (55–91) | 58% | CN 70, MCI 61, AD 20 | Siemens 123, GE 16, Philips 12 | 79 | 25 | 0 | 11 | 4 | 13 | 19 |
| NACC SCAN | 491 | 443 | 68.6±8.3 (41–92) | 66% | CN 385, MCI 72, impaired (not MCI) 12, dementia 14, unknown 8 | Siemens 342, GE 106, Philips 43 | 253 | 91 | 4 | 47 | 16 | 49 | 31 |

stants to the staging folds or to any external scan. The same constants label every internal, synthetic and external scan.

**Prior-shift correction.** TauStageCNN trains on a stage-balanced mix of real and synthetic scans. So we correct its probabilities to the real stage frequencies before the argmax (Sec. 3.4): $p(s) \propto p_{\text{net}}(s)\, \pi_{\text{real}}(s)/\pi_{\text{train}}(s)$. Both frequencies come from each fold's training data only. $\pi_{\text{train}}$ comes from the stage counts of the training mix: the synthetic scans weighted by their 0.98 sampling share, plus the real training scans. $\pi_{\text{real}}$ comes from the real training scans, with add-half smoothing, so that a stage without a real training scan keeps a small prior. No validation, test or external label enters. The external cohorts use the internal folds' frequencies unchanged.

**Which predictions Fig. 7 shows.** Fig. 7(d) and (e) pool the 167 internal test scans. Each scan is staged by the fold model that held it out (73.1% and 80.8% 7-stage accuracy). Table 8 averages over each fold's test scans (75.6% and 79.2%). Fig. 7(f) and (g) show Tau2Braak with rule rollouts, with the five fold models averaged per external scan. It scores 80.1% on ADNI4 and 72.1% on NACC, against the five-fold means of 77.1% and 69.8% in Table 3.

**Cohort overlap.** The cohorts do not overlap. The two internal sites contribute no scans to ADNI4 or NACC SCAN, and ADNI4 and NACC SCAN share no participants. No model was trained, tuned or calibrated on an external scan. The networks, the MRI-free reference and the rollout settings all come from internal scans. Sec. H.4 states which external results we had seen when we chose the rollout settings. The external expert labels come from the experts' reads on each scan's own FreeSurfer regions.

## F. Expert rule and labels

Every label in this work is an expert label. It follows our experts' protocol for reading $[^{18}\text{F}]$MK-6240 scans (Sec. 4.3), which the expert rule applies objectively for rollouts. So both sites, the external scans are labeled by the experts, and every synthetic scan is labeled by the expert rule.

Table S7. **Braak regions** as Desikan–Killiany parcels and subcortical structures of FreeSurfer, in both hemispheres.

| Region | Parcels |
|---|---|
| I | Entorhinal cortex |
| II | Hippocampus |
| III | Amygdala; parahippocampal, fusiform and lingual gyri |
| IV | Inferior and middle temporal gyri, temporal pole and insula; caudal anterior, rostral anterior, posterior and isthmus cingulate cortex |
| V | Superior, caudal middle and rostral middle frontal gyri, frontal pole, pars opercularis, orbitalis and triangularis, lateral and medial orbitofrontal cortex; superior and transverse temporal gyri and the banks of the superior temporal sulcus; superior and inferior parietal cortex, supramarginal gyrus, precuneus and lateral occipital cortex |
| VI | Precentral, postcentral and paracentral gyri, cuneus and pericalcarine cortex |

**Braak regions.** Table S7 lists the FreeSurfer parcels of each Braak region, as in PET Braak staging [27]. The amygdala is in Braak III, as our experts read it. Every countable voxel within 5 mm of a Braak parcel takes that parcel's region. So cortical uptake that the PET resolution spreads beyond the gray matter still counts. Off-target tissue (Sec. 3.1) never counts.

**Rule.** Given an SUVR image on the 1 mm grid and its FreeSurfer segmentation, the rule takes five steps.

1. It smooths the SUVR with the smallest Gaussian kernel ($\sigma$ from 1 to 2.5 mm) that lowers the noise in the eroded cerebral white matter to 0.07 or less. The noise is the SD left after subtracting a 4 mm smoothing. Both scanner setups are thus read at the same noise level.
2. It marks the voxels of a Braak region whose smoothed SUVR is at least 1.3.
3. It removes spill-in. It drops a marked voxel if a hotter voxel outside the brain or in off-target tissue lies within 3 mm. Braak I and amygdala voxels border the skull base, so it drops them only below 0.6 times that neighbor.
4. It groups the remaining voxels into 26-connected clusters. It keeps a cluster of at least 0.2 mL whose peak

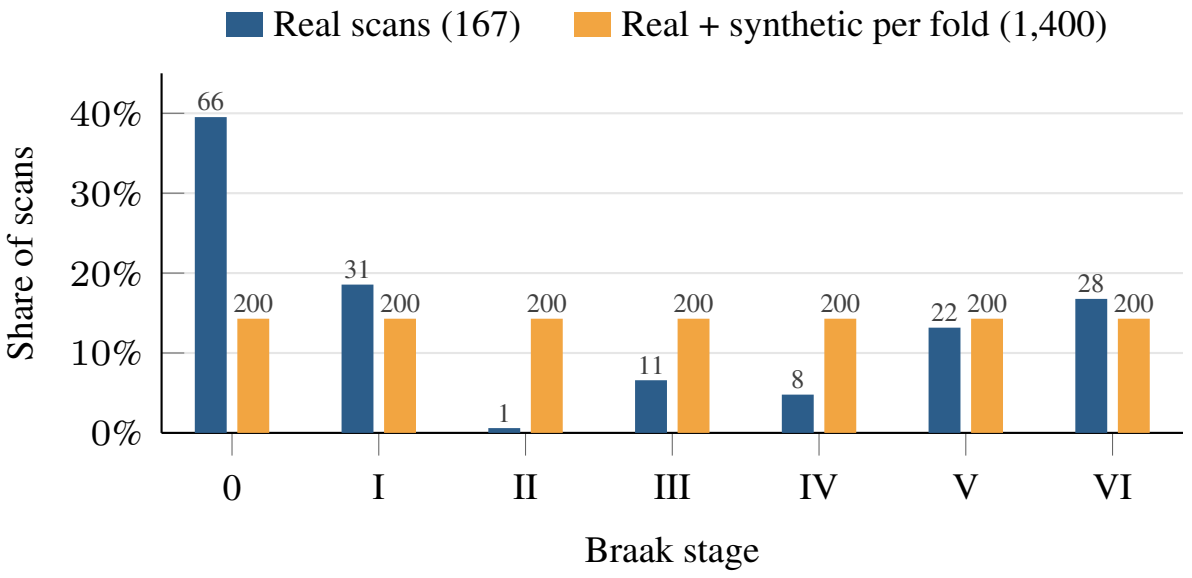


Figure S6. **Braak stage distribution** of the 167 real scans and of each fold’s training set with its synthetic scans (200 per stage, real and synthetic together). Scan counts are shown over the bars.

reaches the focal-core level $\max(1.5,\, 1.625\,b)$, where $b$ is the 10th percentile of the mean SUVR of the cortical parcels.

5. It sums the kept volume $V_k$ in each Braak region and returns

$$s = \max\left(\{0\} \cup \{k : V_k \geq m_k\}\right), \tag{S1}$$

with $m_1 = 0.35\,\text{mL}$ and $m_2 = \ldots = m_6 = 0.3\,\text{mL}$.

The stage is the highest region with enough counted hotspot volume. So the rule also stages atypical scans whose hotspots skip a region, as the experts do. It uses the same constants for both sites, the external scans and every synthetic scan.

**Agreement with the visual reads.** We compare the expert rule with the experts’ individual visual reads of the 136 site-1 scans. They agree on 71.3% of the scans, on 74.3% for 4 classes and on 85.3% within one stage. Most disagreements concern early stages. The rule reads 8 of the expert’s Braak I scans as 0 and 8 of the Braak III scans as 0 or I. These scans carry faint or small medial temporal hotspots that stay below the rule’s core or size limits. The experts give labels of all 167 scans. The expert rule is reproducible and identical across sites. Sec. M discusses what this implies.

## G. Data

**Internal scans.** The 167 scans come from 152 subjects. Of these, 14 subjects have two or three scans from repeat visits. Figure S6 shows their Braak stages, and each fold’s training set with its synthetic scans. Both sites use one protocol. They average four 5-min frames from 90 to 110 min after injection. They register the PET to the subject’s T1-weighted MRI (FSL FLIRT, 6 degrees of freedom, mutual information). They segment the MRI with FreeSurfer [11] (version 7.1 at site 1) and compute the SUVR with the eroded cerebellar cortex as reference. We reproduce site 1’s SUVR to within 0.17% (median over its 136 scans) when we erode each hemisphere’s FreeSurfer cerebellar cortex with a 2.5 mm sphere. We apply this recipe to the external scans. The anatomy model works on a 2 mm grid ($128^3$ voxels). On this grid, we average the PET and take the majority label over $2{\times}2{\times}2$ voxels. The staging network works on the 1 mm grid ($256^3$ voxels).

Table S8. **Cross-validation folds.** Scans, subjects and site-2 scans per role, and scans per Braak stage.

| **Fold** | **Role** | **Scans** | **Subj.** | **Site 2** | 0 | I | II | III | IV | V | VI |
|---|---|---|---|---|---|---|---|---|---|---|---|
| 0 | Train | 111 | 101 | 19 | 46 | 20 | 0 | 6 | 6 | 15 | 18 |
| | Val. | 22 | 20 | 5 | 8 | 5 | 0 | 2 | 1 | 2 | 4 |
| | Test | 34 | 31 | 7 | 12 | 6 | 1 | 3 | 1 | 5 | 6 |
| 1 | Train | 111 | 100 | 21 | 44 | 21 | 0 | 6 | 4 | 17 | 19 |
| | Val. | 23 | 21 | 5 | 8 | 5 | 1 | 2 | 1 | 2 | 4 |
| | Test | 33 | 31 | 5 | 14 | 5 | 0 | 3 | 3 | 3 | 5 |
| 2 | Train | 111 | 102 | 21 | 44 | 19 | 1 | 8 | 7 | 14 | 18 |
| | Val. | 22 | 20 | 3 | 8 | 6 | 0 | 1 | 0 | 3 | 4 |
| | Test | 34 | 30 | 7 | 14 | 6 | 0 | 2 | 1 | 5 | 6 |
| 3 | Train | 111 | 101 | 22 | 45 | 14 | 1 | 10 | 5 | 17 | 19 |
| | Val. | 23 | 21 | 4 | 8 | 7 | 0 | 0 | 2 | 2 | 4 |
| | Test | 33 | 30 | 5 | 13 | 10 | 0 | 1 | 1 | 3 | 5 |
| 4 | Train | 112 | 102 | 21 | 45 | 20 | 1 | 8 | 6 | 12 | 20 |
| | Val. | 22 | 20 | 3 | 8 | 7 | 0 | 1 | 0 | 4 | 2 |
| | Test | 33 | 30 | 7 | 13 | 4 | 0 | 2 | 2 | 6 | 6 |

**Folds.** We split the subjects into five folds with stratified group $k$-fold (seed 2027), stratified by stage and site. So all scans of a subject share a fold. Table S8 gives each fold’s scans and stages. About one sixth of each fold’s training subjects form its validation set. This set selects the anatomy checkpoints and calibrates the MRI-free SUVR reference (Sec. H.1). We drew the folds with the earlier labels, the experts’ visual reads at site 1. No split depends on the final labels. Every learned model and every synthetic scan of a fold uses only that fold’s training subjects. Synthetic scans also take their head shapes only from them.

**External scans.** ADNI4 [21] provides 153 [$^{18}$F]MK-6240 scans of 141 participants. We use its pre-processed co-registered, averaged images from the LONI Image and Data Archive (downloaded on 11 October 2026). For the 19 scans acquired as 30-min dynamic series, we average the frames from 90 to 110 min, as at site 1. NACC [2] provides quality-controlled [$^{18}$F]MK-6240 scans from its SCAN initiative. We remove scans acquired with another tracer (four PI-2620, three flortaucipir and two PiB scans). We average the 20-min run of 5-min frames whose start lies closest to 90 min after injection. For both sets, we pair each scan with the subject’s closest T1-weighted MRI (median gaps of 55 and 15 days). We run FreeSurfer 8.2 on it, register the PET rigidly to it and compute the SUVR with the recipe above. Experts use FreeSurfer regions to give their expert labels. FreeSurfer 8.2 strips the skull with Synth-

Strip, whereas site 1 used FreeSurfer 7.1 with its watershed method. We score the scans that have a T1-weighted MRI and a finished FreeSurfer run: 151 in ADNI4, where one scan has no MRI and one FreeSurfer run failed, and 491 in NACC. Higher stages concentrate in mild cognitive impairment and dementia, as expected. Every model runs unchanged with its fold's weights and epoch. The MRI-free SUVR reference uses that fold's site-1 constant, so nothing is fit on external data.

# H. Method details

## H.1. Anatomy model

**Input.** We crop the 2 mm PET to $96 \times 112 \times 96$ voxels around its head center of mass. The center is the mean position of the voxels above 0.2 times its 99th percentile. We divide the PET by the median of these voxels and clip it to $[0, 8]$. The network input has 24 channels: the one-hot $y_\tau$ (10), the self-conditioning probabilities (10, zero when unused), the PET and three coordinate channels from $-1$ to 1.

**Network.** $f_\theta$ is a 3D U-Net with four levels of 32, 64, 128 and 256 channels. Each level has two residual blocks in the encoder and two in the decoder. A block applies GroupNorm (8 groups), SiLU and a $3^3$ convolution twice. The time enters every block as a scale and shift of its second normalization. It is computed from a 128-dimensional sinusoidal embedding of $1000\,(1 - \tau)$. Strided convolutions downsample, and trilinear upsampling with a convolution upsamples. Self-attention with 4 heads acts only at the $12 \times 14 \times 12$ bottleneck. The network has 30.0M parameters.

**Training and checkpoint.** Table S13 lists the settings. Every 1k iterations, we evaluate a one-step prediction from uniform noise on the fold's validation scans, with the averaged (EMA) weights. We save checkpoints every 5k iterations. We keep the one with the best mean Dice over Braak I–VI and the cerebellar gray matter. This is iteration 25k, 25k, 30k, 30k and 25k in folds 0 to 4.

**Sampling.** Each Euler step draws the new labels by the Gumbel-max trick at temperature 1. It is self-conditioned on the previous step's probabilities and runs in bfloat16. We seed the $K = 8$ samples of a scan with its index and paste them back into the $128^3$ field of view. Their voxel-wise mode is the consensus $\hat{R}_1, \ldots, \hat{R}_6$. The staging network receives each sample at 1 mm by nearest-neighbor upsampling.

**MRI-free SUVR reference.** For each sample, $S$ is the mean of the input SUVR image in the predicted cerebellar gray matter after a 3 mm erosion. We use the median over the $K$ samples. For fold $f$ and site $j$, $c_{fj}$ is the median $S$ over the fold's validation scans of that site. The MRI-free SUVR is the input multiplied by $c_{fj}/S$. So the SUVR image enters only through $S$. The result equals the uptake divided by the predicted reference, rescaled to the MRI reference on the validation scans. External scans use each fold's site-1 constant.

Table S9. **TauStageCNN layers.** Outputs are channels $\times$ voxels. GN is GroupNorm, SE Squeeze-and-Excitation and GAP global average pooling.

| Block | Operations | Output | Params |
| --- | --- | --- | --- |
| Input | PET, $x \odot R_1, \ldots, x \odot R_6$, $\mathbf{1}[\mathrm{SUVR} \geq 1.3]$ | $8 \times 256^3$ | – |
| Stem | $2\times$ (conv $3^3$, GN, ReLU), max pool, SE | $32 \times 128^3$ | 35.2k |
| Stage 1 | residual block, max pool | $64 \times 64^3$ | 170.3k |
| Stage 2 | residual block, max pool | $128 \times 32^3$ | 680.6k |
| Stage 3 | residual block, max pool | $256 \times 16^3$ | 2.72M |
| Head | GAP, FC 128, ReLU, dropout 0.5, FC 6 | 6 | 33.7k |
| Total | | | 3.64M |

## H.2. TauStageCNN

Figure S7 and Table S9 give the staging network. A stem of two $3^3$ convolutions and a max pooling halves the $256^3$ input. Squeeze-and-Excitation [17] (reduction 4) reweights its channels. Three residual stages, each followed by a max pooling, bring the features to $16^3$ voxels with 256 channels. Each residual block has two $3^3$ convolutions with GroupNorm (8 groups), a Squeeze-and-Excitation block and a $1^3$ convolution on the shortcut. Stochastic depth (drop-path) applies to the blocks with rates 0.03, 0.07 and 0.1. Global average pooling and a two-layer head with dropout 0.5 give the six CORN logits. The $\mathbf{1}[\mathrm{SUVR} \geq 1.3]$ channel is the only input that depends on the SUVR scale, since the other seven are z-scored.

## H.3. SynTauGen

Per fold, the synthetic set holds 1,288 or 1,289 scans. So real and synthetic training scans number 200 per stage, 6,444 in all. Of these, 40.9% are re-anatomized scans, 45.9% insertions and 13.2% removals. Every stage takes the site mix of the fold's training scans (for example, 166 site-1 and 34 site-2 scans per stage in fold 0). Table S11 gives these counts per fold and stage, and Table S10 the settings. The paragraphs below add what Sec. 4.2 leaves out.

**Equations.** A synthetic scan starts from a real training scan $(x, y)$. We re-anatomize it into another training subject's head shape, so that the PET and its anatomy stay consistent:

$$(x, y) \mapsto (x \circ \varphi,\, y \circ \varphi), \quad \varphi = A + \alpha\,(\varphi_0 - A), \tag{S2}$$

with $\alpha \sim \mathcal{U}(0, 0.4)$ and $A$ the affine part of $\varphi_0$. Here $\varphi_0$ is the label-driven registration through a reference anatomy of the fold, rescaled to keep the scan's brain volume. We re-

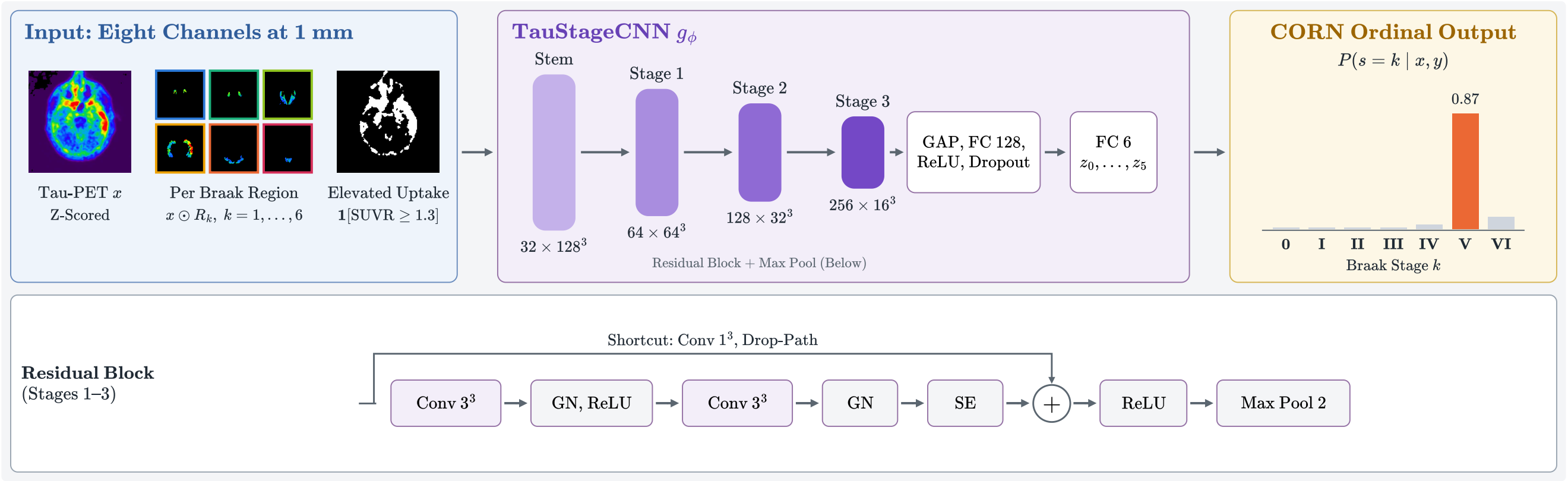


Figure S7. **TauStageCNN architecture.** The eight input channels of a held-out scan (MRI-derived regions), a convolutional stem and three residual stages with Squeeze-and-Excitation, and the six CORN logits $z_k$, shown here as stage probabilities.

store the PET's noise texture after resampling. An insertion adds the hotspots $E_k$ of each region $k$:

$$
\begin{aligned}
E_k(v) &= \sum_{h \in \mathcal{H}_k} a_h \left[ G * \left( \mathbf{1}_{\Omega_h} \, e^{-(u_h/w_h)^{\beta_h}} \right) \right](v), \\
\hat{x} &= x + \sum_k E_k + \xi \left( \sqrt{\left(\bar{x} + \sum_k E_k\right)/\bar{x}} - 1 \right),
\end{aligned}
\tag{S3}
$$

where $\mathcal{H}_k$ are region $k$'s hotspots, mirrored copies included. $\Omega_h$ is hotspot $h$ grown from its seed to its sampled volume, and $u_h$ the growth distance from the seed relative to its maximum. $(w_h, \beta_h)$ is its focal or diffuse profile, $G$ the site's point-spread function and $a_h$ the scale that brings its peak to the sampled SUVR. $\xi = x - \bar{x}$ is the noise texture around the smoothed scan $\bar{x}$, scaled like count noise. A removal lowers a scan from stage $s$ to $s' < s$. It cuts the Tau of regions $\{R_k\}_{k=s'+1}^{s}$ within 6 mm of every voxel the rule counts there, until the rule gives at most $s'$:

$$
\begin{aligned}
\hat{x}(v) &= x(v) - \max\{0,\, \tilde{x}(v) - T(v)\}, \\
T(v) &= \mathrm{clip}_{[0.5,\,1.25]} \left( (G_T * t)(v) + 0.1 \right), \\
t(v) &= \max\{\mu_s(v),\, \mu_c \, \mathbf{1}_{\mathrm{ctx}}(v)\},
\end{aligned}
\tag{S4}
$$

with $\tilde{x}$ the smoothed SUVR and $G_T$ a Gaussian of 1.5 voxels. Here $\mu_s(v)$ is the mean of $v$'s structure in the fold's healthy training scans, $\mu_c$ the scan's normal cortex level and $\mathbf{1}_{\mathrm{ctx}}$ the cortex mask. We then scale the noise texture like Poisson noise, $\xi \propto \sqrt{\hat{x}(v)}$.

**Generation.** Re-anatomized scans fill up to half of each stage's quota, fewer where a stage has few real training scans. The rest are insertions or, with probability 0.25, removals. A tenth of the samples at stages III to VI are atypical. An insertion splits a real training scan's counted volume per region, scaled by $\mathcal{U}(0.8, 1.25)$, into hotspots. These grow from seeds drawn with the graph weights of Sec. 4.2 (Fig. S8). Although we build the graph without the Braak order, the median distance from the entorhinal cortex grows with the Braak region in every fold (on average I $\approx$ 0, II 0.08, III 0.13, IV 0.23, V 0.31 and VI 0.44). They have real peak profiles blurred by the scanner's point-spread function, a contralateral copy and distractors below the counting level. We keep a sample only if the expert rule reads exactly its intended stage, with every region at least 0.1 mL from its size limit. This holds for 6,444 of 6,940 attempts, and rerunning the rule reproduces all 6,444 labels.

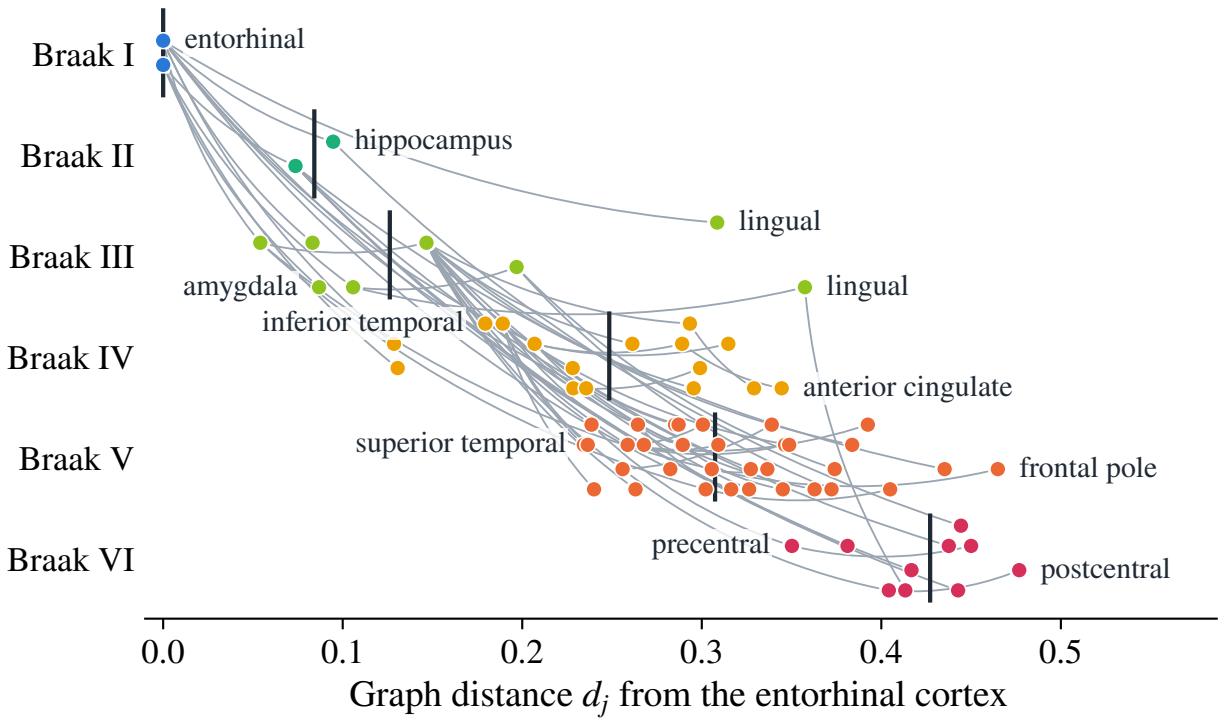


Figure S8. **Tau propagation graph** of fold 0. Each Braak parcel sits at its graph distance $d_j$ from the entorhinal cortex, linked to its predecessor on the shortest path. Bars mark each region's median.

## H.4. Rule rollouts

Figure S9 illustrates the rule rollouts of Sec. 3.4 on two held-out scans, one certified and one flagged.

**Settings.** We chose every rollout setting on the validation set, with Tau2Braak's network. We used rules declared before any validation result. The temperature maximizes the 7-stage accuracy of the rollouts' majority: 85.7, 87.5, 86.6 and 86.6% for $\gamma = 1.0$, 1.5, 2.0 and 3.0. We had scored the internal test scans (at $\gamma = 1$, 1.5 and 2) and ADNI4's fold 0

Table S10. **SynTauGen settings.** R is re-anatomization, I insertion and X removal. Real values come from the fold's training scans of the same site and stage.

| Setting | Mode | Value |
|---|---|---|
| Scans per stage | all | 200 real and synthetic; site mix of the fold's training scans |
| Share of quota | R, I, X | 0.5 re-anatomized; of the rest, removal with probability 0.25 |
| Head shape | all | a training scan of another subject, uniformly; at most 20 re-anatomized scans per source |
| $\alpha$ | R | $\mathcal{U}(0, 0.4)$, retried at $\alpha/2$ and 0 if the rule reads another stage |
| Registration $\varphi_0$ | R | 100 structures, centroid affine, control-point displacement grids $8^3$, $24^3$ and $48^3$ (trilinear upsampling), Adam (120, 150, 120 steps) |
| Noise restoration | R | white-matter high-pass SD of the source, added as smoothed noise scaled like counts |
| Atypical | I, X | probability 0.1 at stages III–VI |
| Region volume | I | a real counted volume $\times\, \mathcal{U}(0.8, 1.25)$; at least the limit $+\,0.15$ mL in the deciding region and in I–III; stage II: Braak II $\mathcal{U}(1.0, 2.2)$ mL, kept if Braak II $\geq 0.6$ mL and Braak III $\leq 0.15$ mL |
| Braak II at $s' \geq 3$ | I | with the frequency of real scans of that site and stage |
| Hotspots per region | I | one per hemisphere in I and II, else volume over the median real hotspot, at most 6, or 8 above 8 mL |
| Volume split | I | $0.4$ mL each $+$ Dirichlet(2) share of the rest |
| Peak SUVR | I | a real counted cluster's peak, clipped to $[\text{core} + 0.25, 5.5]$ |
| Profile $w, \beta$ | I | focal $w \in [0.8, 1]$, $\beta \in [3, 5]$; medium $[0.55, 0.8]$, $[1.8, 3]$; diffuse $[0.35, 0.55]$, $[1.1, 1.8]$ |
| Growth | I | 18-connected, keep probability 0.75; seed in the top 20% of SUVR and depth score |
| Point spread | I | Gaussian, FWHM 5.0 mm (site 1) and 4.5 mm (site 2) |
| Size calibration | I | at most 8 rounds until $\geq 90\%$ of the planned volume counts; peak $\times 1.15$ (up to 5.0) when growth stalls |
| Mirror ratio $\rho$ | I | a real scan's $\rho$; copies below 0.4 mL dropped |
| Distractors | I | 1–3 at stage 0, else 1–2 with probability 0.3; 0.5–3 mL; peak within 0.15 below $\min(1.25, \text{core} - 0.3)$ (site 1) or core $-\,0.3$ (site 2) |
| Specks | I | 0.05–0.24 mL, below the size limits, with probability 0.2–0.35 |
| Removal zone | X | regions above the ceiling stage, within 6 mm of counted voxels; at most 6 passes |
| Ceiling $T$ | X | smoothed $\max(\mu_s, \mu_c) + 0.1$, clipped to $[0.5, 1.25]$ |
| Graph | I | Pearson $\mathbf{W}$ of the fold's training scans; $d_j$ from the entorhinal cortex; weight $(f_j + 0.02)\, e^{-(d_j - d_{\min})/2\sigma_d}$ |
| Acceptance | all | rule stage $= s'$; no region within 0.1 mL of its limit (I, X) |
| Seeds | all | 20261007, offset by fold and job |

Table S11. **Synthetic scans per fold and stage**, as re-anatomized / inserted / removed scans.

| Fold | 0 | I | II | III | IV | V | VI | Total |
|---|---|---|---|---|---|---|---|---|
| 0 | 60/47/47 | 90/72/18 | 0/153/47 | 96/74/24 | 76/98/20 | 93/74/18 | 91/88/3 | 506/606/177 |
| 1 | 78/40/38 | 89/74/16 | 0/153/47 | 97/70/27 | 58/105/33 | 91/72/20 | 91/87/3 | 504/601/184 |
| 2 | 78/43/35 | 91/74/16 | 20/133/46 | 93/75/24 | 97/81/15 | 93/70/23 | 91/90/1 | 563/566/160 |
| 3 | 78/48/29 | 92/73/21 | 20/132/47 | 93/64/33 | 58/108/29 | 92/74/17 | 90/87/4 | 523/586/180 |
| 4 | 77/48/30 | 90/62/28 | 20/151/28 | 91/75/26 | 78/95/21 | 94/77/17 | 90/89/1 | 540/597/151 |

Table S12. **Rule-rollout settings**: temperature $\gamma$, rollouts $K$ and the reads that must agree (our setting shaded). $\text{Acc}_7$ (%), certified share (%) and certified $\text{Acc}_7$ (%); five-fold mean $\pm$ SD.

| | | | Internal | | | ADNI4 | | | NACC | | |
|---|---|---|---|---|---|---|---|---|---|---|---|
| $\gamma$ | $K$ | Agree | $\text{Acc}_7$ | Cert. | $\text{Acc}_7$ cert. | $\text{Acc}_7$ | Cert. | $\text{Acc}_7$ cert. | $\text{Acc}_7$ | Cert. | $\text{Acc}_7$ cert. |
| 1.5 | 8 | all | 84.9±4.9 | 77.0 | **90.0** | 77.1±2.3 | 66.2 | 85.9 | 69.8±1.6 | 68.1 | 78.2 |
| 1.5 | 8 | 7 of 8 | **85.3**±4.8 | 85.6 | 88.1 | 76.3±2.7 | 77.7 | 81.8 | 69.9±2.0 | 79.9 | 74.4 |
| 1.5 | 8 | 6 of 8 | 83.9±6.0 | 93.2 | 85.2 | 75.8±3.2 | 86.0 | 78.6 | 69.4±1.8 | 87.9 | 71.8 |
| 1.5 | 6 | all | 84.9±4.8 | 79.4 | 89.3 | 76.9±2.3 | 69.4 | 84.6 | 69.8±1.6 | 71.4 | 77.0 |
| 1.5 | 4 | all | 84.7±5.2 | 83.3 | 88.1 | 76.4±2.4 | 74.4 | 82.3 | 69.7±1.6 | 76.3 | 75.2 |
| 1.5 | 2 | all | 84.0±5.6 | 90.8 | 85.6 | 75.0±2.7 | 85.3 | 77.7 | 69.0±1.2 | 86.4 | 71.7 |
| 1 | 8 | all | 83.5±3.9 | 79.2 | 88.1 | 75.8±2.5 | 66.8 | 82.6 | 68.6±1.7 | 66.8 | 75.5 |
| 2 | 8 | all | 84.9±5.3 | 77.8 | 89.7 | **78.0**±1.5 | 69.1 | **86.4** | **70.2**±2.6 | 68.3 | **78.4** |

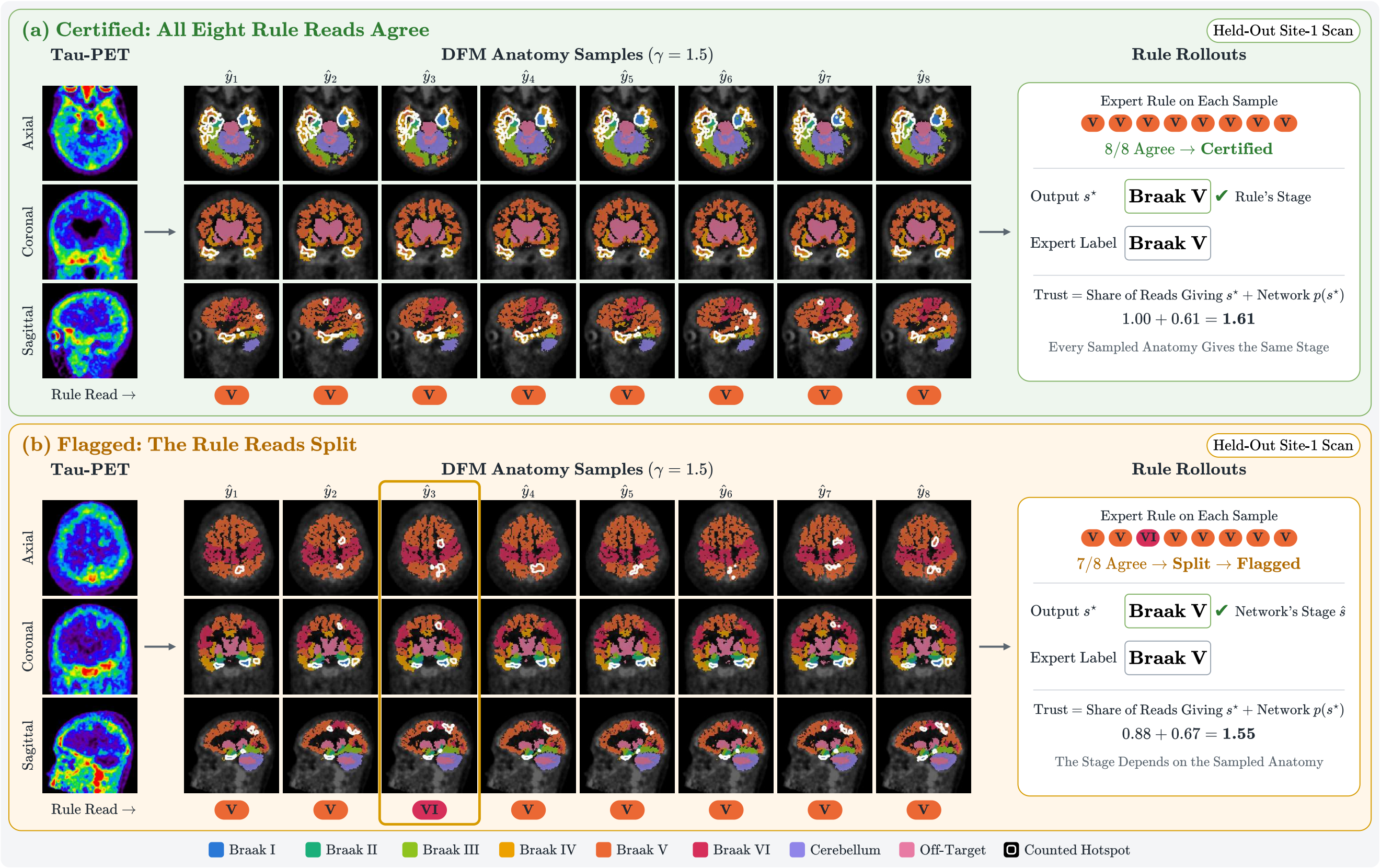


Figure S9. **Rule rollouts** on two held-out scans, in axial, coronal and sagittal views through the hotspot that decides the reads. DFM samples $K{=}8$ anatomies ($\gamma = 1.5$), and the expert rule reads each (white outlines: the hotspots it counts; pills: its stage). (a) All reads agree, so the scan is certified with the rule's stage. (b) The reads split, so the scan is flagged and keeps the network's stage $\hat{s}$. Trust is the share of reads giving the output plus the network's probability for it. It ranks scans for referral to MRI.

(at $\gamma = 1$ and 2) before this choice. $\gamma = 2$ scored highest on both, and the validation scans chose 1.5. A single fold's 22 or 23 validation scans mostly tie, so we chose $\gamma$ once over all five folds. We also chose $\gamma$ inside each fold, by the same rule on the fold's own validation scans. This picks 1.5, 1.0, 1.0, 1.0 and 3.0. It gives $82.4 \pm 5.6\%$ internally (80.2% on the pooled test scans), against $84.9 \pm 4.9\%$ and 82.0%. This is still above every other row of Table 3. On ADNI4 and on NACC it gives 0.7 points less (76.4 and 69.1%, against 77.1 and 69.8%). The output $s^\star$ of Sec. 3.4 (89.3%) beat the network's stage (80.4%) and the majority alone (87.5%). Its trust score beat a tiered score (unanimous and agreeing with the network, unanimous, split) by the mean accuracy on the 30–90% most trusted scans (94.97 against 94.61%). Table S12 varies each setting with the others fixed. Internally, $\text{Acc}_7$ stays between 83.5% and 85.3% over $K$ from 2 to 8, unanimity or one or two dissenting reads, and $\gamma$ from 1 to 2. Fewer rollouts or a looser agreement certify more scans at a lower certified accuracy. Externally, $\gamma = 2$ scores slightly higher than our $\gamma = 1.5$ (78.0% against 77.1% on ADNI4, 70.2% against 69.8% on NACC), so $\gamma = 1.5$ is not tuned to the external cohorts.

**Cost.** The rollouts add $K = 8$ samples (48 network evaluations, 1.3 s per scan on the GPU). They also add 8 rule reads, at 7.0 s each on one CPU core (median), or 9.0 s for all eight on eight cores.

**Errors.** The trust score detects Tau2Braak's errors with an AUROC of 0.81 on the 167 internal test scans. On ADNI4 and NACC it reaches 0.85 and 0.79 (mean over the five fold models). The network's confidence reaches 0.78, 0.82 and 0.73 on its own errors. All 8 rollouts agree on 74.9% of the internal test scans, and 89.6% of these are correct. They agree on 66.2% and 68.1% of the ADNI4 and NACC scans (85.9% and 78.2% correct). Where they agree but the network does not, the rule's stage is right on 65%, 63% and 52% of these scans, and the network's on 22%, 30% and 34%.

**Baselines in Fig. 3.** The plain U-Net and nnU-Net give one anatomy map, so they cannot roll out. Each keeps the stage of its own Table 3 network, because its single rule read is less accurate on the validation scans. Each ranks scans by whether the rule read on its map agrees with that stage: agreeing scans first, and each group ordered by the

Table S13. **Training settings** of the anatomy model and TauStageCNN, per fold.

| | **Anatomy model (DFM)** | **TauStageCNN** |
| --- | --- | --- |
| Data | 111–112 real scans | 111–112 real, 1,261–1,262 synthetic |
| Length | 50k iterations | 20 epochs |
| Batch | 4 | 4 (2 accumulated steps of 2) |
| Optimizer | AdamW, lr $2 \times 10^{-4}$, weight decay 0.01 | AdamW, lr $8 \times 10^{-5}$, weight decay $3 \times 10^{-3}$ |
| Schedule | 1k warm-up, cosine to 0 | 4 warm-up epochs, then $\times 0.9$ after 5 epochs without a better validation F1 |
| Precision | bfloat16, clipping 1, EMA 0.999 | float16, clipping 1 |
| Loss | Eq. 3; self-conditioning with probability 0.5 | CORN, Eq. 5 |
| Augmentation | flip (0.5); rotation $\pm 10^\circ$; scale 0.92–1.08; shift $\pm 8$ mm; elastic $\pm 4$ mm (0.5); intensity $\times e^{\mathcal{U}(\pm \ln 3)}$; blur $\sigma < 1.6$ mm; noise $\sigma < 0.05$ | none |
| Selection | best one-step validation Dice | best epoch on validation scans |
| Seed, time | 42; about 10 h | 42; about 5.5 h |

network's confidence. The Tau2Braak Network curve ranks by the network's confidence alone.

**Example.** Take a held-out internal scan with the expert label Braak IV. Five rollouts read IV, three read III, and the network reads III. One 0.77 mL hotspot decides. In some samples it counts towards Braak IV. In others, the tissue around it is labeled so that the rule's spill-over test excludes it, and Braak IV stays below its minimum size. The split flags the scan, and the MRI route gives IV.

## I. Training and baselines

**Training.** Table S13 lists the training settings of our two networks. The anatomy model, like every learned anatomy baseline, sees only real scans. TauStageCNN sees the real and synthetic training scans of its fold, about 92% of them synthetic per epoch. TauStageCNN uses no augmentation besides the synthetic scans.

**Baselines.** Table 3 groups the baselines, Table 4 gives their cost and Table S14 the settings. The MRI-based readers are our staging network on the FreeSurfer regions, a random forest on regional SUVR features, and the published $[^{18}F]$MK-6240 rule [25, 28]. This rule compares the mean SUVR in each Braak region with published cut-offs (1.16, 1.23, 1.55, 1.39, 1.56 and 1.70 for Braak I to VI) in a hierarchical scheme. These cut-offs assume an inferior-cerebellum reference, whereas our SUVR uses the cerebellar gray matter. So we also refit them on the training scans' MRI regions (Table S15). The template route reuses these cut-offs. Fast segmenters such as FastSurfer [15] cut FreeSurfer's hours [11] to minutes, but they still need the MRI, coregistration and quality control. The MRI-free classifiers are DenseNet121 [18], ResNet-18 and ResNet-50 [13] on the PET alone, and our staging network without the region channels. Six MRI-free anatomy methods feed our staging network. The first is multi-atlas registration [14]. The second is a PET template and atlas built from the training scans and registered with SynthMorph [16], as in MRI-free tau pipelines [7, 23]. The third is SynthSeg [3, 4] on a pseudo-MRI that a 3D pix2pix [20] translates from the PET. This pix2pix is our 3D version of the 2D PET-to-MRI network of [9]. The fourth is nnU-Net [19] trained on PET with FreeSurfer labels, as for amyloid PET [8]. The last two are the diffusion segmenters Diff-UNet [29] and CCDM [30]. The template regions also drive the published cut-off rule. We train every learned baseline on the same scans as Tau2Braak, in every fold, with its published default settings. The main change is CCDM's iteration budget, which is the same as ours instead of its published 2000 epochs. The classifiers and Diff-UNet use MONAI [6].

## J. Evaluation protocol

**Metrics.** We compute the staging metrics on each fold's test scans and the anatomy metrics on its test scans as well. We report the mean $\pm$ SD over folds (fold 0 where a table says so). For the anatomy, Dice and IoU measure the overlap of each Braak region with the FreeSurfer-derived map. HD95 and the average symmetric surface distance (ASSD) measure its boundary error. NSD is the normalized surface Dice at a 2 mm tolerance. ICC is the two-way intraclass correlation ICC(2,1) between the regional SUVRs read with the predicted and with the MRI-derived regions. Each SUVR is divided by the mean uptake of its own cerebellar reference. Err. is their mean absolute difference in percent, and Ref. is the error of the reference itself. NFE counts the network evaluations per scan: $K \times N = 48$ for the anatomy model of Tau2Braak and $2K = 16$ for its staging network, which also averages over the left-right flip. For the staging, AUC is the macro one-vs-rest area under the ROC curve over the stages present. The Brier score, the negative log-likelihood (NLL) and the expected calibration error (ECE, 10 bins of the top probability) measure calibration. Unc. is the AUROC with which the spread of the expected stage over the $K$ sampled anatomies flags staging errors. Rules give hard stages, so the probability-based metrics do not apply to them. For the staging, $\text{Acc}_7$ and $\text{Acc}_4$ are the shares of scans given the label's stage and 4-class group. $\pm 1$ is the share within one stage, Bal. the mean recall over the stages present, macro-F1 the mean F1 over those stages, QWK Cohen's quadratic-weighted $\kappa$ and MAE the mean absolute stage error. The voxel AUROC of Sec. 5.3 measures how well the samples' disagreement finds voxels where the mode differs from FreeSurfer's label. The

Table S14. **Baseline settings.** Anatomy methods train on the real scans of each fold and feed our staging network with $K$ maps. The PET-only classifiers, like TauStageCNN, train on real and synthetic scans.

| **Method** | **Input and model** | **Training** | $K$ |
| --- | --- | --- | --- |
| *MRI-based readers* | | | |
| Random forest | 18 features: mean, 95th percentile and volume $\geq 1.3$ per Braak region | 500 trees, leaves of $\geq 2$ scans, balanced class weights | – |
| Cut-offs | mean SUVR per Braak region (entorhinal for I) | none (published); refit by coordinate ascent on training accuracy | – |
| *PET-only classifiers* | | | |
| DenseNet121, ResNets | 3D, from scratch; crop $96 \times 112 \times 96$ at 2 mm | cross-entropy; AdamW, lr $10^{-4}$, batch 8, 100 epochs, cosine; flip and affine augmentation | – |
| CNN, no anatomy | TauStageCNN with zeroed region channels | as TauStageCNN | – |
| *MRI-free anatomy* | | | |
| Multi-atlas [14] | 5 training PETs, SynthMorph joint registration, majority vote | none | 5 |
| SynthMorph | PET template of the training scans (ANTs, 4 SyN rounds) and its atlas | template building only | 1 |
| Pseudo-MRI | 3D pix2pix (U-Net generator, PatchGAN) and SynthSeg 2.0 | L1 ($\times 100$) and adversarial loss; Adam, lr $2 \times 10^{-4}$; 22.2k iterations | 1 |
| nnU-Net | v2, ResEnc M, 3d_fullres, patch $96 \times 112 \times 96$ | default: 1000 epochs, SGD, poly schedule, default augmentation | 1 |
| Diff-UNet | BTCV recipe, 1000 diffusion steps, $x_0$ prediction | Dice, BCE and MSE; AdamW, lr $2 \times 10^{-4}$; 54k iterations | 8 |
| CCDM | 2D axial slices, categorical diffusion, 250 cosine steps | authors' settings; 25 epochs (50k iterations) | 8 |
| *Controlled comparisons with our U-Net, data and recipe (50k iterations)* | | | |
| Plain segmentation [10] | our U-Net, labels fixed | edge-weighted cross-entropy and Dice | 1 |
| pix2pix GAN | our U-Net with noise input | least-squares GAN, spectral-norm PatchGAN (weight 0.1) | 8 |
| Rectified flow | Gaussian noise to $2\,\mathrm{onehot}(y) - 1$ | straight paths, 6 Euler steps | 8 |
| D3PM | uniform transitions, $T = 100$ | 25 sampling steps | 8 |
| DiT | width 384, 8 blocks, 6 heads, 8 mm patches | our loss and schedule | 8 |

disagreement is one minus the share of the 8 samples equal to their voxel-wise mode. It is computed over the voxels that either labels as a Braak region.

**Intervals and tests.** The 95% intervals are percentiles over 2,000 bootstrap resamples of subjects, in which a drawn subject brings all of its scans. The paired McNemar test is the exact binomial test on the scans that exactly one of two methods stages correctly.

**Model selection.** The anatomy model and the learned anatomy baselines choose their checkpoint on validation scans or use their final weights. Every staging network, ours and the baselines alike, is reported at its best epoch on the fold's validation (highest $\text{Acc}_7$, then $\text{Acc}_4$, then the earlier epoch). This favors all methods equally. The external evaluation keeps each fold's epochs fixed, so it is free of this selection.

**Prior shift.** Per fold, the training stage frequencies are $\pi_{\text{train}} \propto 0.98\, n_{\text{syn}} + n_{\text{real}}$ and the real ones $\pi_{\text{real}} \propto n_{\text{real}} + 0.5$, counted on the fold's training scans. We multiply the stage probabilities by $\pi_{\text{real}}/\pi_{\text{train}}$ and renormalize.

## K. Additional results

**Intervals.** Table S15 adds subject-level 95% intervals. Over the 167 out-of-fold test predictions, Tau2Braak stages 80.8% of the scans correctly and MRI + CNN 77.8%. The difference is $+3.0$ points (McNemar $p = 0.47$; 95% CI $-3.6$ to $9.6$ by a participant bootstrap). Every PET-only classifier is significantly worse ($p < 0.01$). Over the same scans, Tau2Braak's network stages more scans correctly than every MRI-free baseline. The difference is significant for SynthMorph, the pseudo-MRI and the template cut-offs ($p < 0.01$). It is not significant for nnU-Net, Diff-UNet or CCDM with our staging network ($p = 0.17$, $0.06$ and $0.08$), or for our anatomy read by the expert rule ($p = 0.14$).

**Significance.** Table S16 extends these exact McNemar tests to ADNI4 and NACC, on the five-fold averaged predictions. It covers the MRI route and five MRI-free baselines of Table 3, with Holm correction over the six tests of each set. No internal or ADNI4 difference is significant. On NACC, Tau2Braak's network agrees with the expert labels more often than MRI + CNN (70.5% against 62.9%, Holm-corrected $p = 0.022$). Its advantage over nnU-Net + CNN ($p = 0.036$) does not survive the correction.

**Synthetic data.** Table S17 gives the realism and diversity metrics of every fold. FID and KID [5] are of the same order as the real-versus-real reference (means 0.050 against 0.071 and 4.2 against 1.5), and MS-SSIM stays close to the real pairs (0.713 against 0.727). The Fréchet radiomic distances (FRD [22]) are about 1.5 times the real reference. A

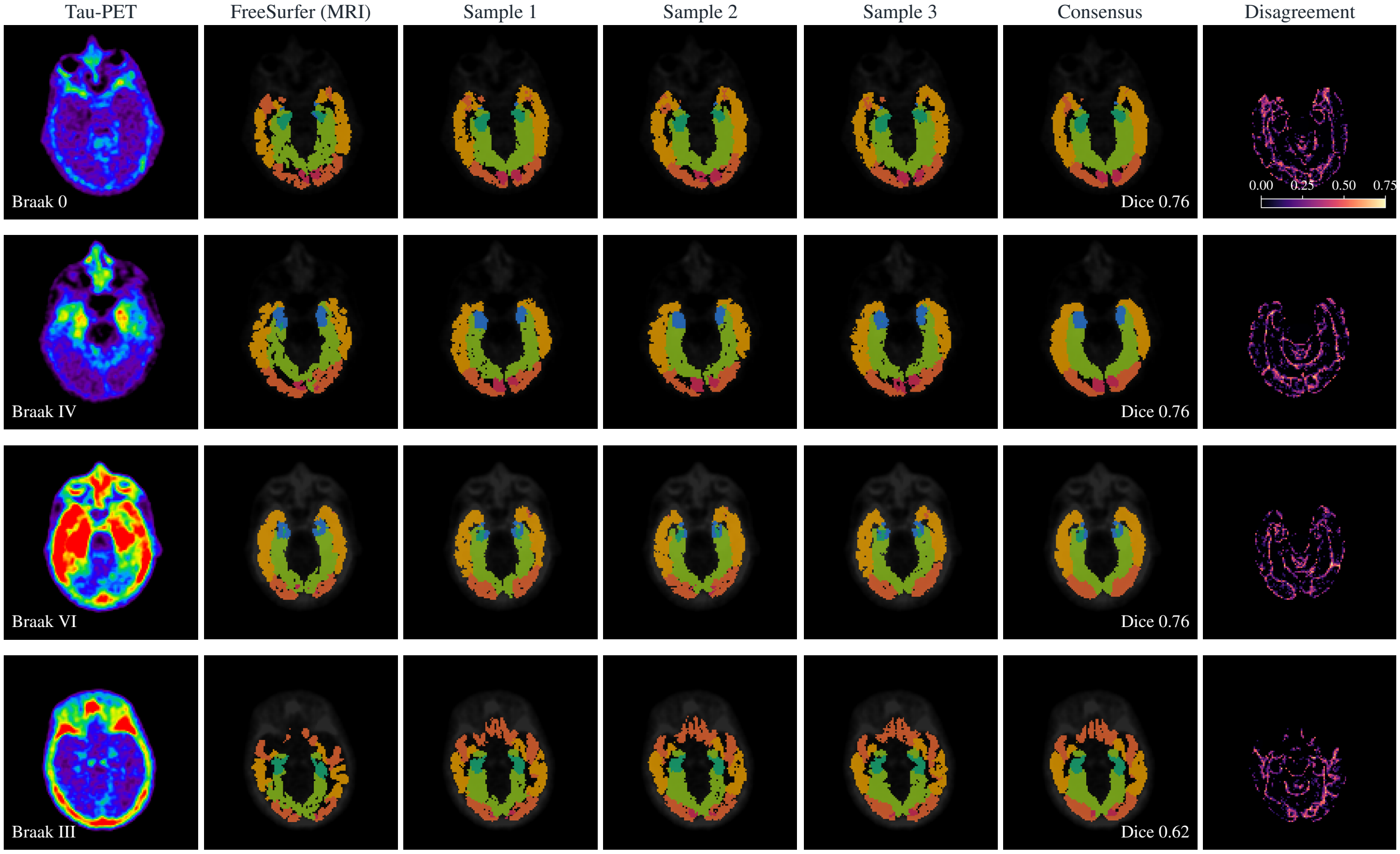


Figure S10. **Sampled anatomies of held-out scans.** Three of the 8 samples, their consensus and the share of samples that differ from it, next to FreeSurfer's regions. Dice: mean over Braak I–VI of the consensus.

Table S15. **Staging with 95% subject-level bootstrap intervals.** $\pm 1$ is the accuracy within one stage and $p$ the exact McNemar test of $Acc_7$ against Tau2Braak's network on the same scans.

| **Method** | **$Acc_7$ ↑** | **$Acc_4$ ↑** | **$\pm 1$ ↑** | **QWK ↑** | **MAE ↓** | $p$ |
| --- | --- | --- | --- | --- | --- | --- |
| MRI + CNN | 77.8 [71.5, 84.3] | 85.6 [80.2, 90.9] | 93.4 [89.4, 97.0] | 0.93 [0.88, 0.96] | 0.36 [0.24, 0.50] | 0.47 |
| MRI + random forest | 73.7 [66.3, 80.5] | 81.4 [75.0, 87.5] | 89.2 [84.2, 93.8] | 0.88 [0.81, 0.94] | 0.49 [0.33, 0.67] | 0.07 |
| MRI + cutoffs [25, 28] | 53.3 [45.3, 61.5] | 59.9 [52.0, 67.7] | 71.3 [63.9, 78.2] | 0.64 [0.54, 0.74] | 1.09 [0.86, 1.34] | $<0.01$ |
| MRI + cutoffs, refit | 66.5 [59.0, 73.8] | 79.6 [73.0, 85.9] | 85.0 [79.0, 90.6] | 0.81 [0.72, 0.89] | 0.69 [0.48, 0.91] | $<0.01$ |
| DenseNet121 [18] | 69.5 [62.5, 76.2] | 77.8 [71.9, 84.0] | 88.6 [83.9, 93.1] | 0.87 [0.80, 0.93] | 0.54 [0.39, 0.70] | $<0.01$ |
| ResNet-18 [13] | 68.3 [60.4, 76.0] | 78.4 [72.1, 84.8] | 91.0 [86.7, 95.1] | 0.88 [0.81, 0.93] | 0.54 [0.38, 0.71] | $<0.01$ |
| ResNet-50 [13] | 66.5 [59.4, 73.8] | 74.3 [67.6, 80.9] | 86.8 [81.3, 91.8] | 0.86 [0.79, 0.92] | 0.60 [0.44, 0.78] | $<0.01$ |
| CNN, no anatomy | 53.3 [44.9, 60.7] | 58.1 [49.7, 66.1] | 75.4 [68.4, 81.7] | 0.63 [0.50, 0.74] | 1.25 [0.97, 1.54] | $<0.01$ |
| Template + cutoffs [7, 25] | 47.3 [39.4, 55.3] | 53.9 [45.7, 62.0] | 71.3 [64.1, 78.3] | 0.63 [0.52, 0.73] | 1.18 [0.94, 1.44] | $<0.01$ |
| Template + cutoffs, refit | 59.3 [51.8, 66.9] | 68.3 [60.6, 75.6] | 83.2 [76.9, 89.4] | 0.78 [0.69, 0.87] | 0.82 [0.60, 1.05] | $<0.01$ |
| Multi-atlas [14] + CNN | 71.3 [63.3, 78.7] | 77.8 [71.1, 83.9] | 90.4 [85.5, 94.6] | 0.91 [0.84, 0.95] | 0.47 [0.33, 0.63] | $<0.01$ |
| SynthMorph [16] + CNN | 65.9 [58.1, 73.4] | 71.3 [63.9, 78.1] | 88.0 [82.4, 92.9] | 0.91 [0.86, 0.94] | 0.53 [0.40, 0.68] | $<0.01$ |
| Pseudo-MRI [3, 9] + CNN | 46.7 [38.4, 55.1] | 53.3 [45.2, 61.2] | 68.3 [60.6, 76.0] | 0.40 [0.25, 0.55] | 1.70 [1.35, 2.06] | $<0.01$ |
| nnU-Net [19] + CNN | 76.0 [69.1, 82.6] | 83.2 [77.2, 88.7] | 90.4 [85.6, 94.6] | 0.91 [0.84, 0.95] | 0.43 [0.28, 0.59] | 0.17 |
| Diff-UNet [29] + CNN | 76.0 [68.6, 82.8] | 83.8 [77.6, 89.4] | 91.6 [86.7, 95.8] | 0.91 [0.85, 0.96] | 0.42 [0.27, 0.59] | 0.06 |
| CCDM [30] + CNN | 74.3 [66.7, 81.3] | 82.0 [75.5, 87.7] | 89.2 [84.1, 93.9] | 0.87 [0.81, 0.93] | 0.50 [0.34, 0.68] | 0.08 |
| Plain segmentation [10] + CNN | 76.0 [68.9, 81.9] | 83.2 [76.5, 88.8] | 91.0 [85.8, 95.3] | 0.92 [0.85, 0.96] | 0.40 [0.27, 0.55] | 0.13 |
| pix2pix GAN [20] + CNN | 78.4 [72.1, 84.7] | **86.2** [80.7, 91.5] | 91.6 [86.9, 95.9] | 0.91 [0.84, 0.96] | 0.38 [0.23, 0.55] | 0.52 |
| D3PM [1] + CNN | 77.2 [70.4, 84.0] | 83.2 [76.8, 89.0] | 89.2 [83.9, 94.0] | 0.91 [0.85, 0.95] | 0.42 [0.27, 0.57] | 0.21 |
| Rectified flow [24] + CNN | 79.6 [73.1, 85.8] | **86.2** [80.8, 91.4] | **94.6** [90.6, 97.7] | **0.95** [0.91, 0.97] | **0.30** [0.19, 0.42] | 0.83 |
| DiT backbone [26] + CNN | 77.8 [71.0, 84.2] | 84.4 [78.9, 89.5] | **94.6** [90.7, 97.6] | 0.92 [0.87, 0.97] | 0.35 [0.23, 0.50] | 0.40 |
| DFM + expert rule | 74.9 [68.2, 81.0] | 80.8 [75.0, 86.3] | 87.4 [82.2, 92.2] | 0.84 [0.76, 0.91] | 0.58 [0.40, 0.79] | 0.14 |
| **DFM + CNN (Tau2Braak's network)** | **80.8** [74.1, 87.1] | **86.2** [80.5, 91.6] | 92.2 [87.5, 96.4] | 0.92 [0.86, 0.97] | 0.35 [0.21, 0.51] | – |

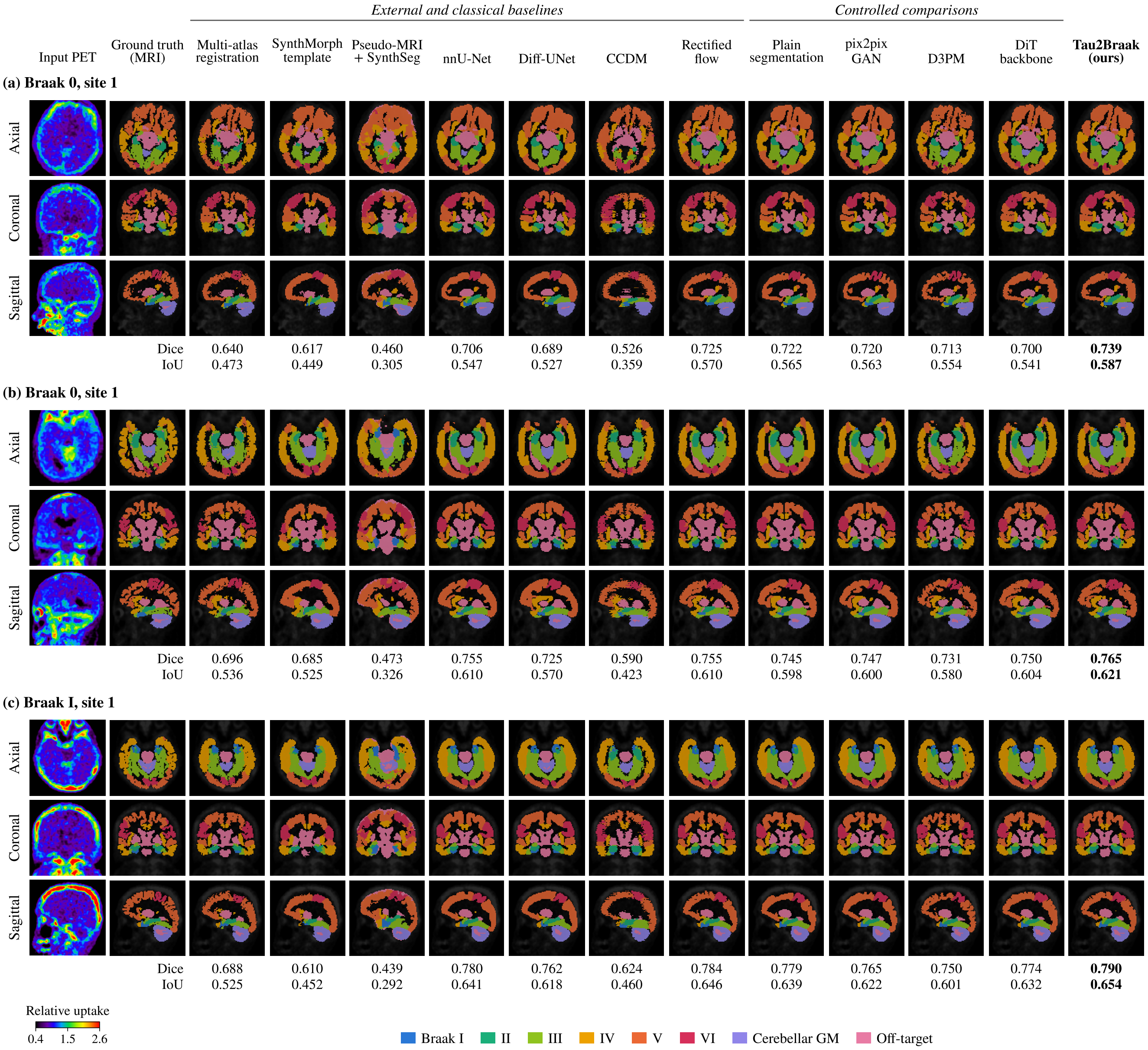


Figure S11. **Anatomy of held-out scans** where Tau2Braak has the best Dice of the 12 methods, Braak 0 and I, as in Fig. 6. Each shows the PET divided by its median head uptake, the MRI anatomy and the 12 methods’ maps, each from the fold model that held the scan out. Mean Braak I–VI Dice and IoU, best in bold.

random forest on 24 per-scan features tells real from synthetic scans of the same stage with an AUC of 0.56 over the folds: 0.49 for re-anatomized scans, 0.63 for insertions and 0.63 for removals. A 3D CNN reaches 0.73 (Fig. 7(c)). Per-stage distances are not reliable, because each fold holds out only 0 or 1 Braak II and 1 to 4 Braak IV scans.

## L. Qualitative results

**Sampled anatomies.** Figure S10 shows site-1 test scans near the median Dice of 0.755 at Braak 0, IV and VI. It also shows the site-1 scan with the lowest Dice (0.62). Each scan is predicted by the fold that held it out. The samples differ mainly along region borders, where the disagreement map is bright. Their consensus is smoother than any single sample. In the scan with the lowest Dice, FreeSurfer’s regions are fragmented on this slice. The samples give a continuous cortical ribbon instead.

**Every method’s anatomy.** Figures S11–S14 repeat Fig. 6 for 11 more held-out scans, chosen where Tau2Braak does best. Its Braak I–VI Dice is the highest of the 12 methods on 30 of the 167 scans. Among these, for every Braak stage

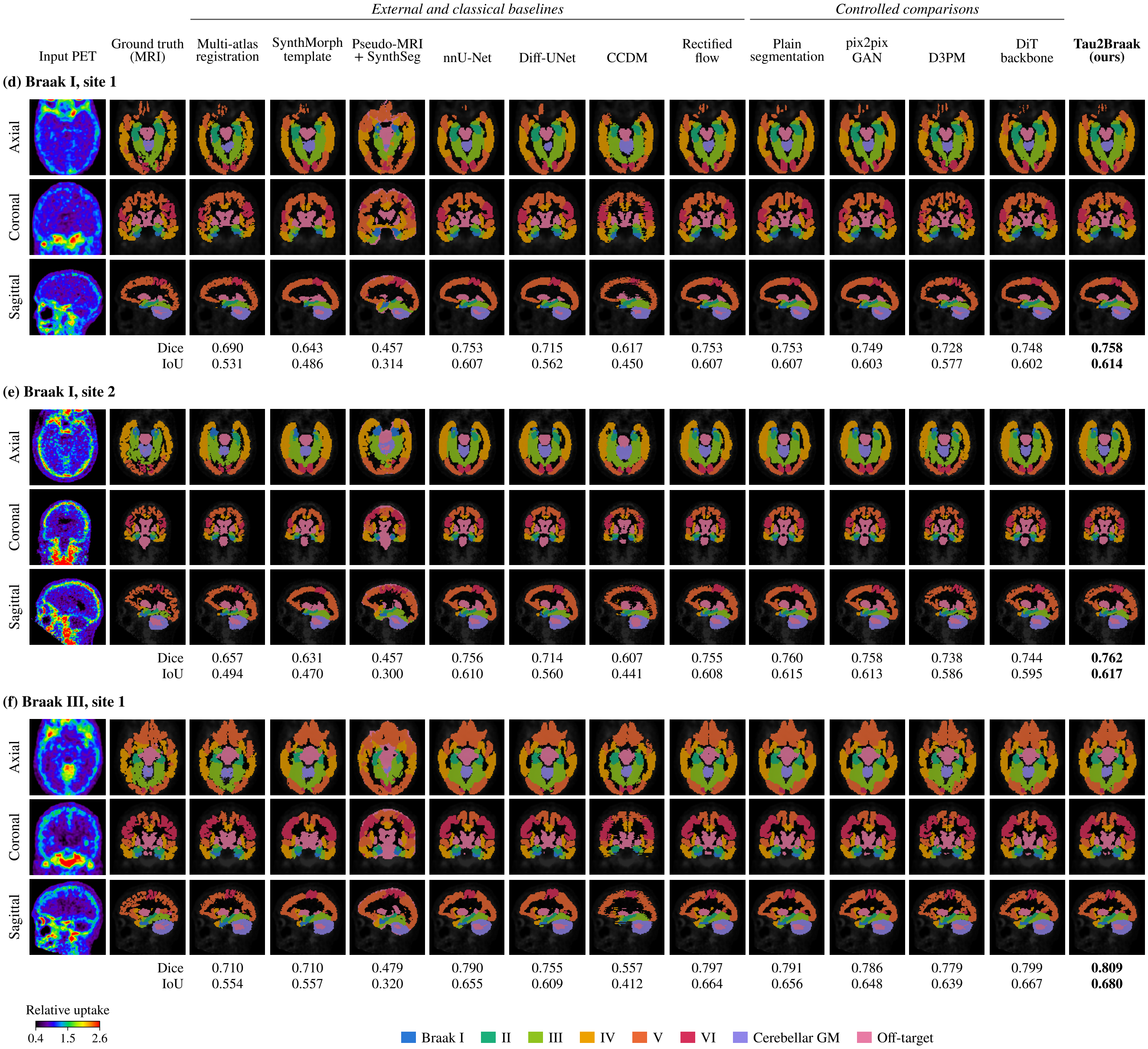


Figure S12. **Anatomy of held-out scans**, continued: Braak I and III.

Table S16. **Paired significance tests.** Exact McNemar tests on 7-stage correctness of Tau2Braak against the MRI route and five MRI-free baselines of Table 3. Internal: pooled out-of-fold predictions. ADNI4, NACC: five-fold averaged predictions. Accuracy is Tau2Braak's network / the other method, and Holm corrects over the six tests of each set.

| | Internal (167 scans) | | | ADNI4 (151 scans) | | | NACC (491 scans) | | |
|---|---|---|---|---|---|---|---|---|---|
| Tau2Braak's network vs. | $Acc_7$ (%) | $p$ | Holm | $Acc_7$ (%) | $p$ | Holm | $Acc_7$ (%) | $p$ | Holm |
| MRI + CNN | 80.8 / 77.8 | 0.473 | 1.000 | 71.5 / 74.2 | 0.344 | 1.000 | 70.5 / 62.9 | **0.004** | **0.022** |
| DiT backbone + CNN | 80.8 / 77.8 | 0.405 | 1.000 | 71.5 / 68.9 | 0.289 | 1.000 | 70.5 / 71.1 | 0.749 | 1.000 |
| pix2pix GAN + CNN | 80.8 / 78.4 | 0.523 | 1.000 | 71.5 / 72.8 | 0.625 | 1.000 | 70.5 / 68.8 | 0.243 | 0.729 |
| Rectified flow + CNN | 80.8 / 79.6 | 0.832 | 1.000 | 71.5 / 70.9 | 1.000 | 1.000 | 70.5 / 70.1 | 0.864 | 1.000 |
| Plain segmentation + CNN | 80.8 / 76.0 | 0.134 | 0.803 | 71.5 / 70.2 | 0.754 | 1.000 | 70.5 / 67.8 | 0.066 | 0.264 |
| nnU-Net + CNN | 80.8 / 76.0 | 0.169 | 0.843 | 71.5 / 70.9 | 1.000 | 1.000 | 70.5 / 67.4 | 0.036 | 0.178 |

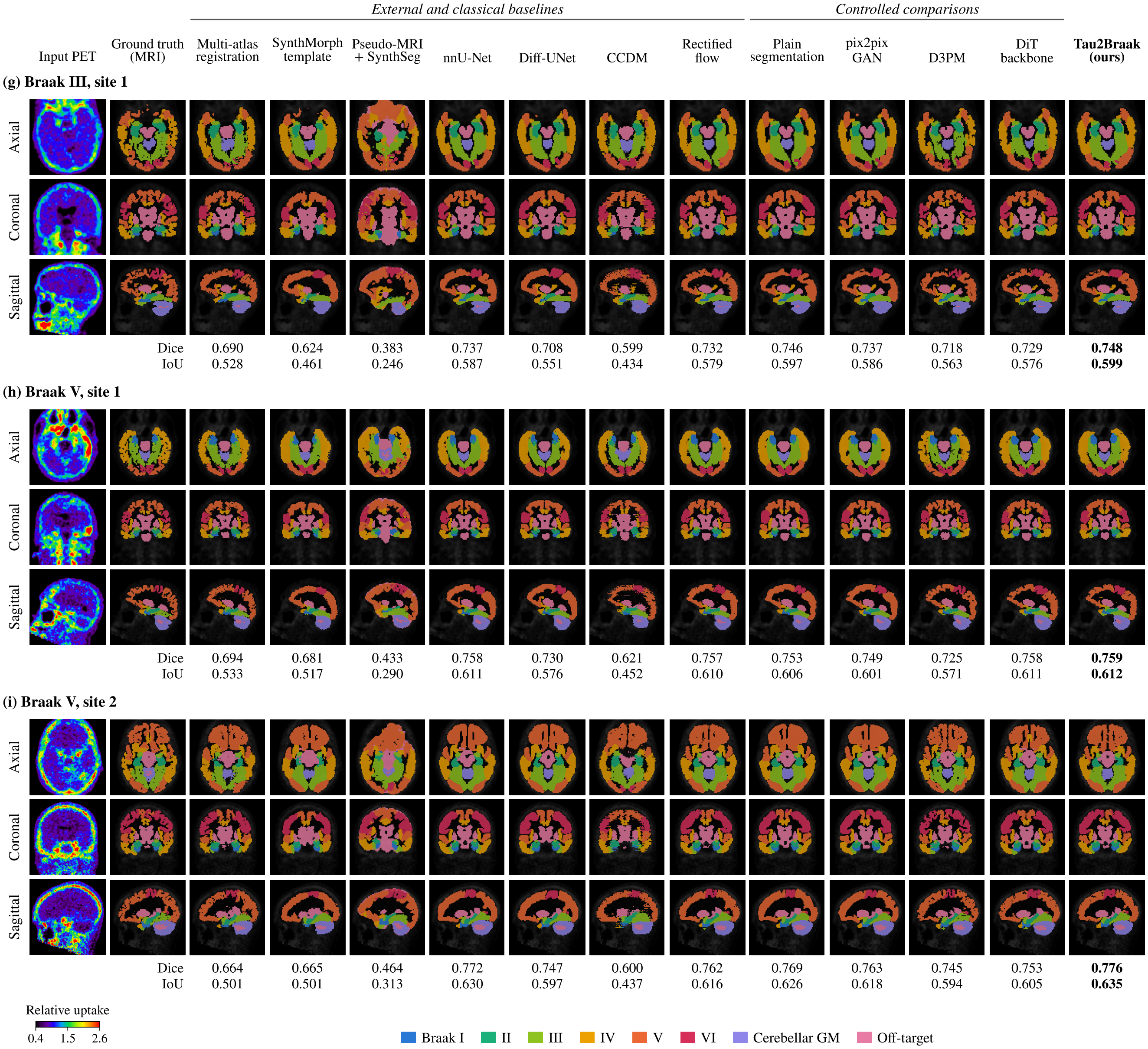


Figure S13. **Anatomy of held-out scans**, continued: Braak III and V.

and site, we show the (up to) two scans where it leads the next method by the most. No such scan exists at Braak II and IV. Its lead there is small (median 0.005 Dice), and Table 2 gives the averages over all scans. Every map comes from the fold model that held the scan out, as in Table 2. The 3D networks give similar maps (mean Dice 0.72 to 0.75 over the 167 scans). The registration and pseudo-MRI baselines score lower (0.46 to 0.67). CCDM segments 2D axial slices, so it leaves stripes in the coronal and sagittal views. Fig. S15 shows four external scans chosen the same way, two from ADNI4 and two from NACC.

**Synthetic scans.** Figure S16 shows one synthetic scan per mode and target stage. Each is near the median counted volume of its deciding region. Removals at Braak VI exist only as atypical scans, so that panel shows one. Some outlines have straight edges. There, the rule's spill test removes voxels next to hot tissue outside the brain.

**Staging failures.** Of the 167 held-out test scans, Tau2Braak is two or more stages off for 8 (Fig. S17), four at each site. MRI + CNN is off by this much for 11. For 5 of the 8, MRI + CNN is also two or more stages off. Five of the 8 are certified, because all 8 rollouts read the same wrong stage. In (a) and (b), every rollout reads Braak III on a Braak I scan, while MRI + CNN is right. In (c)–(e), every rollout reads Braak I, although the rule on the MRI regions finds Braak III or IV. MRI + CNN also reads I. The three

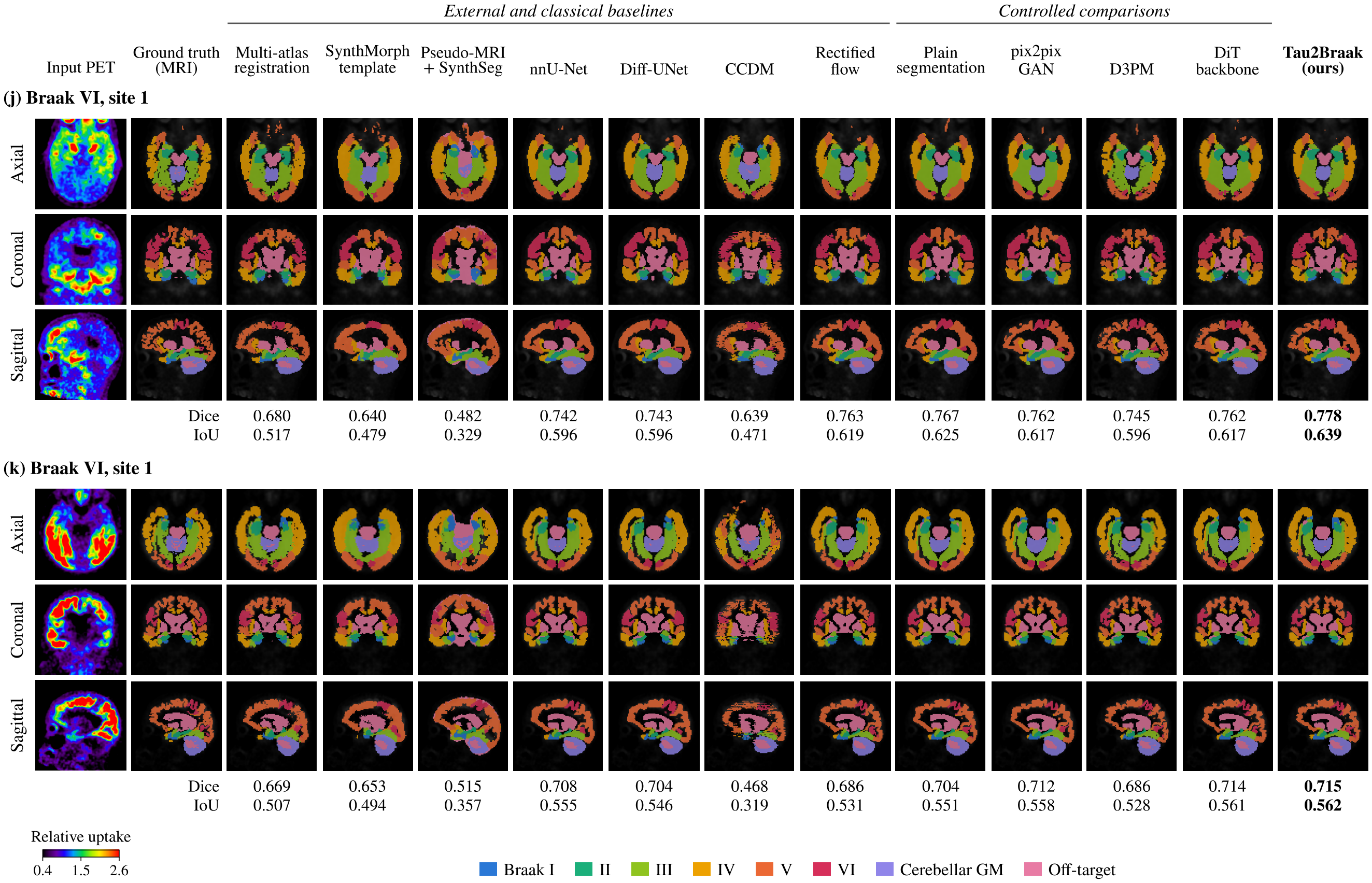


Figure S14. **Anatomy of held-out scans**, continued: Braak VI.

Table S17. **Synthetic data per fold.** SynTauGen (S) against the real-versus-real reference (R), medians over 200 bootstrap draws, KID $\times 10^3$.

| Metric | | Fold 0 | 1 | 2 | 3 | 4 | Mean |
|---|---|---|---|---|---|---|---|
| FID | S | 0.103 | 0.018 | 0.021 | 0.073 | 0.035 | 0.050 |
| | R | 0.091 | 0.068 | 0.095 | 0.080 | 0.022 | 0.071 |
| KID | S | 3.0 | 0.2 | 1.9 | -0.5 | 16.1 | 4.2 |
| | R | -1.3 | -0.7 | 1.6 | -0.9 | 8.7 | 1.5 |
| MS-SSIM | S | 0.728 | 0.721 | 0.712 | 0.711 | 0.692 | 0.713 |
| | R | 0.724 | 0.723 | 0.717 | 0.727 | 0.743 | 0.727 |
| FRD, brain | S | 34.3 | 19.9 | 28.5 | 21.5 | 21.3 | 25.1 |
| | R | 19.9 | 9.6 | 19.6 | 17.5 | 17.6 | 16.8 |
| FRD, Braak regions | S | 300.4 | 214.4 | 247.4 | 222.9 | 262.8 | 249.6 |
| | R | 187.5 | 127.3 | 177.5 | 166.2 | 165.1 | 164.7 |
| C2ST, 3D CNN | AUC | 0.77 | 0.74 | 0.67 | 0.77 | 0.72 | 0.73 |
| C2ST, random forest | AUC | 0.60 | 0.53 | 0.54 | 0.55 | 0.58 | 0.56 |

flagged scans (f)–(h) keep the network's stage. It matches MRI + CNN's stage or lies one stage from it.

## M. Limitations, ethics and reproducibility

**Labels.** Our expert labels are PET-based Braak stages from our experts' protocol. The expert rule applies it objectively and matches the first expert's individual reads on 71.3% of the site-1 scans. A model trained on expert labels learns the protocol's notion of a hotspot, including its size and core limits. It does not learn the post-mortem stage. Autopsy studies validate tau-PET reads mainly for Braak V and VI [12].

**Data.** We have 167 scans from two sites, with one real Braak II and eight Braak IV scans. So accuracy at these stages is the least certain. On the external datasets, the expert labels come from the experts reading each scan's MRI regions.

**Robustness to PET orientation.** Our test PETs are coregistered to each subject's MRI. The scanner reconstructions in our data sit a median of $18^\circ$ (1 to $35^\circ$) from that pose. Rotating every fold's PETs (Table S18) costs 1.4 points of 7-stage accuracy up to $20^\circ$ ($p \geq 0.22$). At $30^\circ$, it costs 6.1 points ($p = 0.004$). Scanner-like angles cost 2.9 points ($p = 0.11$). Rigid alignment to a PET-only template, built from training PETs alone, cuts the loss to 1.8 points ($p = 0.22$). The alignment of a rotated PET differs from that of the same PET unrotated by $0.19^\circ$ in the median. Most of the remaining loss comes from the alignment itself, which costs 1.4 points on unrotated PETs: the template pose lies a median of $7^\circ$ from each subject's MRI

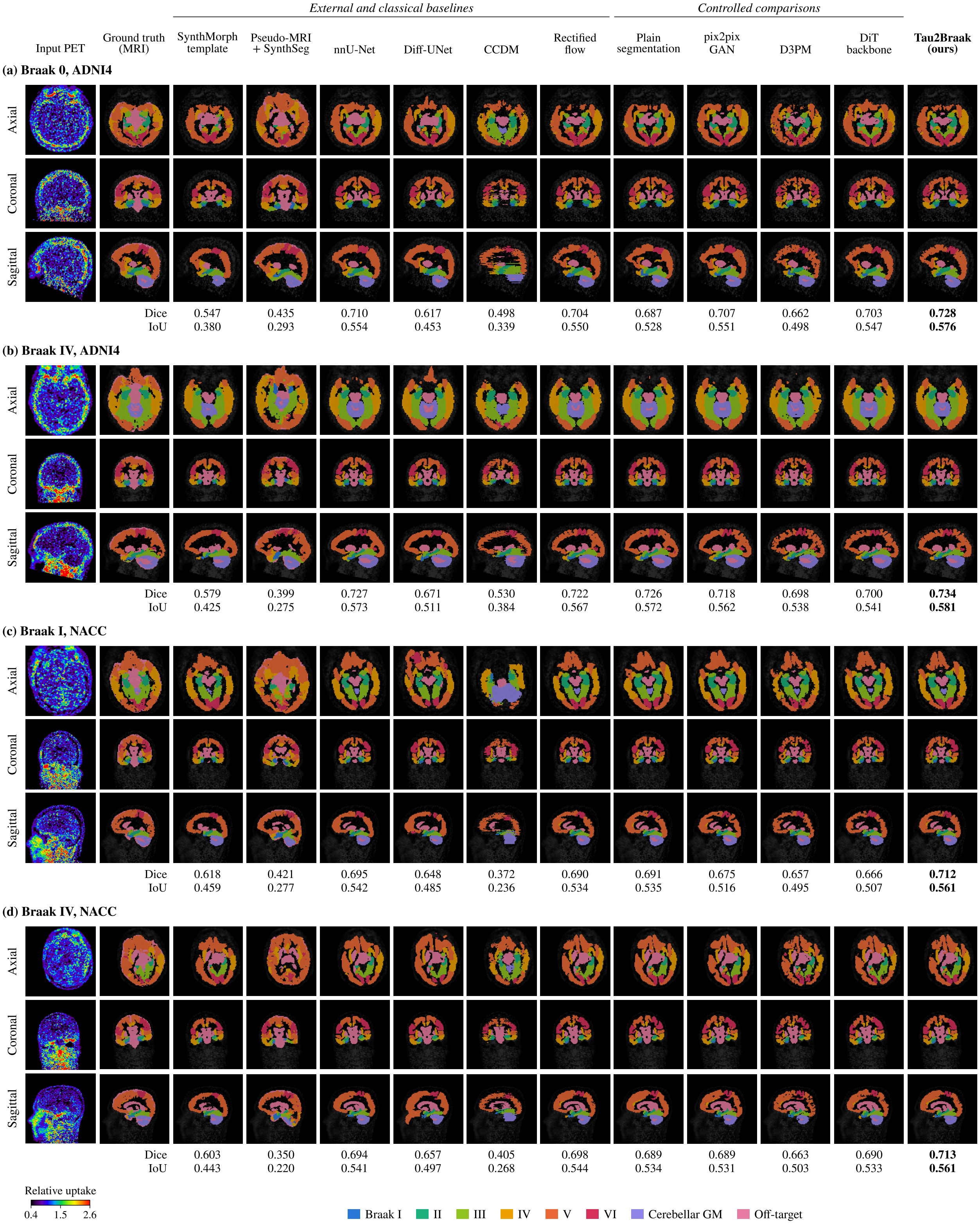

| | Input PET | Ground truth (MRI) | *External and classical baselines* | | | | | | *Controlled comparisons* | | | | |
|---|---|---|---|---|---|---|---|---|---|---|---|---|---|
| | | | SynthMorph template | Pseudo-MRI + SynthSeg | nnU-Net | Diff-UNet | CCDM | Rectified flow | Plain segmentation | pix2pix GAN | D3PM | DiT backbone | **Tau2Braak (ours)** |
| **(a) Braak 0, ADNI4** | | | | | | | | | | | | | |
| Axial | | | | | | | | | | | | | |
| Coronal | | | | | | | | | | | | | |
| Sagittal | | | | | | | | | | | | | |
| | | Dice | 0.547 | 0.435 | 0.710 | 0.617 | 0.498 | 0.704 | 0.687 | 0.707 | 0.662 | 0.703 | **0.728** |
| | | IoU | 0.380 | 0.293 | 0.554 | 0.453 | 0.339 | 0.550 | 0.528 | 0.551 | 0.498 | 0.547 | **0.576** |
| **(b) Braak IV, ADNI4** | | | | | | | | | | | | | |
| Axial | | | | | | | | | | | | | |
| Coronal | | | | | | | | | | | | | |
| Sagittal | | | | | | | | | | | | | |
| | | Dice | 0.579 | 0.399 | 0.727 | 0.671 | 0.530 | 0.722 | 0.726 | 0.718 | 0.698 | 0.700 | **0.734** |
| | | IoU | 0.425 | 0.275 | 0.573 | 0.511 | 0.384 | 0.567 | 0.572 | 0.562 | 0.538 | 0.541 | **0.581** |
| **(c) Braak I, NACC** | | | | | | | | | | | | | |
| Axial | | | | | | | | | | | | | |
| Coronal | | | | | | | | | | | | | |
| Sagittal | | | | | | | | | | | | | |
| | | Dice | 0.618 | 0.421 | 0.695 | 0.648 | 0.372 | 0.690 | 0.691 | 0.675 | 0.657 | 0.666 | **0.712** |
| | | IoU | 0.459 | 0.277 | 0.542 | 0.485 | 0.236 | 0.534 | 0.535 | 0.516 | 0.495 | 0.507 | **0.561** |
| **(d) Braak IV, NACC** | | | | | | | | | | | | | |
| Axial | | | | | | | | | | | | | |
| Coronal | | | | | | | | | | | | | |
| Sagittal | | | | | | | | | | | | | |
| | | Dice | 0.603 | 0.350 | 0.694 | 0.657 | 0.405 | 0.698 | 0.689 | 0.689 | 0.663 | 0.690 | **0.713** |
| | | IoU | 0.443 | 0.220 | 0.541 | 0.497 | 0.268 | 0.544 | 0.534 | 0.531 | 0.503 | 0.533 | **0.561** |



Figure S15. **Anatomy of external scans** where Tau2Braak has the best Dice of the 11 methods with external maps, two ADNI4 and two NACC scans at early and late stages, as in Fig. S11.

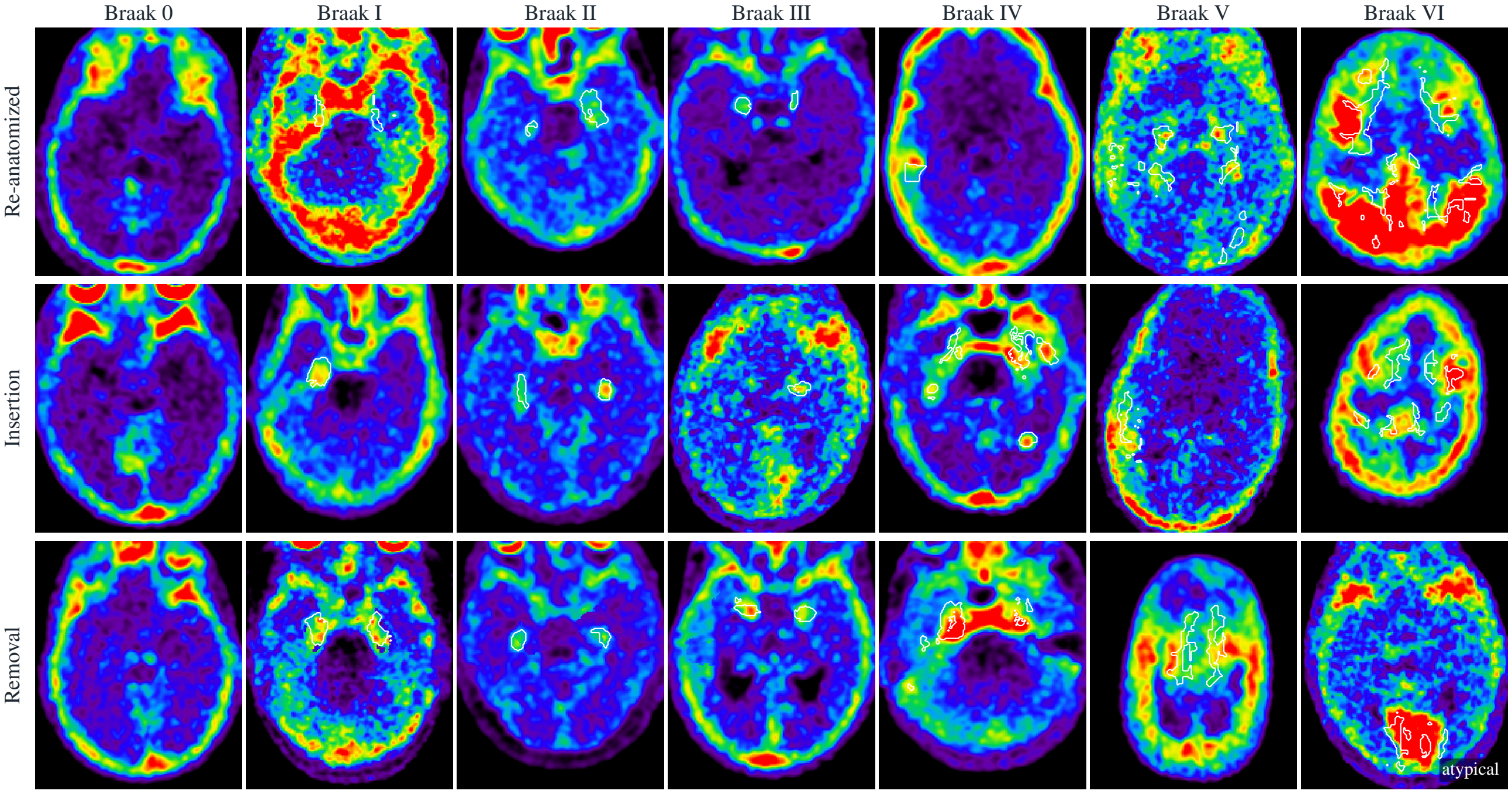


Figure S16. **Synthetic scans** per generation mode and target stage, on an axial slice through the deciding region. White outlines: the hotspots that the expert rule counts.

Table S18. **Robustness to PET orientation.** Tau2Braak on every fold's PETs, rotated about a random axis per scan with a shift of up to 5 mm, without and with rigid alignment to a PET-only template. $Acc_7$, $Acc_4$ and QWK are means over the folds, and $\Delta$ is the paired change in $Acc_7$. Pooled values cover the 167 test scans. Dice is over Braak I–VI against FreeSurfer. “Same” is the share of inputs staged as without rotation, and $p$ the exact McNemar test against the unrotated PETs.

| Condition | Angle ($^\circ$) | $Acc_7$ (%) | $\Delta$ | $Acc_4$ (%) | QWK | Pooled $Acc_7$ / $Acc_4$ | Dice | Same (%) | $p$ |
| --- | --- | --- | --- | --- | --- | --- | --- | --- | --- |
| Unrotated | 0 | 78.8 ± 6.1 | – | 83.1 ± 5.5 | 0.90 | 80.2 / 85.6 | 0.745 | 100.0 | – |
| Rotated | 5 | 77.4 ± 6.2 | −1.4 | 82.4 ± 5.6 | 0.90 | 79.0 / 85.0 | 0.742 | 96.8 | 0.63 |
| Rotated | 10 | 77.4 ± 6.5 | −1.4 | 82.4 ± 5.8 | 0.89 | 78.4 / 84.4 | 0.742 | 95.7 | 0.38 |
| Rotated | 20 | 77.4 ± 5.1 | −1.4 | 81.7 ± 6.1 | 0.90 | 77.8 / 83.2 | 0.728 | 95.0 | 0.22 |
| Rotated | 30 | 72.7 ± 8.2 | −6.1 | 78.8 ± 8.2 | 0.87 | 73.1 / 80.2 | 0.667 | 87.1 | 0.004 |
| Scanner-like | 1–35 (median 18) | 76.0 ± 6.6 | −2.9 | 80.3 ± 6.1 | 0.88 | 76.6 / 82.0 | 0.711 | 91.0 | 0.11 |
| *With rigid alignment to a PET-only template* | | | | | | | | | |
| Unrotated | 0 | 77.4 ± 6.5 | −1.4 | 82.0 ± 6.5 | 0.89 | 79.0 / 83.8 | 0.745 | 95.3 | 0.69 |
| Scanner-like | 1–35 (median 18) | 77.0 ± 6.8 | −1.8 | 81.3 ± 6.2 | 0.89 | 77.8 / 82.6 | 0.744 | 95.0 | 0.22 |
| Rotated | 30 | 76.7 ± 7.1 | −2.2 | 81.3 ± 6.2 | 0.89 | 77.2 / 82.6 | 0.744 | 95.3 | 0.063 |

pose, and the PET is interpolated once more. The test also rotates about random axes, whereas real poses differ mostly by a tilt about the left–right axis.

**Synthetic scans.** In 132 of the 852 removal scans (15.5%), the cut leaves small cortical patches with SUVR near or below zero. Also, every synthetic scan has slightly negative noise outside the head, which real scans do not. The rule still reads the intended stage, and we did not filter these scans.

**Model selection.** The internal results choose each staging network's epoch on the validation scans (Sec. J). The external results do not.

**Ethics.** The internal scans come from two sites. The institutional review board of each site approved or oversaw their acquisition and their use for research. All participants or their representatives gave written informed consent. ADNI and NACC collected their data with the approval of the institutional review boards of all participating sites and with written informed consent from all participants or their representatives. We use only de-identified data under their data use agreements and redistribute no scan. Tau2Braak is a research method and is not validated in clinical practice.

**Reproducibility.** We fix all seeds and give the training and baseline settings in Tables S13 and S14. The code of Tau2Braak and all baselines is available on the project page.

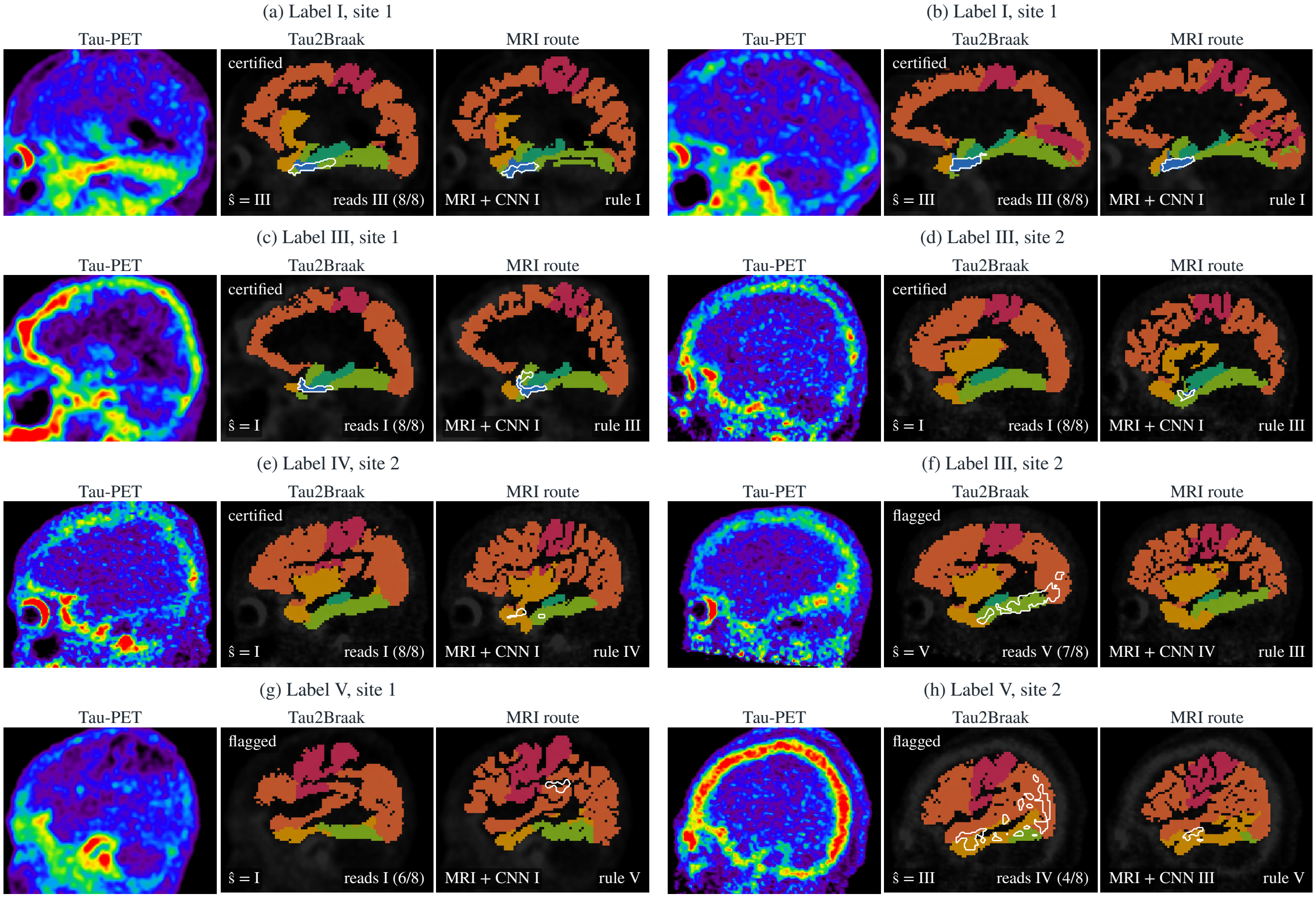


Figure S17. **Staging failures** of Tau2Braak: all 8 held-out scans that are two or more stages off, certified ones first. White outlines: the hotspots the expert rule counts on the consensus of the 8 rollouts and on the MRI regions. Corners: Tau2Braak's stage, certified or flagged, the rollouts' most common read, and MRI + CNN's stage with the rule's stage on the MRI regions.

ADNI4 and NACC data are available from their repositories under their data use agreements. All experiments ran on one NVIDIA RTX PRO 6000 GPU with 96 GB and 64 CPU cores.


\end{document}